\documentclass{adobe_research}
\usepackage{lmodern}

\usepackage{graphicx}
\usepackage{amsmath}
\usepackage{amssymb}
\usepackage{bm}
\usepackage{booktabs}
\usepackage{multirow}
\usepackage{pifont}
\usepackage{xspace}
\usepackage{xcolor}
\usepackage{xurl}      %
\newcommand{\method}{PointEdit\xspace}
\newcommand{\realbench}{PointEdit-Real\xspace}     %
\newcommand{\renderbench}{PointEdit-Render\xspace} %
\newcommand{\suppref}[2]{\hyperref[#1]{Appendix~\ref*{#1}}}

\newcommand{\para}[1]{\noindent\textbf{#1}\hspace{0.5em}}

\usepackage{tikz}

\usepackage{tikz}
\usetikzlibrary{positioning,arrows.meta,fit,calc,backgrounds,decorations.pathreplacing,shapes.geometric}

\definecolor{bpOurs}{RGB}{0,114,178}      %
\definecolor{bpPrior}{RGB}{213,94,0}      %
\definecolor{bpData}{RGB}{0,158,115}      %
\definecolor{bpAccent}{RGB}{230,159,0}    %
\definecolor{bpGray}{RGB}{110,110,110}    %
\definecolor{bpLight}{RGB}{238,238,238}   %
\colorlet{bpOursFill}{bpOurs!18}
\colorlet{bpPriorFill}{bpPrior!15}
\colorlet{bpDataFill}{bpData!15}

\tikzset{
  bp/base/.style   ={draw=black!70, line width=0.5pt, rounded corners=2pt, align=center,
                     font=\sffamily\scriptsize, minimum height=0.6cm, inner sep=3pt},
  bp/module/.style ={bp/base, fill=white},
  bp/frozen/.style ={bp/base, fill=bpLight, draw=bpGray, text=black!80},
  bp/ours/.style   ={bp/base, fill=bpOursFill, draw=bpOurs, line width=0.7pt},
  bp/prior/.style  ={bp/base, fill=bpPriorFill, draw=bpPrior},
  bp/data/.style   ={bp/base, fill=bpDataFill, draw=bpData},
  bp/todo/.style   ={bp/base, dashed, draw=bpGray, text=bpGray},
  bp/flow/.style   ={-{Latex[length=1.6mm]}, line width=0.6pt, black!75},
  bp/note/.style   ={font=\sffamily\tiny, text=bpGray, align=center},
  bp/panel/.style  ={font=\sffamily\footnotesize\bfseries, anchor=west},
  bp/frame/.style  ={draw=black!70, fill=white, line width=0.4pt},
}



\let\cite\citep
\usepackage{adjustbox}
\usepackage{needspace}
\definecolor{paperlink}{HTML}{23537B}
\definecolor{papercite}{HTML}{8C4339}
\usetikzlibrary{calc,positioning,decorations.pathreplacing,arrows.meta,fit,backgrounds}
\crefname{section}{Sec.}{Secs.}
\Crefname{section}{Section}{Sections}
\crefname{appendix}{Appendix}{Appendices}
\crefname{table}{Tab.}{Tabs.}
\Crefname{table}{Table}{Tables}
\crefname{figure}{Fig.}{Figs.}
\Crefname{figure}{Figure}{Figures}
\crefname{equation}{Eq.}{Eqs.}

\newcommand{\pointedittitle}{PointEdit: Precise and Intuitive Image Editing with Sparse Control Points}
\hypersetup{
  linkcolor=paperlink, urlcolor=paperlink, citecolor=papercite,
  pdftitle={\pointedittitle},
  pdfauthor={Yuhan Wang, Zhiqin Chen, Zhen Chen, Siddhartha Chaudhuri, Mike Roberts, Matthew Fisher, Yiran Xu, Yuqian Zhou, Zhe Lin, Yuyin Zhou, Soo Ye Kim}
}

\title{PointEdit: Precise and Intuitive\\[4pt]Image Editing with Sparse Control Points}
\renewcommand{\authorformat}[2][]{{\fontsize{11.5}{14}\selectfont\sffamily\bfseries #2$^{#1}$}}
\author[1,*]{Yuhan~Wang}
\author[2]{Zhiqin~Chen}
\author[2]{Zhen~Chen}
\author[2]{Siddhartha~Chaudhuri}
\author[2]{Mike~Roberts}
\authorbreak
\author[2]{Matthew~Fisher}
\author[2]{Yiran~Xu}
\author[2]{Yuqian~Zhou}
\author[2]{Zhe~Lin}
\author[1]{Yuyin~Zhou}
\author[2\dagger]{Soo~Ye~Kim}
\affiliation[1]{University of California, Santa Cruz}
\affiliation[2]{Adobe Research}
\contribution[*]{Work done during an internship at Adobe Research}
\contribution[\dagger]{Corresponding author}
\adobedata[Project Page]{\href{https://wyhlovecpp.github.io/PointEdit-Project-Page/}{\textsf{https://wyhlovecpp.github.io/PointEdit-Project-Page/}}}

\patchcmd{\mymaketitle}{\vskip 0.55cm}{\vskip 0.26cm}{}{\errmessage{Title spacing patch failed}}
\begin{document}

\raggedbottom
\begin{adobeabstract}
Modern generative image editors typically edit an input image based on a text instruction, sometimes with additional controls such as masks. However, precise object manipulation remains challenging as such inputs lack sufficient spatial information on how the edit should be performed.
Sparse points offer an intuitive way for users to specify an edit yet carry precise spatial information, making them a natural interface for general-purpose editing.
Nevertheless, due to the lack of training data with explicit point correspondences, existing drag-based editing methods learn from point tracks in videos or from renderings of moving object parts and thus cannot handle common edits such as object insertion.
In this paper, we present \method, an image editing model controlled by sparse points, where each point is a token placed at its own coordinates by the rotary position embedding of a diffusion transformer. To address the data gap, we train \method on synthetic renderings, where exact correspondences are known for surface points visible in both views. Leveraging a pretrained editor's strong generative prior, we show that synthetic data alone suffice to learn precise point-based editing capabilities. \method supports a wide range of edits, including object movement, rotation, scaling, articulation, removal, and insertion. To enable a systematic evaluation, we introduce two benchmarks, \renderbench and \realbench.
Our experiments show that edit precision improves substantially from the FLUX.2 backbone, while outperforming general-purpose commercial baselines.
\end{adobeabstract}

\vspace{-0.21cm}

\noindent\begin{minipage}{\linewidth}
  \centering
  \includegraphics[width=0.86\linewidth]{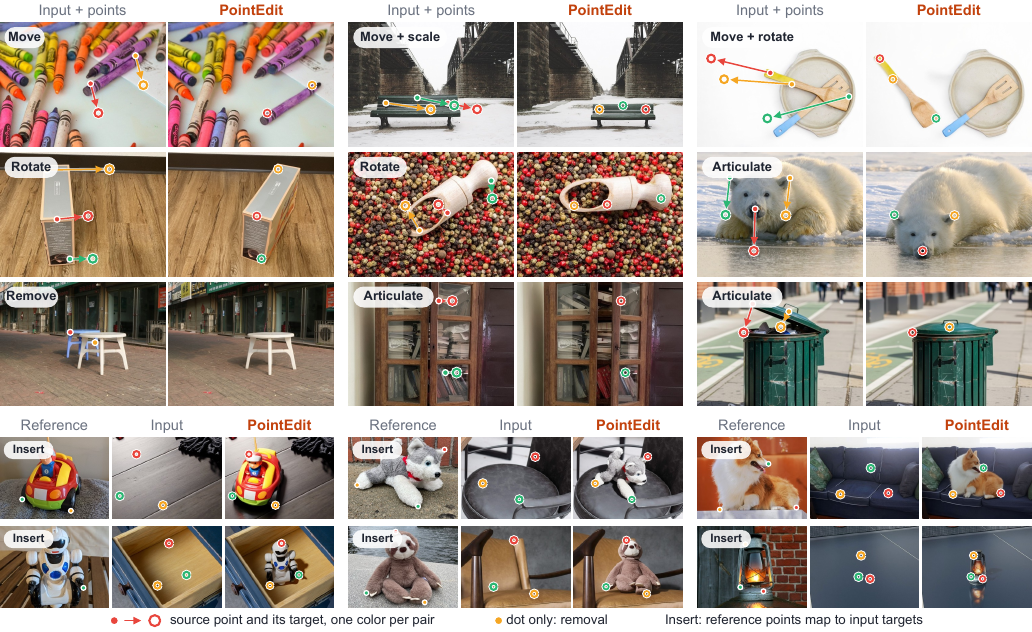}\par
  \captionsetup{hypcap=false,skip=4pt}
  \captionof{figure}
  {\textbf{Results of PointEdit.} PointEdit is able to perform various image editing tasks based on source and target input points. Such sparse control points offer an intuitive way to precisely control an image edit while requiring minimal effort from the user.}
  \label{fig:teaser}
\end{minipage}\par
\begingroup
\linespread{0.96}\selectfont
\setlength{\parskip}{4pt}
\setlength{\leftmargini}{1.45em}
\section{Introduction}
\label{sec:intro}

Instruction-based image editors have grown into large pretrained models that perform a broad range of semantic edits from text~\cite{brooks2023instructpix2pix,labs2025flux1kontext,wu2025qwenimage,gptimage25,nanobanana2}.
However, text on its own is insufficient for precise control, such as specifying the extent of an edit (e.g., how far a door should open) or how the object is positioned after the edit (e.g., specific rotation angle).
Although such geometric constraints can be expressed with numerical values in the prompt, doing so is unintuitive for users and difficult for models to learn.
Control point interfaces (\cref{fig:teaser}) complement text with an interactive interface that allows precise control.

DragGAN~\cite{pan2023draggan} pioneered this direction, using pairs of source and target points to indicate the edit. One common approach in drag-based editing is a training-free approach that optimizes latents or attention maps for each edit~\cite{shi2024dragdiffusion,mou2024dragondiffusion,ling2024freedrag,zhou2026dragflow,zhou2026dragnext}. Due to the lack of data with ground-truth point correspondence labels, learning-based drag editors are often supervised by points tracked in videos or by renderings of moving object parts~\cite{shin2024instantdrag,shi2024instadrag,li2024dragapart,xie2026tvedit}. Hence, they specialize in only a few edit categories.
Meanwhile, general-purpose editors (e.g., GPT-Image-2.5~\cite{gptimage25}, Nano Banana~2~\cite{nanobanana2}) do not explicitly support control points as input. Although users often provide an indirect visual prompt by overlaying masks or box outlines that the model interprets as pixels, such indirect controls are imprecise, and the native layout boxes of FLUX.3~[klein]~\cite{bfl2026flux3klein} only indicate placement, not how an object changes from its source state.
To the best of our knowledge, no existing method trains a general-purpose editor on precise point correspondences for object insertion, movement, and deformation.

In this paper, we present \textit{\method}, which makes a general-purpose editor natively support sparse control points (\cref{fig:overview}).
To overcome the lack of paired data with ground-truth point correspondences, we use Blender to render before-and-after edit pairs and record the point correspondences as metadata.
We mainly exploit two properties of a pretrained image editor:
(i) \textit{Prior knowledge}: A pretrained image editor already has extensive knowledge for understanding an edit from a text prompt and applying it. Hence, the goal of our synthetic renderings reduces to mapping this existing knowledge to point correspondences so that its editing capability becomes controllable by points. (ii) \textit{Rotary position embedding (RoPE)}~\cite{su2024roformer}: Leveraging learned token-position correspondences via RoPE, we feed each source and target point as a token at its own coordinates.
The point encoding adds no parameters.
All diffusion transformer (DiT) weights are fine-tuned with points as input on 5.6M rendered pairs. We use sparse points (up to 12 point pairs during training) for ease of use. To reduce ambiguities, we add an optional text prompt, mask, and stationary points with identical source and target positions to indicate what should be kept the same.

\textit{Control points are general and versatile}: After training, our model supports various editing tasks, including object movement, rotation, scaling, articulation, removal, and insertion, with the generated pixels precisely following the input point guidance.
For a systematic evaluation of sparse point-based editing, we introduce two benchmarks: \textit{\renderbench} with rendered images using SPEAR \cite{roberts2026spear} that have point annotations and ground-truths, and \textit{\realbench} consisting of real photographs with manually annotated points.
We observe that edits from control points land closer to the requested targets than those from the native layout boxes of FLUX.3~[klein] on both benchmarks. Note that certain edits like rotation cannot be fully specified with a box. On object-level geometric edits, \method is more precise on average than every
evaluated general-purpose editor (\cref{sec:exp_general}). The edit precision measured by a vision-language model (VLM) judge raises FLUX.2~[klein] 4B from at most 2.67 to 8.10 and FLUX.3~[klein] from 7.87 to 8.64.
Thanks to the strong generative prior of the pretrained editor, \method generalizes well to natural images even though it was only finetuned on synthetic renderings.
\method also outperforms relevant methods in most of the 18 existing public benchmarks, with its largest gains in geometric accuracy
(\cref{sec:exp_transfer}, \suppref{sec:supp_external}{A}).
Our main contributions are as follows:
\begin{itemize}
\setlength{\itemsep}{1pt}
\setlength{\parsep}{2pt}
\item We propose \method, a versatile image editing model with sparse point controls that can be used to precisely control various edits, including object movement, rotation, scaling, articulation, removal, and insertion.
\item We introduce two benchmarks, \renderbench and \realbench, to evaluate sparse point-based editing against state-of-the-art image editors, and analyze our design choices through ablation studies.
\item Our model outperforms general-purpose image editors in edit precision on our benchmarks, as well as relevant baselines on most of the 18 public editing benchmarks.
\end{itemize}

\endgroup
\section{Related Work}
\label{sec:related}

\para{Drag-based editing.}
DragGAN~\cite{pan2023draggan} pioneered editing with point pairs. Subsequent work on training-free diffusion editors optimizes latents or steers features and attention for each edit~\cite{shi2024dragdiffusion,mou2024dragondiffusion,ling2024freedrag,lu2024regiondrag,lu2025inpaint4drag,yin2026lazydrag,he2025contextdrag,zhou2026dragflow,zhou2026dragnext,zhu2025freefine}.
Learning-based drag editors remove this per-edit optimization; however, due to the lack of data with explicit point correspondences, they train on points tracked in videos or on renderings of moving object parts. Similar to trajectory-guided video models~\cite{yin2023dragnuwa,geng2025motionprompting}, such methods read the points as point maps or sparse flow maps~\cite{shin2024instantdrag,shi2024instadrag,li2024dragapart,xie2026tvedit}.
LightningDrag~\cite{shi2024instadrag} keeps its backbone frozen, and InstantDrag~\cite{shin2024instantdrag} needs
fine-tuning on a video of each object for general scenes. None of these editors can insert or remove objects while
\method does both and takes each point as one token.

\para{Masks, boxes and layouts.}
Drag inputs have shifted from points alone to masks or regions marking what
moves~\cite{lu2024regiondrag,lu2025inpaint4drag,zhou2026dragflow,zhu2025freefine,shi2024instadrag}, and object-level
editors move, insert or remove objects given masks, boxes, layouts or
text~\cite{yu2025objectmover,alzayer2025magicfixup,zhang2026geoedit,tan2026talk2move,schouten2025poem,ruan2026ctrlshift,bhat2026thinkinginboxes,song2026insertanything,zhao2026objectclear}.
RoPEMover~\cite{oztas2026ropemover} relocates a masked object through its rotary positions. Spatial conditions enter
diffusion models as side branches or tokens~\cite{zhang2023controlnet,tan2025ominicontrol}. MetaPoint~\cite{zhou2026metapoint}
places agent-composed point and box tokens at their image positions. While masks and boxes can indicate which object moves where, they cannot specify how it rotates, articulates or changes pose. Source-target point pairs are much more versatile and can cover such tasks.

In PointEdit, sparse points are the only required input. We show that an image editor trained on renderings with exact point correspondences is able to precisely control various object-level edits.

\begingroup
\setlength{\parskip}{4pt}
\titlespacing*{\subsection}{0pt}{11pt}{5pt}
\section{PointEdit Framework}
\label{sec:method} 
Given an input image $I$, source and target points $\mathcal{P}$, a reference image $R$ for insertion, and optionally
a text instruction $c$ and a source-object mask $M$, \method generates the edited image $\hat{I}$
(\cref{fig:overview}).
We build on FLUX.2~[klein]~4B~\cite{bfl2026flux2klein}, a rectified-flow~\cite{liu2023rectifiedflow,lipman2023flowmatching}
DiT~\cite{peebles2023dit}, and keep its architecture unchanged apart from a small added mask branch.
It is conditioned on text tokens from Qwen3~\cite{yang2025qwen3}, the input image $I$, and, for insertion, the reference image $R$, and denoises the latent tokens of the output. 

\suppressfloats[t]
\begin{figure}[htbp]
\centering
\includegraphics[width=0.90\linewidth,trim=0 2 0 11,clip]{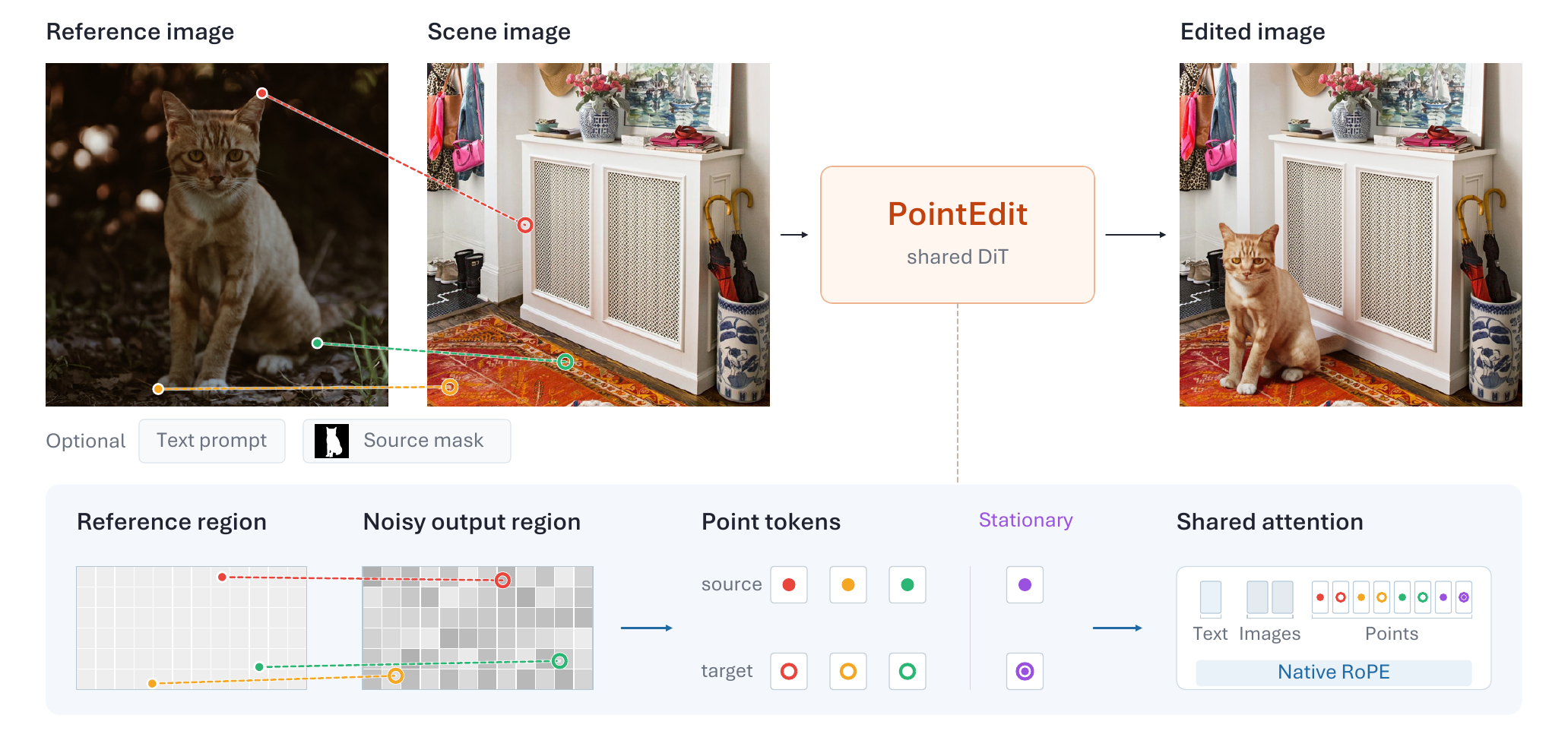}
\caption{\textbf{PointEdit framework.} Top: three point pairs specify the source (dot) and target (ring) keypoints from a reference image $R$ to a scene image $I$, and \method inserts the cat so that each source point moves to its target and the image as a whole is harmonized, including the lighting. Text and a source mask are optional inputs. Bottom: a source point takes the rotary position of its
pixel in $R$, and its target that of its pixel in the noisy output. The two points of a pair share the same index ($L{=}k{+}1$ in \cref{eq:pos}). Stationary points (purple) are optional and have the same source and target position.
Point tokens attend jointly with text and image tokens in the DiT through its native RoPE.
}
\label{fig:overview}
\end{figure}

\para{RoPE.} \label{sec:backbone}
Every token has a four-axis
RoPE~\cite{su2024roformer} position $(T,H,W,L)$.
For an image token: $H$ and $W$ are the row and column of its patch,
$L$ is set to $0$, and $T$ is an index that differentiates the image type ($I$, $R$ or the output).
Text tokens use $L$ for their sequence index. 
Point tokens are described in \cref{sec:embed}.

\subsection{Point Tokens}
\label{sec:embed}

\para{Points as correspondences.} Point inputs are defined with source and target locations and their correspondence. A source--target point pair specifies where a selected surface point in $I$, or in $R$ for the inserted object, should appear in the output. 
For example in \cref{fig:overview}, three points on the cat in $R$ are mapped to where they should appear in $I$, which means that the right ear (\textit{red dot}) should precisely appear in the location indicated by the \textit{red ring}, and so on.

\para{Point RoPE.} 
The DiT locates each image token by its rotary position (\cref{sec:backbone}). We assign each control point a rotary position in the same coordinate system (\cref{fig:overview}, bottom), where source points lie in their source image, and target points lie in the noisy output.
Each point becomes one token, with its pixel location encoded on the backbone's
$T,H,W$ axes. 
Point correspondence is encoded via $L$: the source and target tokens of a pair share a unique index along the $L$ axis. 
The coordinates of a control point $p_i$ are given by
\begin{equation}
  \mathrm{pos}(p_i) \;=\; \big(\,T_{f_i},\; u_i,\; v_i,\; k_i+1\,\big),
  \label{eq:pos}
\end{equation}
where $f_i$ is the image containing point $p_i$, $T_{f_i}$ is its image index, and $(u_i,v_i)$ are the continuous coordinates of the rows and columns in its image-token grid. At a patch center, they equal the row and column of the patch. Point pairs are numbered from $k{=}0$, where both points of pair $k$ receive $L{=}k{+}1$, marking their correspondence. For removal, each source-only point receives its own index.

Point tokens are appended to the text tokens and pass through the same input projection. They attend jointly with text and image tokens and are discarded before the output projection (details in \suppref{sec:supp_mask}{G.2}).

\subsection{Point-based Edit Representation}
\label{sec:vocab}

A source point marks a keypoint in the input image, and the target point with the same index marks where it should go. No task label is given to distinguish editing tasks.
This general point representation can define various edit types:

\begin{center}
\footnotesize
\setlength{\tabcolsep}{4pt}
\begin{tabular}{@{}l p{0.70\linewidth}@{}}
\toprule
Edit & Points \\
\midrule
Move       & one source--target pair (movement without pose change) \\
Rotate, Scale & two pairs for in-plane rotation and scale; three or more pairs for out-of-plane rotation \\
Articulate & points on a part of an object constrain the motion of that part \\
Insert     & source points on an object in $R$ with target points in the output \\
Remove     & source points without target points \\
\bottomrule
\end{tabular}
\end{center}
Regardless of the minimal number of points needed to define an edit, more points can help constrain it
(\cref{sec:exp_points}).

\subsection{Ambiguity Resolution}
\label{sec:optional}

Points alone can specify most edit types (\cref{sec:exp_inputs}), but not always disambiguate which object or which type of motion (e.g., a point on a
mug on a tray may refer to either object, two point pairs on a cabinet door may be requesting to open it or slide it). An optional \textit{object mask} and a \textit{text instruction} can help disambiguate such cases: the mask identifies the control region, selecting either the mug or the tray; text can disambiguate the edit operation for the cabinet door with an instruction such as ``open the door''.

\para{Mask.} The mask $M$ covers the source object in the image ($I$, or $R$ for insertion), which helps to spatially indicate the control region, i.e., where the edits should be applied. 
A 5.07M-parameter mask branch (about 0.1\% of the 4B backbone)
processes the mask. 
Its output
heads are zero-initialized as in ControlNet~\cite{zhang2023controlnet}, so that the initial model is unchanged. Details of the mask branch are given in \suppref{sec:supp_mask}{G.2}.
During inference, the mask can be obtained with an interactive segmenter such as SAM~3~\cite{carion2025sam3}.

\para{Stationary points.}
To further help the model to disambiguate the edit types, we define \textit{stationary points} as point pairs with identical source and target positions, which indicate that the content should stay where it is. For example, stationary points on the body of a cabinet keep it fixed while pairs on its door
move the door. \cref{sec:exp_inputs} evaluates the effectiveness of such stationary points.

\section{Data}
\label{sec:data_bench}

\subsection{Synthetic Training Data Pipeline}
\label{sec:data}

A key challenge in training a generative editor with control points is the lack of training data with point annotations. In particular, labeling real images with point correspondences is inherently error-prone.
As precise control requires accurate point labels, we devise a rendering pipeline that produces source and target image pairs with exact point correspondences.
We write a script for Blender~3.5.1~\cite{blender} that places 2,250 GLB object assets (1,042 animated and others static) upright on the floor or elevated surfaces of 1,882 indoor
scenes and renders each state with Cycles at $512\times512$.
All objects and scenes come from Objaverse~1.0~\cite{deitke2023objaverse} and TexVerse~\cite{zhang2025texverse}.

\para{Edit categories.}
We render 5,611,785 training examples that cover six edit categories.
\textit{Move}: object movement to another location. \textit{Rotate} and \textit{Scale}: object rotation of 8--45$^\circ$ about the vertical axis, scaling by 1.05--1.6$\times$, or both. These samples also include a move. \textit{Articulate}: the object changes between two animation frames of a rigged or animated asset. \textit{Insert}: the asset is rendered in one scene (reference image), and the input is another scene rendered without the object; some insertions also include articulation. \textit{Remove}: insertion pairs are reversed, so that object effects, i.e., shadows and reflections, disappear with the object. Paired points are mesh vertices visible in both renders. Each example has a text instruction (\suppref{sec:supp_data}{G}).

\subsection{Evaluation Benchmark}
\label{sec:bench}

Public drag-based editing benchmarks~\cite{shi2024dragdiffusion,lu2024regiondrag,zhang2025gooddrag,zhou2026dragflow,zafarani2025realdrag}
target local deformation and rarely include insertion or removal. Thus, we build two benchmarks in which every edit is
accompanied by point labels, a mask and a text instruction. We collect samples for the six edit categories in \cref{sec:data}.
Each sample has up to five annotated point pairs, with removal only having source points.
\para{\renderbench.} We generate 437 edits using Unreal Engine~5.5~\cite{unrealengine} with the SPEAR
codebase~\cite{roberts2026spear}, which provides ground-truth target images and exact point correspondences. Note that the rendering engine differs from that used for training. The assets do not overlap with any used for training.

\para{\realbench.} This benchmark contains 442 edits that use 500 CC0 photographs from free license stock websites as input and reference images without ground-truth target images.
Human annotators labeled the mask, points, and instruction for each sample. Annotations were verified with Claude Opus and manually checked for every sample.

\subsection{Metrics}
\label{sec:metrics}

Our primary metric is \emph{edit precision}: whether the requested object reaches the target location, pose and size given by the control points. Following VIEScore~\cite{ku2024viescore}, a VLM judge (GPT-6.1-sol~\cite{gpt61sol}) receives the input image, a copy with the evaluation points overlaid, the instruction and the edited image. For insertion, it also receives the reference image to assess object consistency. It scores edit precision, task execution, spatial alignment, object consistency, background consistency and visual quality from 0 to 10 where applicable. An edit that is not performed or is misplaced cannot score high in edit precision (rubric in \suppref{sec:supp_bench}{I}).
Agreement with human evaluation is reported in \cref{sec:exp_user}.
To complement the VLM judge with an objective measure of accuracy, we use RoMa~v2~\cite{edstedt2025romav2} to track the fixed evaluation points from the source into the output. PCK@1\% counts a moving point as correct if the tracker locates it within 1\% of the image diagonal of its target. We average the per-edit percentage and count tracking failures as misses. Background PSNR measures preservation outside the edited regions.

\par\endgroup
\section{Experiments}
\label{sec:exp}

\para{Implementation details.}\label{sec:training} 
We fine-tune both FLUX.2~[klein]~4B and FLUX.3~[klein]~5.6B~\cite{bfl2026flux3klein}. The main comparison uses text, a mask and up to five point pairs.
We fine-tune all transformer weights and the mask branch with the rectified-flow loss~\cite{liu2023rectifiedflow,lipman2023flowmatching}, with the text encoder and autoencoder frozen, for 45K steps at batch size 128 on $512\times512$ images with 1 to 12 point pairs. We evaluate the EMA weights without classifier-free guidance at the input resolution with 28 sampling steps (\suppref{sec:supp_impl}{G.1}). In the following subsections, paired metric values correspond to \renderbench and \realbench, respectively. If no backbone is specified, \method denotes the FLUX.2~[klein]~4B model.

\subsection{Comparison with General-Purpose Editors}
\label{sec:exp_general}

{\setlength{\emergencystretch}{2em}\para{Baselines.}\label{sec:protocol} 
We compare with GPT-Image-2.5~\cite{gptimage25}, Nano Banana~2 and~3~\cite{nanobanana2,nanobanana3}, and the open-source editors FLUX.2~[klein] 4B and 9B~\cite{bfl2026flux2klein}, FLUX.1~Kontext~[dev]~\cite{labs2025flux1kontext}, Qwen-Image-Edit-2511~\cite{wu2025qwenimage} and FLUX.3~[klein]~\cite{bfl2026flux3klein}.
All three commercial editors receive the input, point overlay, mask, instruction and, for insertion, reference image. Nano Banana~3 also receives normalized point coordinates. For both FLUX.2~[klein] models and Qwen-Image-Edit-2511, we provide point coordinates as text and test a source box in the prompt or a separate mask image. The box gives higher edit precision for all three editors on both benchmarks. FLUX.1~Kontext~[dev] accepts a single input image, so we provide the source box and point coordinates in the prompt. FLUX.3~[klein] receives its native layout prompt with source and target boxes. \suppref{sec:supp_adapter}{F.1} reports the input for each baseline. Task-specific editors are compared on public benchmarks (\cref{sec:exp_external}).\par} 

\begin{table}[!htbp]
\centering
\footnotesize
\setlength{\tabcolsep}{1.25pt}
\renewcommand{\arraystretch}{1.06}
\begin{tabular*}{\linewidth}{@{}l@{\extracolsep{\fill}}ccccc@{\hspace{1em}}ccccc@{}}
\toprule
& \multicolumn{5}{c}{\renderbench (rendered scenes)} & \multicolumn{5}{c}{\realbench (photographs)} \\
\cmidrule(lr){2-6}\cmidrule(l){7-11}
Method & {\scriptsize Prec.$\uparrow$} & {\scriptsize Ident.$\uparrow$} & {\scriptsize BG$\uparrow$} & {\scriptsize PCK@1\%$\uparrow$} & {\scriptsize BG~PSNR$\uparrow$}
       & {\scriptsize Prec.$\uparrow$} & {\scriptsize Ident.$\uparrow$} & {\scriptsize BG$\uparrow$} & {\scriptsize PCK@1\%$\uparrow$} & {\scriptsize BG~PSNR$\uparrow$} \\
\midrule
FLUX.2 [klein] 4B (base) & 2.41 & 7.27 & 7.50 & 3.7 & 26.4 & 2.67 & 6.47 & 6.74 & 1.2 & 21.0 \\
FLUX.2 [klein] 9B (base) & 3.32 & 7.27 & 8.44 & 3.3 & 31.7 & 3.71 & 6.35 & 7.82 & 1.8 & 24.0 \\
FLUX.1 Kontext [dev] & 2.92 & 7.33 & 6.60 & 2.6 & 23.0 & 2.70 & 6.28 & 5.43 & 2.3 & 19.7 \\
Qwen-Image-Edit-2511 & 3.67 & 7.61 & 8.02 & 4.3 & 28.8 & 4.12 & 6.82 & 7.15 & 3.3 & 20.1 \\
Nano Banana 2 & 5.09 & 8.37 & 8.79 & 7.0 & 32.2 & 4.98 & 7.97 & 8.73 & 5.0 & 25.1 \\
Nano Banana 3 & 6.47 & 8.70 & 9.18 & 12.9 & 38.3 & 6.69 & \textbf{8.75} & \textbf{9.54} & 15.3 & \textbf{34.6} \\
GPT-Image-2.5 & 5.80 & 8.68 & 9.02 & 6.7 & 32.6 & 5.97 & 8.48 & 8.56 & 5.7 & 23.7 \\
FLUX.3 [klein] 5.6B (base)$^{\S}$ & 6.80 & 8.41 & 9.47 & 35.7 & 38.1 & 7.87 & 8.53 & 9.44 & 47.2 & 32.1 \\
\midrule
\method (FLUX.2), points only & 7.94 & 8.16 & 9.47 & 43.3 & \textbf{40.2} & 7.63 & 7.63 & 8.59 & 57.1 & 30.6 \\
\method (FLUX.2), full & 8.14 & 8.40 & 9.55 & \textbf{43.5} & \textbf{40.2} & 8.10 & 7.97 & 8.96 & 61.0 & 31.1 \\
\method (FLUX.3), full & \textbf{8.45} & \textbf{8.77} & \textbf{9.65} & 43.4 & 39.3 & \textbf{8.64} & 8.60 & 9.32 & \textbf{64.1} & 31.6 \\
 
\bottomrule
\end{tabular*}
\caption{\textbf{Comparison with general-purpose editors.} The full model takes points, text and a mask. Baselines
receive the edit through their supported interfaces (\cref{sec:protocol}). Prec., Ident., BG: judge scores (0--10) for
edit precision, object and background consistency; PCK@1\% (\%) and BG PSNR (dB) as in \cref{sec:metrics}.
$^{\S}$Native layout prompt with boxes.}
\label{tab:general}
\end{table}

\begin{figure}[!htbp]
\centering
\includegraphics[width=0.77\linewidth]{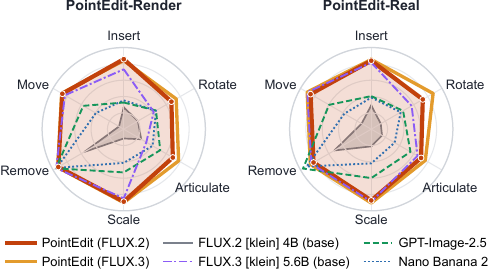}
\caption{\textbf{Edit precision per task category} (radius 0 to 10) for six methods of \cref{tab:general}. \renderbench left, \realbench right.}
\label{fig:radar}
\end{figure}

\begin{figure}[!htbp]
\centering
\includegraphics[width=\linewidth]{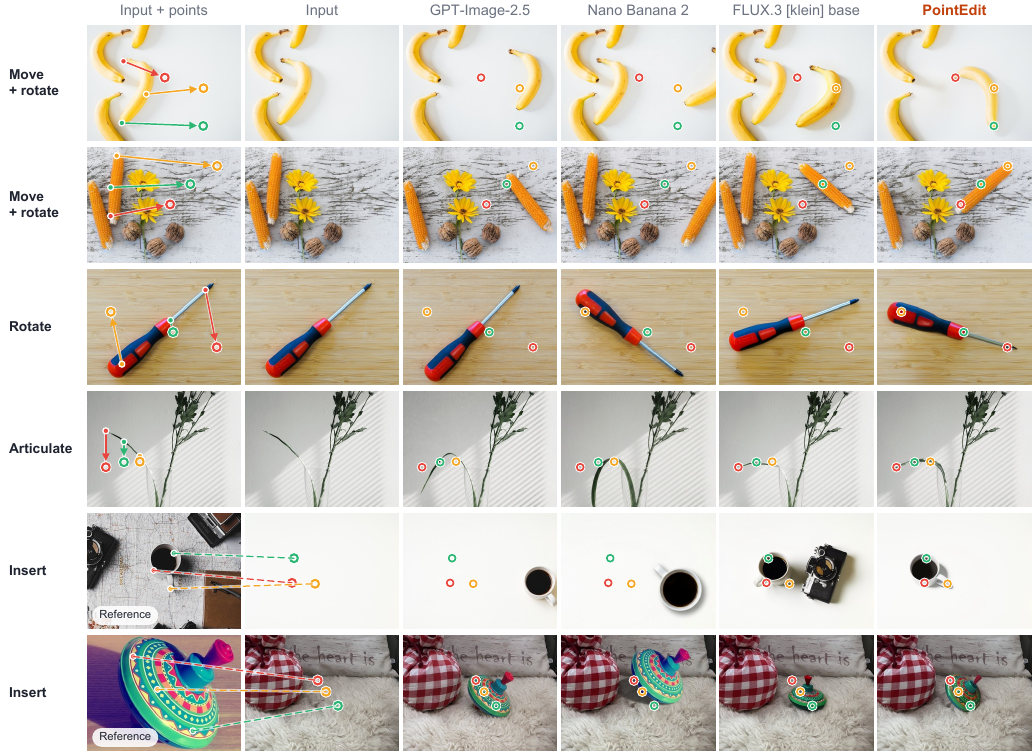}
\caption{\textbf{General-purpose editors on \realbench.} Filled dot represents source point; ring represents target point; one color per point pair. For insertion, the first column is the reference image. While general-purpose editors can often perform the edit type, their results do not reflect the point controls. In contrast, results of PointEdit faithfully follow the control points.}
\label{fig:qual_general}
\end{figure}

\para{Results.} As shown in \cref{tab:general}, with text and mask controls, \method is more precise on average than all compared general-purpose editors.
PointEdit (FLUX.3) is more precise than its base model with native layout boxes on every task except \renderbench removal (9.32 against 9.55; \cref{fig:radar}).
It gains most on rotation (5.71 to 8.75 on
\realbench) and articulation edits (3.19 to 7.76 on \renderbench), which a box cannot specify, and follows the points more
closely on both benchmarks (PCK@1\% of 43.4 and 64.1 against 35.7 and 47.2). On removal, Nano Banana~3 scores highest on \realbench (9.72) and GPT-Image-2.5 on \renderbench (9.59).

General-purpose editors often perform the edit but miss the specified points (\cref{fig:qual_general}). On \realbench, Nano Banana~3 has the highest object and background consistency, yet its PCK@1\% is 15.3\% compared with 64.1\% for PointEdit (FLUX.3).
On \realbench, PointEdit (FLUX.3) gains most over GPT-Image-2.5 on insertion (8.54 against 4.05) and rotation (8.75 against
4.50), where the control points jointly specify position, pose and size. Point control thus helps most where pose matters: rotation, articulation and insertion.

\subsection{Ablation Study on Point Representations}
\label{sec:exp_repr}

With the same training data and 45K updates, the FLUX.2 backbone learns precise control from our Point RoPE design but
hardly any from box coordinates written into the prompt (\cref{tab:repr}). Box coordinates as plain text, or in the layout format produced by the FLUX.3~[klein] prompt upsampler, reach at most 3.51 and 2.11 and hardly follow the points (at most 3\% PCK@1\%). FLUX.3~[klein] base edits well from such layout prompts, but at our data scale, the text format is
not learned; MetaPoint~\cite{zhou2026metapoint} likewise finds coordinates in text weaker than position encodings.
Box corners given as tokens at their rotary positions, adapted from MetaPoint, reach 5.46 and 4.84 and fail most on
\realbench rotation (2.88 against 7.29) and articulation (2.13 against 7.04), since corners do not mark surface points.

\begin{table}[!htbp]
\centering
\footnotesize
\setlength{\tabcolsep}{3.2pt}
\begin{tabular}{@{}l ccc ccc cc@{}}
\toprule
& \multicolumn{3}{c}{\renderbench} & \multicolumn{3}{c}{\realbench} & \multicolumn{2}{c}{Cost} \\
\cmidrule(lr){2-4}\cmidrule(lr){5-7}\cmidrule(l){8-9}
Point encoding & Prec. & PCK & Ident. & Prec. & PCK & Ident. & Train & Infer. \\
\midrule
Box coordinates as text & 2.72 & 2.3 & 6.73 & 1.71 & 0.9 & 4.77 & 800 & 5.2 \\
Boxes in layout format & 3.51 & 3.0 & 6.80 & 2.11 & 0.9 & 4.93 & 800 & 5.2 \\
MetaPoint$^{*}$~\cite{zhou2026metapoint} & 5.46 & 14.7 & 6.71 & 4.84 & 7.6 & 6.08 & 800 & 5.2 \\
RGB overlay & 7.64 & 38.7 & 8.02 & 7.36 & 49.9 & 7.27 & 800 & 5.2 \\
Point maps & \textbf{8.16} & 42.2 & \textbf{8.43} & \textbf{8.10} & 58.1 & \textbf{8.02} & 2,400 & 24.6 \\
\midrule
Point RoPE (ours) & 8.14 & \textbf{43.5} & 8.40 & \textbf{8.10} & \textbf{61.0} & 7.97 & 800 & 5.2 \\
 
\bottomrule
\end{tabular}
\caption{\textbf{Ablation study on various point representations.} The Point RoPE row is our full model of \cref{tab:general}. MetaPoint$^{*}$: our
reimplementation. PCK: PCK@1\% (\%), the share of moving points that end within 1\% of the image diagonal of their targets. Ident.: object consistency. Train: estimated H100 GPU-hours for 45K updates. Infer.: measured seconds per $1024\times768$ edit on one H100. }
\label{tab:repr}
\end{table}

An RGB overlay, the guide we also give the three commercial editors, reaches 7.64 and 7.36 and follows the points
less closely (49.9\% against 61.0\% PCK@1\% on \realbench). Point maps fed as extra input images are as precise as
Point RoPE but take three to six times as many condition-image tokens (6,144 against 1,024 for a single-image edit), about three times the estimated training compute and 4.7 times the inference time (24.6 against 5.2 seconds). Point RoPE thus matches the precision of point maps at the training and inference cost of the text and overlay encodings. The model relies on the shared point-pair index to bind each source point to its target: when we cycle the indices of the target points at inference and keep all coordinates fixed, PCK@1\% drops from 52.16\% to 23.74\% and precision from 7.98 to 5.21 on the 709 \renderbench and \realbench cases with target points (\suppref{supp:pair-index-intervention}{J}).

\subsection{Ambiguity Resolution}
\label{sec:exp_inputs}\label{sec:exp_points}

\begin{figure}[!htbp]
\centering
\includegraphics[width=\linewidth]{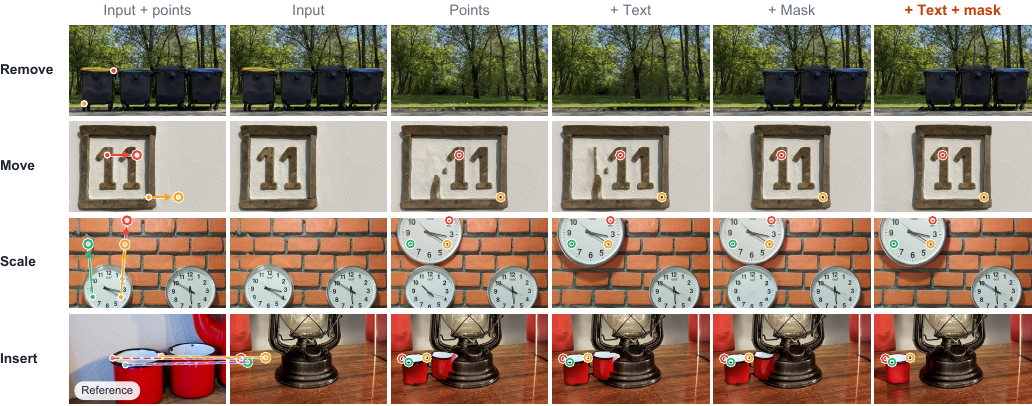}
\includegraphics[width=\linewidth]{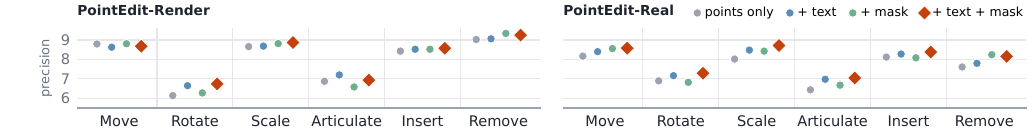}
\caption{\textbf{Effect of points, text and mask as controls.} Using the same model, results on \realbench are generated by providing points only, + text, + mask, and + text +
mask; dots mark the source points and rings mark the target points. Bottom: edit precision per task.}
\label{fig:inputs}
\end{figure}

With text and mask removed at test time from the FLUX.2 model, precision drops to 7.94 and 7.63 from 8.14 and 8.10 (\cref{tab:general}).
Text and mask fix different ambiguities that points leave open (\cref{fig:inputs}).

\para{Mask resolves the region of control.} Without the mask, removal erases all four look-alike bins and move shifts only the
numerals of a plaque (\cref{fig:inputs}, rows 1 and 2). When added to the points alone, mask control gains most on \realbench removal (+0.63).

\para{Text resolves the edit type.} The same control points can correspond to a move or a copy, or a hinge motion or a deformation. Without text, the clock is copied instead of moved and enlarged (\cref{fig:inputs}, row 3), and only text and mask together insert a single cup rather than both cups in the reference (\cref{fig:inputs}, row 4). When added to the points alone, text gains most on \realbench articulation (+0.54).

\begin{figure}[!htbp]
\centering
\includegraphics[width=0.9\linewidth]{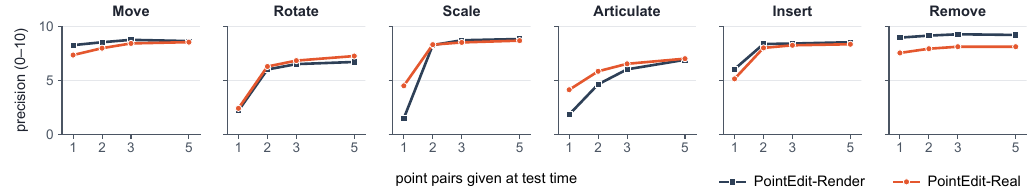}
\caption{\textbf{Number of input point pairs.} Edit precision on \renderbench (dark blue) and \realbench (red) with one to
five point pairs. For removal, counts refer to source points only.}
\label{fig:points}
\end{figure}

\para{Number and placement of point pairs.} As expected, one source--target pair suffices for movement and one source point for removal, while a second determines scaling, insertion and most of rotation, and further pairs help with rotation and articulation (\cref{fig:points}).

Furthermore, \textit{where} the points lie matters more than how many: on 291 \renderbench cases, two spread-out pairs beat five clustered ones (6.29 against 5.42), and spreading five
pairs instead of clustering them raises precision to 7.60. Both number and placement matter: additional pairs improve precision, while spreading them across the object constrains its pose more effectively than clustering them.

\begin{figure}[!htbp]
\centering
\includegraphics[width=0.82\linewidth]{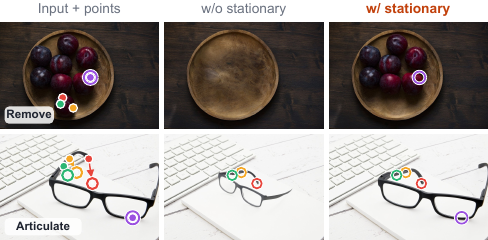}
\caption{\textbf{Stationary points.} Same model and seed with and without stationary points marked in purple. Stationary points help resolve region and task ambiguity.}
\label{fig:stationary_main}
\end{figure}

\para{Stationary points.} Stationary points keep nearby content in place: without them, the removal erases every
plum, and \method shrinks, shifts and turns the whole glasses instead of folding one temple (\cref{fig:stationary_main}). We retry 231 previously failed edits with and without stationary points using two seeds per condition (\cref{tab:stationary_main}). We average each metric over both seeds. The stationary points raise precision from 5.89 to 6.53 and background consistency from 8.48 to 9.04, most for removal, articulation and insertion, but not for rotation. Across the two held-out seeds, stationary points improve precision (6.19 to 6.62, 95\% interval of the difference $[0.20, 0.68]$, \cref{tab:supp_stationary_heldout}).
Text, mask, the number and placement of the point pairs and stationary points thus each resolve a different ambiguity.

\begin{table}[!htbp]
\centering\footnotesize\setlength{\tabcolsep}{6pt}
\begin{tabular}{@{}l ccccc@{}}
\toprule
Retry & Prec.$\uparrow$ & Ident.$\uparrow$ & BG$\uparrow$ & PCK@1\%$\uparrow$ & BG PSNR$\uparrow$ \\
\midrule
Without & 5.89 & 6.70 & 8.48 & 23.9 & 34.6 \\
With stationary & \textbf{6.53} & \textbf{6.99} & \textbf{9.04} & \textbf{24.9} & \textbf{36.1} \\
 
\bottomrule
\end{tabular}
\caption{\textbf{Stationary points fix failed edits.} Retries of the 231 failed edits without and with stationary points. Average over 2 seeds.}
\label{tab:stationary_main}
\end{table}

\FloatBarrier
\subsection{Generalization to Real Images}
\label{sec:exp_transfer}\label{sec:exp_prior}\label{sec:exp_public}\label{sec:exp_external}

Trained only on synthetic renders, \method is more precise on \realbench than every general-purpose editor (\cref{tab:general}), including on insertions across two photographs and on articulated/deformed real objects (7.04 vs 5.54 for GPT-Image-2.5). The same renders raise FLUX.2 [klein] 4B from 2.41 and 2.67 to 8.14 and 8.10, and FLUX.3~[klein]~\cite{bfl2026flux3klein} from 6.80 and 7.87 to 8.45 and 8.64 (\cref{tab:general}). 

\para{Public benchmarks.} We further evaluate our model on 18 public benchmarks for movement, insertion, removal,
dragging, general 2D editing, 3D-aware editing and light editing: ObjectMover-A~\cite{yu2025objectmover}, VOCEdits~\cite{schouten2025poem},
PaintBench~\cite{xu2026paintbench}, SpatialEdit~\cite{xiao2026spatialedit}, DreamEditBench~\cite{li2023dreamedit},
ComplexCompo~\cite{lu2026shine}, TF-ICON~\cite{lu2023tficon}, OBER-Test, OBER-Wild,
RORD-Val~\cite{zhao2026objectclear,sagong2022rord}, OmniPaint~\cite{yu2025omnipaint}, DragBench~\cite{shi2024dragdiffusion},
ReD~\cite{zhou2026dragflow}, Drag100~\cite{zhang2025gooddrag}, OBJect3DIT~\cite{michel2023object3dit},
3DEditBench~\cite{lee2025lras}, GSI-Bench~\cite{zhu2026gsibench} and LightMover~\cite{zhou2026lightmover}. Drag-based editors,
which cannot insert or remove, are compared only on the drag benchmarks. \Cref{tab:external} summarizes a subset of comparisons; the full comparison is in \suppref{sec:supp_external}{A}.
As shown, \method gains most in geometric accuracy. Training on synthetic renders alone thus transfers both to real photographs and to public benchmarks.

\begin{table}[!htbp]
\centering\footnotesize\setlength{\tabcolsep}{6pt}
\begin{tabular}{@{}l l l c c@{}}
\toprule
Benchmark & Prior method & Metric & Prior & \method \\
\midrule
\multicolumn{5}{@{}l}{\emph{Move}} \\
ObjectMover-A & RoPEMover$^{\dagger}$ & DreamSim$\downarrow$ & 0.124 & \textbf{0.119} \\
\midrule
\multicolumn{5}{@{}l}{\emph{2D edit}} \\
VOCEdits & POEM$^{\dagger}$ & IoU$\uparrow$ & 0.421 & \textbf{0.733} \\
\midrule
\multicolumn{5}{@{}l}{\emph{Insertion}} \\
DreamEditBench & SHINE$^{\dagger}$ & DreamSim$\downarrow$ & 0.386 & \textbf{0.303} \\
TF-ICON & TF-ICON$^{\dagger}$ & DINOv2$\uparrow$ & 0.854 & \textbf{0.894} \\
ObjectMover-A & Insert Anything$^{\dagger}$ & PSNR$\uparrow$ & 26.86 & \textbf{27.40} \\
\midrule
\multicolumn{5}{@{}l}{\emph{Removal}} \\
OBER-Test & ObjectClear$^{\ddagger}$ & LPIPS$\downarrow$ & 0.034 & \textbf{0.026} \\
OBER-Wild & ObjectClear$^{\ddagger}$ & ReMOVE+$\uparrow$ & 0.847 & \textbf{0.900} \\
RORD-Val & ObjectClear$^{\ddagger}$ & PSNR$\uparrow$ & 26.24 & \textbf{27.72} \\
\midrule
\multicolumn{5}{@{}l}{\emph{Drag}} \\
ReD & DragFlow$^{\ddagger}$ & MD$_1\downarrow$ & 19.81 & \textbf{13.80} \\
Drag100 & GoodDrag$^{\dagger}$ & DAI$\downarrow$ & 0.0731 & \textbf{0.0451} \\
 
\bottomrule
\end{tabular}
\caption{\textbf{Public benchmarks.} Comparison with the strongest prior method. PointEdit uses FLUX.2. $^{\dagger}$Official code; $^{\ddagger}$author-released images.}
\label{tab:external}
\end{table}

\subsection{Agreement between Human and VLM Judges}
\label{sec:exp_user}

To assess the reliability of VLM judges, we performed a user study with eight participants, who rated 100 \realbench edits from \method, GPT-Image-2.5, Nano Banana~2 and FLUX.3~[klein] base,
with method names hidden, labeling each output as best, comparable or worst for editing accuracy and consistency.
GPT-6.1-sol correlates more closely with the mean human ratings than Qwen3.8-27B on both
criteria (\cref{tab:user_judge}), so we use it as the primary judge; the two judges correlate at $r=0.72$--$0.78$
on the benchmark outputs (\suppref{sec:supp_qwen}{F.6}).
In a second blind study, eight participants clicked a landmark, chosen from the source and ground-truth target images before any output was shown, in the outputs of \method (FLUX.3) and FLUX.3~[klein] base on 16 rotation and 16 articulation edits of \renderbench. We count unlocatable landmarks as misses. Within 1\% of the image diagonal, the hit rate across 256 observations per model is 47.3\% for \method and 3.1\% for the base model (difference of 44.1 percentage points, 95\% interval $[30.9, 57.4]$, \suppref{supp:landmark-localization}{F.5}).

\begin{table}[!htbp]
\centering
\footnotesize
\setlength{\tabcolsep}{4pt}
\begin{tabular}{@{}l ccc@{}}
\toprule
Human rating  & GPT-6.1-sol & Qwen3.8-27B & Human halves \\
\midrule
Editing accuracy & \textbf{0.82} {\scriptsize[0.79,\,0.86]} & 0.61 {\scriptsize[0.55,\,0.67]} & 0.89 \\
Consistency    & \textbf{0.55} {\scriptsize[0.48,\,0.62]} & 0.45 {\scriptsize[0.35,\,0.53]} & 0.88 \\
\bottomrule
\end{tabular}
\caption{
\textbf{GPT-6.1-sol agrees more closely with humans than Qwen3.8-27B.} Pearson correlation with the mean
human ratings on \realbench outputs with valid scores (400 for GPT-6.1-sol and 395 for Qwen3.8-27B), with 95\% intervals from resampling cases. Human halves: Spearman--Brown-corrected split-half reliability, averaged over random splits of the eight participants into two groups of four.}
\label{tab:user_judge}
\end{table}
\section{Conclusion}
\label{sec:conclusion}

We show that sparse control points, learned from exact correspondences, give precise object-level geometric control in various image editing tasks. 
With each point as one token at its own rotary position, an image editor trained only on synthetic data generalizes to real images. Where points leave an edit ambiguous, text specifies the edit type, mask defines the region of control, and stationary points keep nearby content in place. \method is more precise than general-purpose editors on our benchmarks and transfers to 18 public benchmarks, with its largest gains in geometric accuracy.

{
    \small
    \setlength{\bibsep}{2.5pt plus 0.5pt}
    \AtBeginEnvironment{thebibliography}{\interlinepenalty=10000}
    \bibliographystyle{plainnat}
    \bibliography{main}
}

\clearpage
\appendix
\setcounter{figure}{0}
\setcounter{table}{0}
\renewcommand{\thefigure}{S\arabic{figure}}
\renewcommand{\thetable}{S\arabic{table}}
\renewcommand{\theHfigure}{supp.\arabic{figure}}
\renewcommand{\theHtable}{supp.\arabic{table}}
\setcounter{secnumdepth}{3}
\makeatletter
\renewcommand\twocolumn[1][]{#1}
\renewcommand\onecolumn{}
\setlength{\@fptop}{0pt}
\makeatother

\pdfbookmark[0]{Supplementary Material}{supplement}
\noindent{\LARGE\sffamily\bfseries Supplementary Material\par}
\medskip
\makeatletter
\if@twocolumn
  \onecolumn
  \renewcommand\twocolumn[1][]{#1}
  \renewcommand\onecolumn{}
\fi
\makeatother
\definecolor{peOrange}{HTML}{C8501E}\definecolor{peBlue}{HTML}{2F6FA6}\definecolor{peGray}{HTML}{5F6670}
\definecolor{famMove}{HTML}{2F6FB0}\definecolor{famRot}{HTML}{C8501E}\definecolor{famArt}{HTML}{2B8A5E}
\definecolor{famIns}{HTML}{8A5BB8}\definecolor{famArtIns}{HTML}{B8901E}\definecolor{famRem}{HTML}{5F6670}
\providecommand{\famsw}[1]{\textcolor{#1}{\rule{0.62em}{0.62em}}\hspace{0.35em}}
\renewcommand{\thesection}{\Alph{section}}
\setcounter{section}{0}

\section{Public Benchmarks}
\label{sec:supp_external}

Unless stated otherwise, numbers for \method refer to the
FLUX.2~[klein]~4B model with the exponential moving average (EMA) of its weights after 45K steps, given points, text and mask. Differences and paired estimates are computed from unrounded scores. Tables report rounded values.

We compare \method with prior editors on 18 public benchmarks: moves and 2D edits, insertion, removal, drag
editing, and 3D-aware edits and lighting. Each caption gives the number of cases, and each table lists prior
methods reported by the benchmark paper and the ones we evaluated. \Cref{tab:supp_public_overview} lists the benchmarks with their tables and figures, and \cref{tab:supp_public_metrics} defines every metric of these tables and gives its
direction.

\par\medskip\noindent
\begin{minipage}{\linewidth}
\captionsetup{type=table}
\centering\footnotesize\setlength{\tabcolsep}{4pt}
\begin{tabular}{@{}l l l l@{}}
\toprule
Task & Benchmark & Tables & Figures \\
\midrule
Moves and 2D edits & ObjectMover-A (move, insertion, removal) & \ref{tab:ext_objectmovermove}, \ref{tab:ext_objectmoverinsert}, \ref{tab:ext_objectmoverremove} & \ref{fig:supp_pubgal_more} (removal) \\
 & VOCEdits & \ref{tab:ext_vocedits} & \ref{fig:supp_public_moves} \\
 & PaintBench & \ref{tab:ext_paintbench} & \ref{fig:supp_pubgal_more} \\
 & SpatialEdit & \ref{tab:supp_spatialedit} & \ref{fig:supp_public_moves} \\
\midrule
Insertion & DreamEditBench (addition, replacement) & \ref{tab:ext_dreamadd}, \ref{tab:ext_replacement} & \ref{fig:supp_pubgal_insertion} (addition) \\
 & ComplexCompo & \ref{tab:ext_complex} & \ref{fig:supp_pubgal_insertion} \\
 & TF-ICON & \ref{tab:ext_tficon} & \ref{fig:supp_pubgal_insertion} \\
\midrule
Removal & OBER-Test & \ref{tab:ext_ober} & \ref{fig:supp_public_removal}, \ref{fig:supp_pubgal_removal} \\
 & OBER-Wild & \ref{tab:ext_oberwild} & \ref{fig:supp_pubgal_removal} \\
 & RORD-Val & \ref{tab:ext_rord343} & \ref{fig:supp_pubgal_removal} \\
 & OmniPaint (two splits) & \ref{tab:ext_omni300}, \ref{tab:ext_omni1000} & \ref{fig:supp_public_removal} (RORD), \ref{fig:supp_pubgal_more} \\
\midrule
Drag editing & DragBench (SR, DR) & \ref{tab:ext_moredrag} & \ref{fig:supp_pubgal_drag} \\
 & ReD & \ref{tab:ext_reddragflow} & \ref{fig:supp_public_drag}, \ref{fig:supp_pubgal_drag} \\
 & Drag100 & \ref{tab:ext_drag100} & -- \\
\midrule
3D-aware edits and lighting & GSI-Bench (real, synthetic) & \ref{tab:ext_gsifinalgsireal}--\ref{tab:ext_gsifinalgsisynbathroom} & \ref{fig:supp_public_3d} (real), \ref{fig:supp_pubgal_more} (room, bathroom) \\
 & OBJect3DIT & \ref{tab:ext_object3dittranslate}--\ref{tab:ext_object3ditinsert} & \ref{fig:supp_pubgal_more} (removal) \\
 & 3DEditBench & \ref{tab:ext_3deditbench} & -- \\
 & LightMover & \ref{tab:ext_lightmover} & \ref{fig:supp_public_3d} \\
\bottomrule
\end{tabular}

\caption{\textbf{Public benchmarks and where their results appear.} Table and figure numbers refer to this supplement.}
\label{tab:supp_public_overview}
\end{minipage}\par\medskip

\begin{table}[!htb]%
\centering\footnotesize\setlength{\tabcolsep}{3pt}
\begin{tabular}{@{}p{0.19\linewidth} p{0.23\linewidth} p{0.47\linewidth} c@{}}
\toprule
Metric & Benchmark & What it measures & Dir. \\
\midrule
PSNR, SSIM / LPIPS & ObjectMover-A, OBER, RORD, OmniPaint, OBJect3DIT, 3DEditBench, LightMover & pixel and structural agreement / perceptual distance to the ground truth (on the edited-object region for OBJect3DIT) & $\uparrow$\,/\,$\downarrow$ \\
BG PSNR, SSIM / LPIPS & OBER, RORD, DreamEditBench, ComplexCompo, TF-ICON & the same on the background only, against the ground truth or the input & $\uparrow$\,/\,$\downarrow$ \\
CLIP dist. & OBER-Test, RORD-Val & CLIP feature distance to the ground truth & $\downarrow$ \\
DINO, CLIP / DreamSim & ObjectMover-A, LightMover (DINO ${\times}100$, CLIP logit) & feature similarity / distance to the ground truth on the edited regions & $\uparrow$\,/\,$\downarrow$ \\
\midrule
CLIP-I, DINOv2, IRF / DreamSim & DreamEditBench, ComplexCompo, TF-ICON & similarity / distance of the inserted object to the reference image (IRF: instance retrieval features) & $\uparrow$\,/\,$\downarrow$ \\
CLIP-T, CSD, Aes & TF-ICON & text agreement, style similarity (contrastive style descriptors, CSD), predicted aesthetics & $\uparrow$ \\
ImageReward, VisionReward, HPSv3, UnifiedReward & DreamEditBench, ComplexCompo & learned human-preference scores of image quality & $\uparrow$ \\
sub., back., Overall & DreamEditBench (replacement) & similarity to the reference subject and to the source background, their combination & $\uparrow$ \\
\midrule
ReMOVE+ & OBER-Wild & consistency of the filled region with the output / input background, without ground truth & $\uparrow$ \\
FID, CMMD & OmniPaint & distance between output and ground-truth image distributions & $\downarrow$ \\
CFD (context-aware feature deviation) & OmniPaint & object-like content left in the removed region and mismatch with its surroundings & $\downarrow$ \\
\midrule
IoU & VOCEdits & overlap of the edited object's mask with the target mask & $\uparrow$ \\
Task \% & PaintBench & correctly edited pixels over the pixels that require an edit plus the pixels changed outside the edit region, averaged over 11 color thresholds & $\uparrow$ \\
\midrule
DAI (dragging accuracy index) & Drag100 & difference between the source patch of the input and the target patch of the output & $\downarrow$ \\
MD / CP, PF & DragBench & distance of the moved content to the target points / GPT-4o judged concept preservation and prompt following & $\downarrow$\,/\,$\uparrow$ \\
MD1, MD2 & ReD & distance of the dragged content to its target, at points and around region centroids & $\downarrow$ \\
IF-BG, IF-S2T / IF-S2S & ReD & similarity of the background, of the moved content to its source / of the source region before and after & $\uparrow$\,/\,$\downarrow$ \\
\midrule
IC, SA, AC, EL, Avg & GSI-Bench & instruction compliance, spatial accuracy, appearance consistency, edit locality, mean & $\uparrow$ \\
EA & 3DEditBench & edit adherence: IoU of the edited object's mask with the ground truth & $\uparrow$ \\
Moving & SpatialEdit & placement accuracy of the moved object with judged fidelity & $\uparrow$ \\
\bottomrule
\end{tabular}

\caption{\textbf{Metrics of the public benchmarks}, as defined by the paper that introduced each benchmark or its
released evaluator.}
\label{tab:supp_public_metrics}
\end{table}

Rows marked $^{\S}$ are published results. $^{\dagger}$ marks baselines we ran (official code or API) and $^{\ddagger}$ released outputs we scored with
the benchmark's evaluator. In each column the best value is in bold and the second best is underlined. \Cref{tab:supp_point_sources} lists where our points come from on each benchmark and what the
benchmark gives to the other methods. Removal benchmarks use source points only.
Every table reports both models. With the benchmark-specific controls in \cref{tab:supp_point_sources}, our FLUX.2 model
has the lowest drag distance on DragBench and the lowest DAI on Drag100. On ReD, our model obtains the lowest drag distance using only the released point pairs (\cref{tab:external}).
Our models also obtain the best scores on 3DEditBench and SpatialEdit moves and the highest PSNR on OBER-Test,
RORD-Val and both OmniPaint splits. With points derived from the released target box,
both models exceed every prior method in PSNR and DINO on ObjectMover-A move and insertion.
The ObjectMover-A rows in \cref{tab:external} use points mapped from the released target box.
With the target box shared by the compared methods, the FLUX.2 model reaches a DreamSim distance of
0.119 against 0.124 for RoPEMover on moves and a PSNR of 27.40 against 26.86\,dB for Insert Anything on insertion
(\cref{tab:ext_objectmovermove,tab:ext_objectmoverinsert}).

\begin{table}[!htb]
\centering\footnotesize\setlength{\tabcolsep}{4pt}
\begin{tabular}{@{}p{0.27\linewidth} p{0.38\linewidth} p{0.29\linewidth}@{}}
\toprule
Our target points & Benchmarks & Other methods receive \\
\midrule
Drag points released with the benchmark (ReD: completed to at least five point pairs with points moved by the released region transforms) & ReD, DragBench, Drag100 & the released drag points (DragFlow: the released regions) \\
Point correspondences released with the benchmark & 3DEditBench & an object point and the 3D transform \\
Target box or placement released with the benchmark & DreamEditBench addition, ComplexCompo, TF-ICON, LightMover, SpatialEdit moves & the same box \\
Automatic: three fixed points of the source mask mapped into the released target box & ObjectMover-A move and insertion (automatic-point rows) & the same box \\
Automatic: source-mask points moved to the requested position, or with horizontal offsets from the source-mask center scaled by the cosine of the requested yaw & OBJect3DIT translation and rotation & a target point or angle (3DIT) \\
Automatic: one target point at the requested position in the input image & OBJect3DIT insertion & the requested position (3DIT) \\
Box of the object to replace & DreamEditBench replacement & the source image and subject \\
Automatic: source-mask points moved, rotated or scaled by the amount stated in the request, or, for some requests, placed at the target placement of the benchmark & GSI-Bench (move, rotate, scale) & the image and text \\
The benchmark's transform or generating program & VOCEdits (released affine transform), PaintBench & the image and text \\
Ground-truth target image & ObjectMover-A move and insertion (ground-truth-point rows) & the target box \\
None (source points inside the object mask) & ObjectMover-A removal, OBER-Test, RORD-Val, OBER-Wild, OmniPaint & the object mask (with an effect mask for rows marked $^{e}$) \\
None (source points inside the object mask) & GSI-Bench removal & the image and text \\
None (source points inside the object mask) & OBJect3DIT removal & the object location (3DIT) \\
\bottomrule
\end{tabular}
\caption{\textbf{Where our points come from on the public benchmarks.} Each row gives the source of our points and the controls the other methods receive. Automatic points are computed by one fixed rule per benchmark from the inputs listed in its row.}%
\label{tab:supp_point_sources}
\end{table}

\para{Moves and 2D edits.} For ObjectMover-A~\cite{yu2025objectmover} moves, we derive points from the released target
box that RoPEMover~\cite{oztas2026ropemover} also receives. \method on FLUX.2 achieves a DreamSim distance of 0.119
against 0.124 for RoPEMover. It reaches 0.111 with correspondences from the target image
(\cref{tab:ext_objectmovermove}). On VOCEdits~\cite{schouten2025poem}, the FLUX.2 model reaches a mask IoU of 0.733 against 0.421 for POEM on the same 2,682 cases (\cref{tab:ext_vocedits}). \Cref{fig:supp_public_moves} shows VOCEdits (FLUX.3) and SpatialEdit (FLUX.2) examples. On PaintBench~\cite{xu2026paintbench}, our FLUX.2 model leads on all five geometric transforms. The scores are
26.68 against 17.5 for GPT-Image-2 on translation and 21.13 against 13.2 on rotation (FLUX.2) (\cref{tab:ext_paintbench}). SpatialEdit object moves are reported in \cref{tab:supp_spatialedit}.

\para{Insertion.} On ObjectMover-A insertion, with points derived from the released target box, \method on FLUX.3
reaches 27.53\,dB against 26.86\,dB for Insert Anything~\cite{song2026insertanything}. It reaches 28.57\,dB with
correspondences from the target image (\cref{tab:ext_objectmoverinsert}). On
DreamEditBench~\cite{li2023dreamedit} additions, the FLUX.2 model leads all prior methods on the reference-identity metrics (DreamSim
0.303 against 0.386 for SHINE~\cite{lu2026shine}, \cref{tab:ext_dreamadd}). On ComplexCompo~\cite{lu2026shine}, our models preserve the background best (BG LPIPS 0.0139 for FLUX.2, BG SSIM 0.906 for
FLUX.3, \cref{tab:ext_complex}). On TF-ICON~\cite{lu2023tficon},
\method preserves the reference better (DINOv2 0.894 against 0.854). With the metrics of
the original paper on its 237 photorealistic cases, the FLUX.2 model has a lower background LPIPS than TF-ICON run with the
same evaluator (0.0148 against 0.0635, \cref{tab:ext_tficon,fig:supp_pubgal_insertion}). On DreamEditBench replacement, the FLUX.2 model keeps the
reference subject closer than our run of DreamEdit (DINO 0.582 against 0.541, \cref{tab:ext_replacement}).

\para{Removal.} On ObjectMover-A removal, the FLUX.2 model leads on DINO, CLIP and DreamSim (\cref{tab:ext_objectmoverremove}). \method leads on PSNR on OBER-Test (34.35 against
33.04\,dB for ObjectClear~\cite{zhao2026objectclear}), RORD-Val~\cite{sagong2022rord} (27.72 against 26.24\,dB)
and both OmniPaint~\cite{yu2025omnipaint} splits (\cref{tab:ext_ober,tab:ext_rord343,tab:ext_omni300,tab:ext_omni1000,fig:supp_public_removal}). The FLUX.2 model leads on the reference-free ReMOVE+ score of OBER-Wild (0.900 against 0.847 for ObjectClear, \cref{tab:ext_oberwild,fig:supp_pubgal_removal}).

\para{Drag editing.} The FLUX.2 model moves the dragged content closer to the target points than all prior methods:
On ReD~\cite{zhou2026dragflow}, MD$_1$ is 13.80 with the released point pairs used in \cref{tab:external} and 11.75 with additional pairs. DragFlow scores 19.46 as published and 19.81 when rescored by us (\cref{tab:ext_reddragflow,fig:supp_public_drag}). The drag distances (MD) on DragBench-SR and DragBench-DR~\cite{lu2024regiondrag} are 16.32 and 18.12 pixels against 18.54 and 20.03 for LongCat-Image-Edit with MoRe-Drag
(\cref{tab:ext_moredrag,fig:supp_pubgal_drag}). %
On Drag100, the FLUX.2 model has the
lowest DAI at all four patch radii $\gamma$ (0.0451 at $\gamma{=}5$ against 0.0731 for GoodDrag~\cite{zhang2025gooddrag}, 0.067
as published), and the FLUX.3 model is second at $\gamma{=}1$ and $\gamma{=}5$ (\cref{tab:ext_drag100}).

\para{3D-aware edits and lighting.} On the real split of GSI-Bench~\cite{zhu2026gsibench}, the FLUX.2 model reaches an average score of 50.53 against 43.52 for Emu3.5 (\cref{tab:ext_gsifinalgsireal,fig:supp_public_3d}). On the synthetic splits (\cref{tab:ext_gsifinalgsisyntabletop,tab:ext_gsifinalgsisynroom,tab:ext_gsifinalgsisynbathroom}), the FLUX.3 model leads on tabletop and bathroom (60.01 and 31.12).
For OBJect3DIT~\cite{michel2023object3dit}, we normalize RGBA values to the palette range before decoding the instance masks,
then use the released evaluator's object-region scoring and full-image fallback for empty masks. Both models have a higher SSIM
and a lower LPIPS than 3DIT on translation and rotation, outperform every 3DIT variant on all three metrics of removal (examples in \cref{fig:supp_pubgal_more}), and
have a higher SSIM than every 3DIT variant on insertion (\cref{tab:ext_object3dittranslate,tab:ext_object3ditrotate,tab:ext_object3ditremove,tab:ext_object3ditinsert}).
On 3DEditBench~\cite{lee2025lras}, the FLUX.3 model reaches 24.46\,dB PSNR and an edit adherence of 0.879 against 23.12\,dB and 0.827 for P3Sim
(\cref{tab:ext_3deditbench}).
On LightMover~\cite{zhou2026lightmover}, \method relocates light sources (\cref{tab:ext_lightmover,fig:supp_public_3d}).
\Cref{fig:supp_pubgal_removal,fig:supp_pubgal_insertion,fig:supp_pubgal_drag} show further cases side by side with
ObjectClear, SHINE, TF-ICON, DragFlow and GoodDrag, and \cref{fig:supp_pubgal_more} adds examples from
ObjectMover-A removal, OmniPaint, PaintBench, the GSI-Bench room and bathroom
splits and OBJect3DIT removal.

\para{SpatialEdit.}\label{sec:supp_partial} On SpatialEdit~\cite{xiao2026spatialedit} object moves, the FLUX.3 model
reaches a moving score of 0.736 against 0.673 for SpatialEdit, the model released with the benchmark, and 0.373 for the
best general-purpose editor, LongCat-Image-Edit (FLUX.2: 0.683, \cref{tab:supp_spatialedit}).

\onecolumn
\begingroup\raggedbottom
\subsection{Moves and 2D Geometric Edits}

\par\addvspace{9pt}\noindent
\begin{minipage}[t]{\linewidth}
\vspace{0pt}
\captionsetup{type=table}
\centering\footnotesize\setlength{\tabcolsep}{3pt}
\begin{adjustbox}{max width=\linewidth}
\begin{tabular}{@{}l cccc@{}}
\toprule
Method & PSNR dB $\uparrow$ & DINO $\uparrow$ & CLIP $\uparrow$ & DreamSim $\downarrow$ \\
\midrule
RoPEMover (official code)$^{\dagger}$ & 25.34 & 86.57 & 93.42 & 0.124 \\
ObjectMover$^{\ddagger}$ & 25.27 & 85.09 & 93.31 & 0.142 \\
FLUX.2 [klein] 4B (base)$^{\dagger}$ & 25.21 & 85.67 & 93.44 & 0.142 \\
FLUX.2 [klein] 4B (distilled)$^{\dagger}$ & 24.04 & 85.30 & 93.34 & 0.144 \\
MagicFixup$^{\S}$ & 23.82 & 78.49 & 91.06 & 0.198 \\
AnyDoor~\cite{chen2024anydoor}$^{\S}$ & 21.86 & 69.32 & 88.95 & 0.289 \\
Paint-by-Example$^{\S}$ & 20.83 & 55.46 & 85.23 & 0.420 \\
3DIT$^{\S}$ & 19.72 & 45.30 & 81.69 & 0.514 \\
DragAnything$^{\S}$ & 16.36 & 55.56 & 84.44 & 0.411 \\
\midrule
\method\ (FLUX.2, ground-truth points) & \underline{27.09} & \textbf{88.62} & \textbf{94.51} & \textbf{0.111} \\
\method\ (FLUX.3, ground-truth points) & \textbf{27.37} & \underline{88.10} & \underline{94.31} & \underline{0.117} \\
\method\ (FLUX.2, automatic points) & 26.16 & 87.80 & 94.13 & 0.119 \\
\method\ (FLUX.3, automatic points) & 26.32 & 87.42 & 93.99 & 0.124 \\
\bottomrule
\end{tabular}
\end{adjustbox}
\caption{\textbf{ObjectMover-A, move} (200 cases per task, 200 shared scenes across the three tasks). With either point source, both \method models outperform every prior method on PSNR, DINO and CLIP, and our FLUX.2 model also on DreamSim (0.111 with ground-truth points and 0.119 with automatic points, against 0.124 for RoPEMover). Ground-truth points come from the ground-truth target image. Automatic points map three fixed points of the source mask into the target box of the benchmark, which RoPEMover also receives (\cref{tab:supp_point_sources}).}
\label{tab:ext_objectmovermove}
\end{minipage}\par

\par\addvspace{9pt}\noindent
\begin{minipage}[t]{\linewidth}
\vspace{0pt}
\captionsetup{type=table}
\centering\footnotesize\setlength{\tabcolsep}{3pt}
\begin{adjustbox}{max width=\linewidth}
\begin{tabular}{@{}l c@{}}
\toprule
Method & IoU $\uparrow$ \\
\midrule
POEM$^{\dagger}$ & 0.421 \\
POEM$^{\S}$ & 0.384 \\
POEM + SDXL refiner$^{\S}$ & 0.376 \\
LEDITS++$^{\S}$ & 0.350 \\
InstructPix2Pix$^{\S}$ & 0.343 \\
TurboEdit$^{\S}$ & 0.338 \\
\midrule
\method\ (FLUX.2) & \textbf{0.733} \\
\method\ (FLUX.3) & \underline{0.657} \\
\bottomrule
\end{tabular}
\end{adjustbox}
\caption{\textbf{VOCEdits} (2,682 cases). Our FLUX.2 model reaches an IoU of 0.733, against 0.421 for POEM under the same evaluator. Our target points come from the released transform of the benchmark (\cref{tab:supp_point_sources}). $^{\S}$IoU of the original paper on its 921 cases. The other rows use the released evaluator on 2,682 cases.}
\label{tab:ext_vocedits}
\end{minipage}\par

\par\addvspace{9pt}\noindent
\begin{minipage}[t]{\linewidth}
\vspace{0pt}
\captionsetup{type=table}
\centering\footnotesize\setlength{\tabcolsep}{3pt}
\begin{adjustbox}{max width=\linewidth}
\begin{tabular}{@{}l ccccccccccc@{}}
\toprule
Method & \shortstack{Translation\\\% $\uparrow$} & \shortstack{Rotation\\\% $\uparrow$} & \shortstack{Reflection\\\% $\uparrow$} & \shortstack{Scaling\\\% $\uparrow$} & \shortstack{Shearing\\\% $\uparrow$} & \shortstack{Removal\\\% $\uparrow$} & \shortstack{Copying\\\% $\uparrow$} & \shortstack{Comparison\\\% $\uparrow$} & \shortstack{Ordering\\\% $\uparrow$} & \shortstack{Pattern\\\% $\uparrow$} & \shortstack{Counting\\\% $\uparrow$} \\
\midrule
GPT-Image-2$^{\S}$ & 17.5 & 13.2 & 9.1 & 7.8 & 7.8 & \textbf{50.6} & \underline{13.9} & 10.7 & 21 & \textbf{13.7} & \underline{14.9} \\
Nano Banana 2$^{\S}$ & 12.3 & 7.6 & 4.4 & 3 & 3.1 & \underline{45.8} & \textbf{14} & 16.1 & 20 & \underline{13.4} & \textbf{16.3} \\
Nano Banana 1$^{\S}$ & 9.6 & 7.1 & 5.1 & 4.6 & 4.4 & 38.2 & 12.8 & 14.3 & 18.2 & 8.7 & 14.8 \\
Qwen-Image-Edit-2511$^{\S}$ & 5.3 & 5.5 & 3 & 1.9 & 1.4 & 31.7 & 6 & 12.9 & 8 & 8 & 8.4 \\
FLUX.2-dev$^{\S}$ & 4.5 & 5.6 & 4 & 0.8 & 1.6 & 21.1 & 1.4 & 6.2 & 6.2 & 5.4 & 1.6 \\
LongCat-Image-Edit$^{\S}$ & 3.9 & 2.9 & 2.5 & 0.7 & 1.2 & 18.7 & 3.2 & 7.5 & 4.5 & 0.9 & 2.2 \\
BAGEL~\cite{bagel2025}$^{\S}$ & 3.6 & 4 & 1.8 & 1 & 1.4 & 27.5 & 4.9 & 4.2 & 5.1 & 4.4 & 5.5 \\
FLUX.2-klein-9B$^{\S}$ & 3 & 1.9 & 1.1 & 0.8 & 0.5 & 22.6 & 4.5 & 8.2 & 1.8 & 3.2 & 2.3 \\
FLUX.1-Kontext-dev$^{\S}$ & 2.7 & 3 & 2.7 & 1.8 & 1.8 & 24.1 & 0.8 & 6 & 3.9 & 2.3 & 1.9 \\
HunyuanImage-3.0$^{\S}$ & 0.1 & 0.1 & 0.1 & 0.2 & 0 & 2.3 & 0.1 & 0.4 & 0.2 & 0.4 & 0.3 \\
InstructPix2Pix$^{\S}$ & 0 & 0.1 & 0 & 0 & 0 & 3.1 & 0 & 0.5 & 0.1 & 0 & 0 \\
\midrule
\method\ (FLUX.2) & \textbf{26.68} & \textbf{21.13} & \textbf{20.26} & \textbf{15.64} & \textbf{12.84} & 38.32 & 11.87 & \textbf{31.48} & \textbf{26.26} & 7.86 & 13.72 \\
\method\ (FLUX.3) & \underline{26.47} & \underline{15.49} & \underline{16.44} & \underline{13.99} & \underline{10.16} & 33.13 & 9.12 & \underline{28.83} & \underline{25.84} & 12.21 & 9.72 \\
\bottomrule
\end{tabular}
\end{adjustbox}
\caption{\textbf{PaintBench} (11 supported tasks $\times$ 96 cases = 1,056). Our FLUX.2 model leads on seven of the eleven tasks (the five geometric transforms, comparison and ordering). Our points come from the generating program of the benchmark (\cref{tab:supp_point_sources}). Each entry is the mean score over the 11 released color thresholds.}
\label{tab:ext_paintbench}
\end{minipage}\par

\begin{figure*}[!htbp]%
\centering
\includegraphics[width=\linewidth]{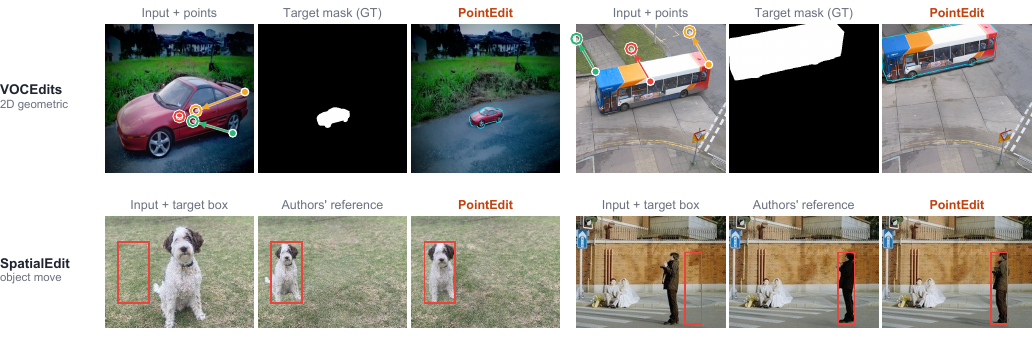}
\caption{\textbf{Point control transfers to object relocation and 2D geometric edits.}
VOCEdits: input with point pairs, target mask and ours (native FLUX.3 inference, target outline drawn on ours). SpatialEdit: input with target box, reference output released with the benchmark, ours (FLUX.2).}
\label{fig:supp_public_moves}
\end{figure*}
\subsection{Insertion}

\par\addvspace{9pt}\noindent
\begin{minipage}[t]{\linewidth}
\vspace{0pt}
\captionsetup{type=table}
\centering\footnotesize\setlength{\tabcolsep}{3pt}
\begin{adjustbox}{max width=\linewidth}
\begin{tabular}{@{}l cccc@{}}
\toprule
Method & PSNR dB $\uparrow$ & DINO $\uparrow$ & CLIP $\uparrow$ & DreamSim $\downarrow$ \\
\midrule
Insert Anything$^{\dagger}$ & 26.86 & 87.17 & 93.14 & 0.126 \\
AnyDoor$^{\dagger}$ & 25.21 & 78.88 & 88.71 & 0.214 \\
ObjectMover$^{\ddagger}$ & 24.99 & 85.71 & 91.42 & 0.152 \\
FLUX.2 [klein] 4B (base)$^{\dagger}$ & 24.47 & 85.62 & 91.63 & 0.147 \\
OmniPaint$^{\dagger}$ & 24.14 & 78.16 & 88.24 & 0.226 \\
AnyDoor$^{\S}$ & 24.10 & 77.49 & 88.33 & 0.223 \\
FLUX.2 [klein] 4B (distilled)$^{\dagger}$ & 23.90 & 84.55 & 91.47 & 0.150 \\
Paint-by-Example$^{\S}$ & 22.64 & 54.80 & 81.81 & 0.457 \\
\midrule
\method\ (FLUX.2, ground-truth points) & \underline{28.15} & \underline{88.29} & \textbf{93.36} & \underline{0.123} \\
\method\ (FLUX.3, ground-truth points) & \textbf{28.57} & \textbf{88.89} & \underline{93.33} & \textbf{0.114} \\
\method\ (FLUX.2, automatic points) & 27.40 & 87.60 & 92.98 & 0.130 \\
\method\ (FLUX.3, automatic points) & 27.53 & 88.17 & 93.07 & \underline{0.123} \\
\bottomrule
\end{tabular}
\end{adjustbox}
\caption{\textbf{ObjectMover-A, insertion} (200 cases per task, 200 shared scenes across the three tasks). With either point source, both \method models have a higher PSNR and DINO than every prior method (PSNR 28.57 with ground-truth points and 27.53 with automatic points for FLUX.3, against 26.86 for Insert Anything). Point sources as in \cref{tab:ext_objectmovermove}. Insertion runs without the mask input.}
\label{tab:ext_objectmoverinsert}
\end{minipage}\par

\par\addvspace{9pt}\noindent
\begin{minipage}[t]{\linewidth}
\vspace{0pt}
\captionsetup{type=table}
\centering\footnotesize\setlength{\tabcolsep}{3pt}
\begin{adjustbox}{max width=\linewidth}
\begin{tabular}{@{}l cccccccccc@{}}
\toprule
Method & CLIP-I $\uparrow$ & DINOv2 $\uparrow$ & IRF $\uparrow$ & DreamSim $\downarrow$ & BG LPIPS $\downarrow$ & BG SSIM $\uparrow$ & ImageReward $\uparrow$ & VisionReward $\uparrow$ & HPSv3 $\uparrow$ & UnifiedReward $\uparrow$ \\
\midrule
SHINE$^{\dagger}$ & 0.813 & 0.741 & 0.748 & 0.386 & 0.0235 & 0.898 & \underline{0.554} & \underline{3.610} & \underline{8.712} & 21.06 \\
UniCombine$^{\S}$ & 0.8058 & 0.7332 & 0.7579 & 0.3984 & \underline{0.005} & 0.9397 & 0.4565 & \textbf{3.6108} & \textbf{8.8415} & \textbf{21.708} \\
DreamEdit$^{\S}$ & 0.7703 & 0.7151 & 0.6147 & 0.5047 & 0.014 & \textbf{0.9775} & 0.1744 & 3.1775 & 6.025 & 15.7636 \\
Paint-by-Example$^{\S}$ & 0.7742 & 0.704 & 0.5845 & 0.4985 & 0.0197 & 0.8287 & 0.2083 & 3.3482 & 8.3789 & 20.2137 \\
ObjectStitch$^{\S}$ & 0.7567 & 0.693 & 0.5525 & 0.5093 & 0.019 & 0.8316 & 0.0791 & 3.2416 & 7.4529 & 19.1886 \\
TF-ICON$^{\S}$ & 0.7479 & 0.6865 & 0.5179 & 0.5441 & 0.0582 & 0.8111 & 0.0816 & 3.2823 & 7.2643 & 18.2716 \\
DreamCom$^{\S}$ & 0.7414 & 0.6749 & 0.5597 & 0.5626 & 0.02 & 0.8283 & 0.1873 & 3.5053 & 5.9324 & 19.9296 \\
FLUX.1-Fill$^{\S}$ & 0.7328 & 0.6745 & 0.5754 & 0.5233 & 0.0166 & 0.9076 & \textbf{0.5577} & 3.5997 & 8.6432 & \underline{21.5812} \\
TIGIC$^{\S}$ & 0.7226 & 0.6718 & 0.4711 & 0.6108 & 0.0584 & 0.8153 & -0.1332 & 2.9873 & 5.2676 & 17.1 \\
TALE$^{\S}$ & 0.7329 & 0.6604 & 0.5007 & 0.6176 & 0.0392 & 0.8251 & -0.1502 & 3.1349 & 6.3773 & 18.0784 \\
EEdit$^{\S}$ & 0.6998 & 0.659 & 0.4438 & 0.616 & \textbf{0.0039} & \underline{0.9475} & 0.0216 & 3.3606 & 6.6689 & 19.5603 \\
MADD$^{\S}$ & 0.7118 & 0.6279 & 0.4333 & 0.581 & 0.0604 & 0.8182 & -0.2545 & 2.7011 & 1.2443 & 13.8148 \\
\midrule
\method\ (FLUX.2) & \textbf{0.845} & \textbf{0.755} & \textbf{0.839} & \textbf{0.303} & 0.0197 & 0.939 & 0.419 & 3.544 & 8.701 & 20.89 \\
\method\ (FLUX.3) & \underline{0.839} & \underline{0.746} & \underline{0.822} & \underline{0.320} & 0.0237 & 0.941 & 0.407 & 3.499 & 8.652 & 20.71 \\
\bottomrule
\end{tabular}
\end{adjustbox}
\caption{\textbf{DreamEditBench, addition} (220 cases, 22 references). Our FLUX.2 model ranks first and our FLUX.3 model second on CLIP-I, DINOv2, IRF and DreamSim.}
\label{tab:ext_dreamadd}
\end{minipage}\par

\par\addvspace{9pt}\noindent
\begin{minipage}[t]{\linewidth}
\vspace{0pt}
\captionsetup{type=table}
\centering\footnotesize\setlength{\tabcolsep}{3pt}
\begin{adjustbox}{max width=\linewidth}
\begin{tabular}{@{}l cccccccccc@{}}
\toprule
Method & CLIP-I $\uparrow$ & DINOv2 $\uparrow$ & IRF $\uparrow$ & DreamSim $\downarrow$ & BG LPIPS $\downarrow$ & BG SSIM $\uparrow$ & ImageReward $\uparrow$ & VisionReward $\uparrow$ & HPSv3 $\uparrow$ & UnifiedReward $\uparrow$ \\
\midrule
SHINE-LoRA$^{\S}$ & 0.7999 & \textbf{0.7384} & \textbf{0.7659} & \textbf{0.3542} & 0.043 & 0.7634 & \textbf{0.4246} & 3.5951 & \textbf{9.8418} & \underline{21.0326} \\
SHINE-LoRA$^{\dagger}$ & 0.789 & 0.729 & 0.742 & 0.378 & \underline{0.0189} & 0.840 & \underline{0.412} & \textbf{3.630} & 9.450 & \textbf{21.45} \\
SHINE-Adapter$^{\S}$ & 0.7721 & 0.7107 & 0.6764 & 0.4294 & 0.0404 & 0.7789 & 0.409 & \underline{3.602} & \underline{9.6485} & 20.7349 \\
ObjectStitch$^{\S}$ & 0.7608 & 0.7077 & 0.5513 & 0.4717 & 0.0388 & 0.6357 & 0.2482 & 3.4411 & 8.8389 & 18.8283 \\
AnyDoor$^{\S}$ & 0.7982 & 0.7052 & 0.7319 & 0.4493 & 0.0299 & 0.7262 & 0.3804 & 3.3787 & 8.976 & 18.355 \\
Paint-by-Example$^{\S}$ & 0.7537 & 0.6802 & 0.5189 & 0.5187 & 0.0397 & 0.6321 & 0.2139 & 3.431 & 8.5923 & 18.9507 \\
DreamEdit$^{\S}$ & 0.7314 & 0.6722 & 0.5069 & 0.567 & 0.0468 & 0.7201 & 0.1212 & 3.2531 & 8.0434 & 15.8934 \\
UniCombine$^{\S}$ & 0.7361 & 0.6552 & 0.538 & 0.5682 & 0.0237 & 0.7077 & 0.247 & 3.5454 & 8.8999 & 19.8529 \\
FLUX.1-Fill$^{\S}$ & 0.7108 & 0.6475 & 0.5466 & 0.6018 & 0.0232 & 0.7442 & 0.4088 & 3.5737 & 8.7376 & 19.7712 \\
TF-ICON$^{\S}$ & 0.6987 & 0.6435 & 0.4167 & 0.603 & 0.0815 & 0.6216 & 0.1798 & 3.4323 & 9.3258 & 18.2366 \\
TIGIC$^{\S}$ & 0.6913 & 0.6329 & 0.3848 & 0.6549 & 0.0929 & 0.6228 & -0.131 & 2.8898 & 7.663 & 16.4301 \\
EEdit$^{\S}$ & 0.6713 & 0.6153 & 0.3797 & 0.6821 & 0.0226 & 0.7107 & 0.1433 & 3.5009 & 8.7835 & 19.7348 \\
TALE$^{\S}$ & 0.6816 & 0.6151 & 0.3799 & 0.6773 & 0.059 & 0.6334 & 0.0783 & 3.4498 & 8.7351 & 18.7567 \\
MADD$^{\S}$ & 0.678 & 0.5993 & 0.3638 & 0.5979 & 0.0781 & 0.5658 & -0.0088 & 2.6582 & 5.9673 & 13.0567 \\
DreamCom$^{\S}$ & 0.648 & 0.5692 & 0.2788 & 0.8192 & 0.0389 & 0.6342 & -0.0778 & 3.4409 & 7.9884 & 18.6143 \\
\midrule
\method\ (FLUX.2) & \textbf{0.808} & \underline{0.733} & \underline{0.758} & \underline{0.356} & \textbf{0.0139} & \underline{0.902} & 0.299 & 3.483 & 8.645 & 20.38 \\
\method\ (FLUX.3) & \underline{0.804} & 0.731 & 0.754 & 0.361 & 0.0222 & \textbf{0.906} & 0.228 & 3.477 & 8.465 & 20.19 \\
\bottomrule
\end{tabular}
\end{adjustbox}
\caption{\textbf{ComplexCompo} (300 cases, 21 identities). Our FLUX.2 model has the highest CLIP-I and the lowest background LPIPS, and is second to SHINE-LoRA on DINOv2, IRF and DreamSim.}
\label{tab:ext_complex}
\end{minipage}\par

\par\addvspace{9pt}\noindent
\begin{minipage}[t]{\linewidth}
\vspace{0pt}
\captionsetup{type=table}
\centering\footnotesize\setlength{\tabcolsep}{3pt}
\begin{adjustbox}{max width=\linewidth}
\begin{tabular}{@{}l ccccccc@{}}
\toprule
\multicolumn{8}{@{}l}{\emph{All 332 cases}} \\
Method & CLIP-I $\uparrow$ & CSD $\uparrow$ & CLIP-T $\uparrow$ & Aes $\uparrow$ & DINOv2 $\uparrow$ & DreamSim $\downarrow$ & BG LPIPS $\downarrow$ \\
\midrule
TF-ICON$^{\dagger}$ & 0.825 & 0.392 & \textbf{0.313} & \textbf{5.659} & 0.854 & 0.366 & 0.0651 \\
\midrule
\method\ (FLUX.2) & \textbf{0.848} & \underline{0.403} & \underline{0.309} & 5.388 & \textbf{0.894} & \textbf{0.278} & \textbf{0.0138} \\
\method\ (FLUX.3) & \underline{0.827} & \textbf{0.424} & 0.308 & \underline{5.411} & \underline{0.862} & \underline{0.344} & \underline{0.0150} \\
\bottomrule
\end{tabular}
\end{adjustbox}

\vspace{4pt}
\begin{adjustbox}{max width=\linewidth}
\begin{tabular}{@{}l ccc@{}}
\toprule
\multicolumn{4}{@{}l}{\emph{237 photorealistic cases, metrics of the original paper}} \\
Method & LPIPS (BG) $\downarrow$ & CLIP (image) $\uparrow$ & CLIP (text) $\uparrow$ \\
\midrule
SDEdit (0.4)$^{\S}$ & 0.35 & 80.56 & 27.73 \\
SDEdit (0.6)$^{\S}$ & 0.42 & 77.68 & 27.98 \\
Blended Diffusion$^{\S}$ & 0.11 & 73.25 & 25.19 \\
Paint-by-Example$^{\S}$ & 0.13 & 80.26 & 25.92 \\
Deep Image Blending$^{\S}$ & 0.11 & 77.57 & 26.84 \\
TF-ICON$^{\S}$ & 0.10 & 82.86 & 28.11 \\
TF-ICON$^{\dagger}$ & 0.0635 & \underline{85.55} & \textbf{30.72} \\
\midrule
\method\ (FLUX.2) & \textbf{0.0148} & \textbf{85.65} & \underline{30.14} \\
\method\ (FLUX.3) & \underline{0.0163} & 83.68 & 30.11 \\
\bottomrule
\end{tabular}
\end{adjustbox}
\caption{\textbf{TF-ICON.} On all cases, both \method models change the background less than TF-ICON (BG LPIPS 0.0138 and 0.0150 against 0.0651) and are closer to the reference on CLIP-I, DINOv2 and DreamSim. Top: all 332 cases (237 photorealistic and 95 cross-domain). Bottom: the 237 photorealistic cases
with the metrics of the original paper (CLIP scores $\times100$).}
\label{tab:ext_tficon}
\end{minipage}
\par

\par\addvspace{9pt}\noindent
\begin{minipage}[t]{\linewidth}
\vspace{0pt}
\captionsetup{type=table}
\centering\footnotesize\setlength{\tabcolsep}{5pt}
\begin{adjustbox}{max width=\linewidth}
\begin{tabular}{@{}l ccccc@{}}
\toprule
Method & DINO sub. $\uparrow$ & DINO back. $\uparrow$ & CLIP-I sub. $\uparrow$ & CLIP-I back. $\uparrow$ & Overall $\uparrow$ \\
\midrule
DreamBooth$^{\S}$ & \textbf{0.640} & 0.427 & \textbf{0.811} & 0.736 & 0.541 \\
Customized-DiffEdit$^{\S}$ & 0.510 & 0.785 & 0.755 & \underline{0.895} & 0.690 \\
CopyPaste$^{\S}$ & \underline{0.631} & 0.630 & 0.775 & 0.841 & 0.652 \\
PhotoSwap$^{\S}$ & 0.494 & \textbf{0.797} & 0.751 & 0.889 & 0.684 \\
CopyHarmonize$^{\S}$ & 0.618 & 0.538 & 0.769 & 0.802 & 0.596 \\
DreamEdit (1 iter., copy init.)$^{\S}$ & 0.623 & 0.561 & 0.780 & 0.819 & 0.611 \\
DreamEdit (5 iter., copy init.)$^{\S}$ & 0.627 & 0.574 & \underline{0.784} & 0.821 & 0.622 \\
DreamEdit (1 iter.)$^{\S}$ & 0.546 & 0.664 & 0.763 & 0.853 & 0.646 \\
DreamEdit (5 iter.)$^{\S}$ & 0.564 & 0.667 & 0.770 & 0.855 & 0.655 \\
DreamEdit$^{\dagger}$~\cite{li2023dreamedit} & 0.541 & \underline{0.793} & 0.756 & \textbf{0.902} & \textbf{0.706} \\
\midrule
\method\ (FLUX.2) & 0.582 & 0.734 & 0.779 & 0.872 & \underline{0.694} \\
\method\ (FLUX.3) & 0.519 & 0.628 & 0.755 & 0.819 & 0.615 \\
\bottomrule
\end{tabular}
\end{adjustbox}
\caption{\textbf{DreamEditBench, replacement} (220 cases). Subject DINO is 0.582 for our FLUX.2 model, against 0.541 for our run of DreamEdit. The sub.\ and back.\ columns measure similarity to the reference subject and to
the source background. Overall combines them as in the released evaluator.}
\label{tab:ext_replacement}
\end{minipage}
\par

\begin{figure*}[!htbp]%
\centering
\includegraphics[width=\linewidth]{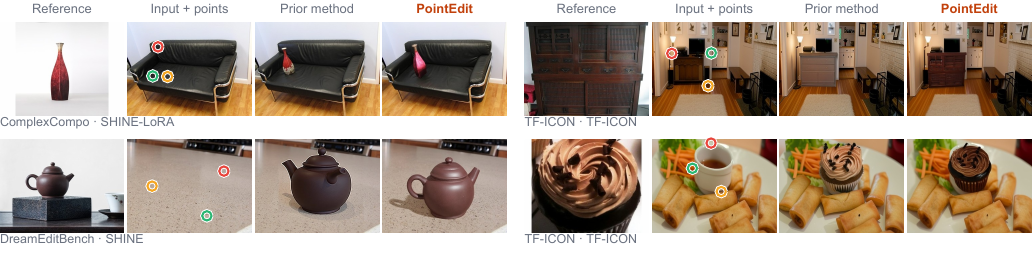}
\caption{\textbf{Point pairs place the reference object in the scene.} Comparison with SHINE, SHINE-LoRA and TF-ICON. Each group: reference image,
scene with target points, the prior method and ours. The benchmark and prior method are named below each group.}
\label{fig:supp_pubgal_insertion}
\end{figure*}
\subsection{Removal}

\par\addvspace{9pt}\noindent
\begin{minipage}[t]{\linewidth}
\vspace{0pt}
\captionsetup{type=table}
\centering\footnotesize\setlength{\tabcolsep}{3pt}
\begin{adjustbox}{max width=\linewidth}
\begin{tabular}{@{}l cccc@{}}
\toprule
Method & PSNR dB $\uparrow$ & DINO $\uparrow$ & CLIP $\uparrow$ & DreamSim $\downarrow$ \\
\midrule
ObjectClear$^{\dagger}$ & \textbf{32.80} & 83.73 & 94.81 & 0.139 \\
FLUX.2 [klein] 4B (base)$^{\dagger}$ & 31.02 & 86.97 & 95.18 & \underline{0.120} \\
OmniPaint$^{\dagger}$ & 29.95 & 87.05 & 95.06 & \underline{0.120} \\
ObjectMover$^{\ddagger}$ & 28.90 & 83.81 & 94.83 & 0.143 \\
FLUX.2 [klein] 4B (distilled)$^{\dagger}$ & 28.90 & 86.02 & 94.92 & 0.131 \\
LaMa$^{\S}$ & 27.04 & 63.82 & 89.91 & 0.322 \\
PowerPaint$^{\S}$ & 25.15 & 62.71 & 89.40 & 0.347 \\
SD-Inpainting$^{\S}$ & 24.16 & 50.80 & 83.91 & 0.492 \\
3DIT$^{\S}$ & 20.52 & 41.83 & 85.02 & 0.499 \\
\midrule
\method\ (FLUX.2) & 31.66 & \textbf{87.83} & \textbf{95.56} & \textbf{0.115} \\
\method\ (FLUX.3) & \underline{32.21} & \underline{87.10} & \underline{95.38} & 0.121 \\
\bottomrule
\end{tabular}
\end{adjustbox}
\caption{\textbf{ObjectMover-A, removal} (200 cases per task, 200 shared scenes across the three tasks). Our FLUX.2 model has the best DINO, CLIP and DreamSim scores.}
\label{tab:ext_objectmoverremove}
\end{minipage}\par

\par\addvspace{9pt}\noindent
\begin{minipage}[t]{\linewidth}
\vspace{0pt}
\captionsetup{type=table}
\centering\footnotesize\setlength{\tabcolsep}{3pt}
\begin{adjustbox}{max width=\linewidth}
\begin{tabular}{@{}l c@{}}
\toprule
Method & ReMOVE+ $\uparrow$ \\
\midrule
ObjectClear$^{\ddagger}$ & 0.847 \\
DesignEdit$^{e}$$^{\S}$ & 0.8215 \\
RORem$^{e}$$^{\S}$ & 0.8164 \\
DesignEdit$^{\S}$ & 0.8163 \\
RORem$^{\S}$ & 0.8121 \\
Attentive Eraser$^{\S}$ & 0.808 \\
PowerPaint$^{e}$$^{\S}$ & 0.8044 \\
Attentive Eraser$^{e}$$^{\S}$ & 0.794 \\
GeoRemover$^{\S}$ & 0.7938 \\
CLIPAway$^{e}$$^{\S}$ & 0.7705 \\
CLIPAway$^{\S}$ & 0.7705 \\
PowerPaint$^{\S}$ & 0.7699 \\
OmniEraser$^{\S}$ & 0.7655 \\
FreeCompose$^{e}$$^{\S}$ & 0.7555 \\
FreeCompose$^{\S}$ & 0.7451 \\
SDXL-INP$^{e}$$^{\S}$ & 0.6983 \\
SDXL-INP$^{\S}$ & 0.6971 \\
BrushNet$^{\S}$ & 0.6341 \\
BrushNet$^{e}$$^{\S}$ & 0.5358 \\
\midrule
\method\ (FLUX.2) & \textbf{0.900} \\
\method\ (FLUX.3) & \underline{0.876} \\
\bottomrule
\end{tabular}
\end{adjustbox}
\caption{\textbf{OBER-Wild} (302 cases). Both \method models outperform every prior method (0.900 and 0.876 against 0.847 for ObjectClear). $^{e}$Published with object and effect masks.}
\label{tab:ext_oberwild}
\end{minipage}\par

\par\addvspace{9pt}\noindent
\begin{minipage}[t]{0.49\linewidth}
\vspace{0pt}
\captionsetup{type=table}
\centering\footnotesize\setlength{\tabcolsep}{3pt}
\begin{adjustbox}{max width=\linewidth}
\begin{tabular}{@{}l cccc@{}}
\toprule
Method & PSNR $\uparrow$ & BG PSNR $\uparrow$ & LPIPS $\downarrow$ & CLIP dist. $\downarrow$ \\
\midrule
ObjectClear$^{\ddagger}$ & 33.04 & 35.62 & 0.0342 & 0.0103 \\
OmniPaint$^{\S}$ & 29.06 & 30.04 & 0.0521 & 0.0152 \\
Attentive Eraser$^{e}$$^{\S}$ & 27.42 & 29.27 & 0.1114 & 0.0249 \\
RORem$^{e}$$^{\S}$ & 27.23 & 27.95 & 0.1042 & 0.0234 \\
DesignEdit$^{e}$$^{\S}$ & 26.59 & 27.63 & 0.1777 & 0.0629 \\
PowerPaint$^{e}$$^{\S}$ & 26.2 & 27.41 & 0.1243 & 0.0409 \\
Attentive Eraser$^{\S}$ & 25.7 & 27.08 & 0.1201 & 0.0437 \\
CLIPAway$^{e}$$^{\S}$ & 25.38 & 26.28 & 0.1039 & 0.0349 \\
GeoRemover$^{\S}$ & 24.92 & 25.33 & 0.1976 & 0.067 \\
DesignEdit$^{\S}$ & 24.63 & 25.48 & 0.187 & 0.0788 \\
RORem$^{\S}$ & 24.51 & 25.28 & 0.1288 & 0.046 \\
OmniEraser$^{\S}$ & 24.44 & 24.87 & 0.1783 & 0.0142 \\
SDXL-INP$^{e}$$^{\S}$ & 24.07 & 26.93 & 0.1296 & 0.0579 \\
FreeCompose$^{e}$$^{\S}$ & 23.39 & 25.15 & 0.1305 & 0.0629 \\
FreeCompose$^{\S}$ & 22.77 & 24.46 & 0.1393 & 0.069 \\
PowerPaint$^{\S}$ & 22.76 & 24.67 & 0.1544 & 0.0729 \\
SDXL-INP$^{\S}$ & 22.42 & 25.77 & 0.1428 & 0.0771 \\
CLIPAway$^{\S}$ & 22.32 & 24.05 & 0.1357 & 0.0765 \\
BrushNet$^{\S}$ & 21.19 & 24.38 & 0.1822 & 0.1123 \\
BrushNet$^{e}$$^{\S}$ & 20.96 & 23.69 & 0.2052 & 0.118 \\
\midrule
\method\ (FLUX.2) & \textbf{34.35} & \textbf{38.01} & \textbf{0.0257} & \textbf{0.0078} \\
\method\ (FLUX.3) & \underline{34.14} & \underline{37.86} & \underline{0.0271} & \underline{0.0094} \\
\bottomrule
\end{tabular}
\end{adjustbox}
\caption{\textbf{OBER-Test} (163 cases). Both \method models outperform every prior method on all four metrics, including methods given effect masks. $^{e}$Published with object and effect masks.}
\label{tab:ext_ober}
\end{minipage}\hfill
\begin{minipage}[t]{0.49\linewidth}
\vspace{0pt}
\captionsetup{type=table}
\centering\footnotesize\setlength{\tabcolsep}{3pt}
\begin{adjustbox}{max width=\linewidth}
\begin{tabular}{@{}l cccc@{}}
\toprule
Method & PSNR $\uparrow$ & BG PSNR $\uparrow$ & LPIPS $\downarrow$ & CLIP dist. $\downarrow$ \\
\midrule
ObjectClear$^{\ddagger}$ & 26.24 & 29.79 & 0.116 & \underline{0.0299} \\
GeoRemover$^{\S}$ & 24.38 & 26.47 & 0.1924 & 0.0575 \\
OmniPaint$^{\S}$ & 22.75 & 24.66 & 0.1178 & 0.0354 \\
RORem$^{\S}$ & 22.49 & 24.1 & 0.2943 & 0.0634 \\
Attentive Eraser$^{\S}$ & 22.17 & 24.59 & 0.1883 & 0.0643 \\
DesignEdit$^{\S}$ & 22.09 & 24.26 & 0.2501 & 0.1021 \\
OmniEraser$^{\S}$ & 21.79 & 22.98 & 0.2195 & 0.0542 \\
RORem$^{e}$$^{\S}$ & 21.61 & 23.11 & 0.3224 & 0.0767 \\
PowerPaint$^{\S}$ & 21.46 & 24.62 & 0.1801 & 0.0648 \\
DesignEdit$^{e}$$^{\S}$ & 20.69 & 22.49 & 0.2946 & 0.12 \\
CLIPAway$^{\S}$ & 20.58 & 23.21 & 0.277 & 0.0785 \\
FreeCompose$^{\S}$ & 20.39 & 22.91 & 0.3015 & 0.0897 \\
Attentive Eraser$^{e}$$^{\S}$ & 20.33 & 21.98 & 0.2545 & 0.1015 \\
SDXL-INP$^{\S}$ & 20.23 & 24.83 & 0.2042 & 0.0868 \\
PowerPaint$^{e}$$^{\S}$ & 19.87 & 21.98 & 0.2303 & 0.0776 \\
FreeCompose$^{e}$$^{\S}$ & 19.67 & 21.72 & 0.3316 & 0.111 \\
SDXL-INP$^{e}$$^{\S}$ & 19.39 & 22.98 & 0.2432 & 0.1024 \\
CLIPAway$^{e}$$^{\S}$ & 18.87 & 20.78 & 0.3328 & 0.0969 \\
BrushNet$^{\S}$ & 18.06 & 23.44 & 0.2757 & 0.1821 \\
BrushNet$^{e}$$^{\S}$ & 16.82 & 18.87 & 0.3434 & 0.1692 \\
\midrule
\method\ (FLUX.2) & \textbf{27.72} & \underline{32.83} & \textbf{0.0694} & \textbf{0.0287} \\
\method\ (FLUX.3) & \underline{27.24} & \textbf{32.98} & \underline{0.0756} & 0.0413 \\
\bottomrule
\end{tabular}
\end{adjustbox}
\caption{\textbf{RORD-Val} (343 cases). Our FLUX.2 model outperforms every prior method on all four metrics (PSNR 27.72 against 26.24 for ObjectClear). $^{e}$Published with object and effect masks.}
\label{tab:ext_rord343}
\end{minipage}\par

\par\addvspace{9pt}\noindent
\begin{minipage}[t]{0.49\linewidth}
\vspace{0pt}
\captionsetup{type=table}
\centering\footnotesize\setlength{\tabcolsep}{3pt}
\begin{adjustbox}{max width=\linewidth}
\begin{tabular}{@{}l cccccc@{}}
\toprule
Method & PSNR $\uparrow$ & LPIPS $\downarrow$ & SSIM $\uparrow$ & FID $\downarrow$ & CMMD $\downarrow$ & CFD $\downarrow$ \\
\midrule
OSOR-FLUX~\cite{zhou2026osor}$^{\dagger}$ & 26.04 & 0.110 & 0.848 & 36.94 & 0.114 & \textbf{0.210} \\
ObjectClear$^{\dagger}$ & 26.01 & 0.0996 & 0.861 & 33.27 & 0.0845 & \underline{0.211} \\
OmniPaint$^{\dagger}$ & 24.61 & 0.113 & 0.831 & 40.30 & 0.147 & 0.264 \\
OmniPaint$^{\S}$ & 23.0797 & \textbf{0.0738} & 0.8135 & 51.66 & 0.0473 & 0.2619 \\
FreeCompose$^{\S}$ & 21.2729 & 0.1182 & 0.732 & 88.77 & 0.179 & 0.3743 \\
ObjectRemovalFLUX$^{\S}$ & 20.8885 & 0.1302 & 0.7777 & 101.19 & 0.3445 & 0.4359 \\
LaMa$^{\S}$ & 20.8632 & 0.1353 & 0.8278 & 105.1 & 0.3729 & 0.3531 \\
FLUX-Inpainting$^{\S}$ & 20.856 & 0.1451 & 0.8002 & 132.60 & 0.3257 & 0.4609 \\
CLIPAway$^{\S}$ & 19.5259 & 0.1641 & 0.7085 & 115.72 & 0.2919 & 0.5242 \\
PowerPaint$^{\S}$ & 19.4559 & 0.1428 & 0.7102 & 103.61 & 0.2182 & 0.4031 \\
SD-Inpainting$^{\S}$ & 18.876 & 0.183 & 0.6932 & 153.13 & 0.3997 & 0.4874 \\
MAT$^{\S}$ & 18.2229 & 0.19 & 0.7845 & 147.37 & 0.6646 & 0.5104 \\
\midrule
\method\ (FLUX.2) & \textbf{26.47} & \underline{0.0967} & \textbf{0.876} & \textbf{30.87} & \textbf{0.0396} & 0.274 \\
\method\ (FLUX.3) & \underline{26.31} & 0.0984 & \underline{0.875} & \underline{33.22} & \underline{0.0436} & 0.249 \\
\bottomrule
\end{tabular}
\end{adjustbox}
\caption{\textbf{OmniPaint, captured split} (300 cases). Our FLUX.2 model has the best PSNR, SSIM, FID and CMMD.}
\label{tab:ext_omni300}
\end{minipage}\hfill
\begin{minipage}[t]{0.49\linewidth}
\vspace{0pt}
\captionsetup{type=table}
\centering\footnotesize\setlength{\tabcolsep}{3pt}
\begin{adjustbox}{max width=\linewidth}
\begin{tabular}{@{}l cccccc@{}}
\toprule
Method & PSNR $\uparrow$ & LPIPS $\downarrow$ & SSIM $\uparrow$ & FID $\downarrow$ & CMMD $\downarrow$ & CFD $\downarrow$ \\
\midrule
ObjectClear$^{\dagger}$ & 26.44 & 0.114 & 0.861 & \underline{18.19} & 0.125 & \underline{0.361} \\
OSOR-FLUX~\cite{zhou2026osor}$^{\dagger}$ & 25.61 & 0.0914 & 0.811 & 18.81 & 0.0824 & \textbf{0.264} \\
OmniPaint$^{\dagger}$ & 24.29 & 0.105 & 0.789 & 18.91 & \textbf{0.0597} & 0.363 \\
OmniPaint$^{\S}$ & 23.2334 & \textbf{0.0424} & 0.7867 & 19.17 & 0.2239 & 0.3682 \\
ObjectRemovalFLUX$^{\S}$ & 22.0936 & 0.0726 & 0.7305 & 37.12 & 0.4352 & 0.4091 \\
FLUX-Inpainting$^{\S}$ & 21.9159 & 0.0975 & 0.7769 & 62.24 & 0.3805 & 0.6077 \\
FreeCompose$^{\S}$ & 20.5678 & 0.1090 & 0.6152 & 46.37 & 0.5125 & 0.5215 \\
MAT$^{\S}$ & 20.3080 & 0.1429 & 0.7815 & 86.33 & 0.8689 & 0.7723 \\
CLIPAway$^{\S}$ & 20.3077 & 0.1132 & 0.6055 & 49.07 & 0.4569 & 0.5442 \\
PowerPaint$^{\S}$ & 20.1832 & 0.0968 & 0.6066 & 42.65 & 0.4599 & 0.4128 \\
SD-Inpainting$^{\S}$ & 19.8308 & 0.1235 & 0.6233 & 75.31 & 0.4733 & 0.6648 \\
LaMa$^{\S}$ & 19.2941 & 0.1075 & 0.5571 & 49.20 & 0.4897 & 0.4660 \\
\midrule
\method\ (FLUX.2) & \textbf{27.81} & \underline{0.0630} & \textbf{0.908} & \textbf{15.95} & 0.0757 & 0.393 \\
\method\ (FLUX.3) & \underline{27.24} & 0.0733 & \underline{0.903} & 23.79 & \underline{0.0712} & 0.433 \\
\bottomrule
\end{tabular}
\end{adjustbox}
\caption{\textbf{OmniPaint, RORD split} (1,000 cases). Our FLUX.2 model has the best PSNR, SSIM and FID.}
\label{tab:ext_omni1000}
\end{minipage}\par

\begin{figure*}[!htbp]%
\centering
\includegraphics[width=\linewidth,height=0.42\textheight,keepaspectratio]{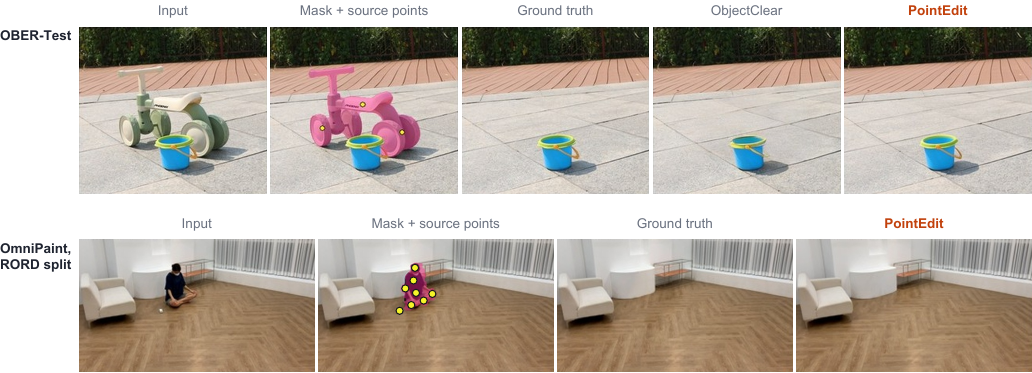}
\caption{\textbf{Removal reconstructs the exposed background.} OBER-Test and the RORD split of OmniPaint. OBER-Test columns: input, mask and source points, ground
truth, ObjectClear and ours. RORD columns: input, mask and source points, ground truth and ours.}
\label{fig:supp_public_removal}
\end{figure*}

\begin{figure*}[!htbp]%
\centering
\includegraphics[width=\linewidth,height=0.85\textheight,keepaspectratio]{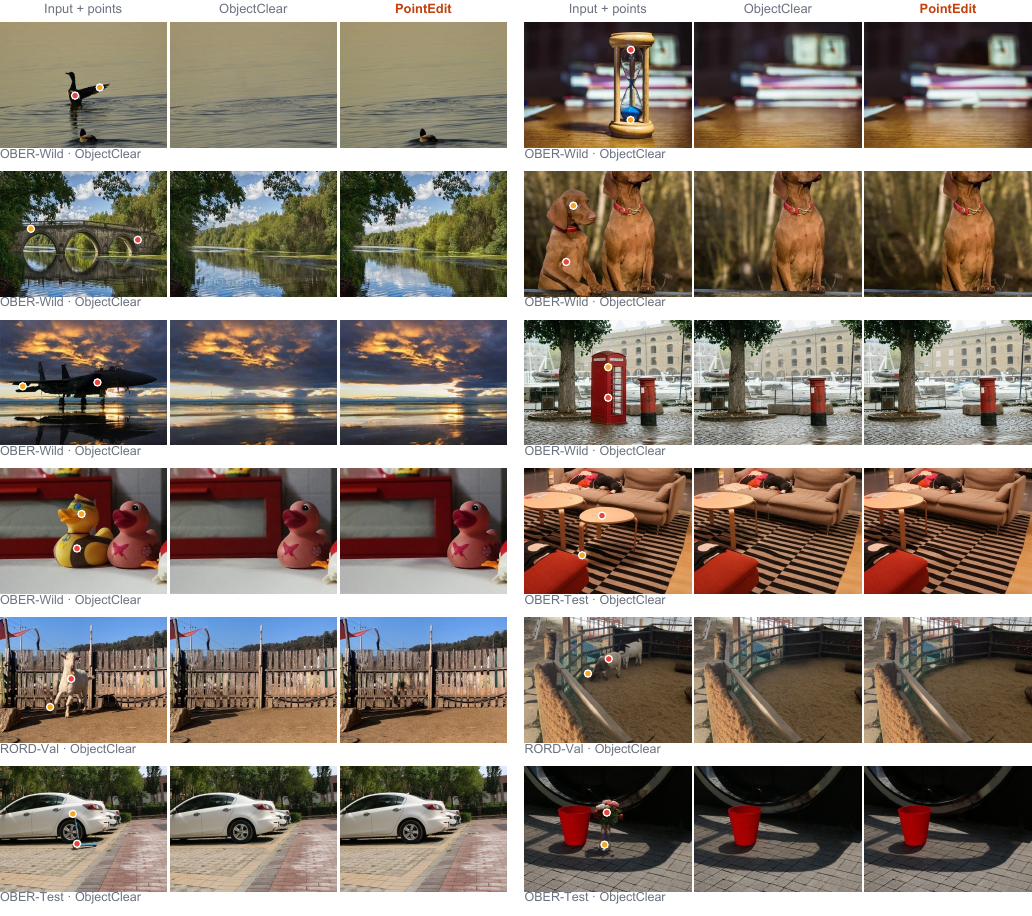}
\caption{\textbf{Source points select the objects to remove on public benchmarks.} Comparison with ObjectClear. Each triple: input with source points, the
published ObjectClear output, and ours. Benchmark below each triple.}
\label{fig:supp_pubgal_removal}
\end{figure*}
\subsection{Drag Benchmarks}

\par\addvspace{9pt}\noindent
\begin{minipage}[t]{\linewidth}
\vspace{0pt}
\captionsetup{type=table}
\centering\footnotesize\setlength{\tabcolsep}{3pt}
\begin{adjustbox}{max width=\linewidth}
\begin{tabular}{@{}l ccccc@{}}
\toprule
Method & MD1 (px) $\downarrow$ & MD2 (\%) $\downarrow$ & IF-BG $\uparrow$ & IF-S2T $\uparrow$ & IF-S2S $\downarrow$ \\
\midrule
DragFlow$^{\S}$ & 19.46 & 4.48 & \underline{0.992} & \underline{0.958} & \underline{0.934} \\
DragFlow$^{\ddagger}$ & 19.81 & 4.221 & 0.990 & 0.957 & \underline{0.934} \\
GoodDrag$^{\S}$ & 20.38 & 4.5 & 0.935 & 0.956 & 0.942 \\
FastDrag$^{\S}$ & 23.37 & 5 & 0.928 & 0.95 & 0.941 \\
InstantDrag$^{\S}$ & 24.38 & 4.54 & 0.93 & 0.949 & 0.946 \\
DragLoRA$^{\S}$ & 26.04 & 4.86 & 0.927 & 0.95 & 0.938 \\
FreeDrag$^{\S}$ & 30.31 & 6.08 & 0.941 & 0.947 & 0.956 \\
DragDiffusion$^{\S}$ & 32.15 & 5.65 & 0.944 & 0.948 & 0.947 \\
RegionDrag$^{\S}$ & 33.69 & 6.38 & \textbf{1} & 0.957 & 0.957 \\
CLIPDrag$^{\S}$ & 33.84 & 6.98 & 0.952 & 0.942 & 0.965 \\
DragNoise$^{\S}$ & 45.46 & 8.85 & 0.942 & 0.932 & 0.975 \\
\midrule
\method\ (FLUX.2) & \underline{11.75} & \textbf{2.604} & 0.943 & \textbf{0.973} & \underline{0.934} \\
\method\ (FLUX.3) & \textbf{11.72} & \underline{2.819} & 0.938 & \textbf{0.973} & \textbf{0.933} \\
\bottomrule
\end{tabular}
\end{adjustbox}
\caption{\textbf{ReD} (all 120 paired cases). Both \method models land closer to the targets than every prior drag editor (MD1 11.75 and 11.72 against 19.46 for DragFlow, 19.81 when rescored by us) and have the highest source-to-target similarity. With only the released drag points, our FLUX.2 model reaches MD1 13.80. MD: drag distance to the targets. IF: image-fidelity similarities of the released evaluator (BG: background, S2T: source to target, S2S: source to source). As in the original paper, IF-S2S is lower-is-better: the dragged source region should change.}
\label{tab:ext_reddragflow}
\end{minipage}\par

\par\addvspace{9pt}\noindent
\begin{minipage}[t]{\linewidth}
\vspace{0pt}
\captionsetup{type=table}
\centering\footnotesize\setlength{\tabcolsep}{5pt}
\begin{adjustbox}{max width=\linewidth}
\begin{tabular}{@{}l cccc@{}}
\toprule
Method & DAI $\gamma{=}1$ $\downarrow$ & DAI $\gamma{=}5$ $\downarrow$ & DAI $\gamma{=}10$ $\downarrow$ & DAI $\gamma{=}20$ $\downarrow$ \\
\midrule
DragDiffusion$^{\S}$~\cite{shi2024dragdiffusion} & 0.148 & 0.144 & 0.130 & 0.115 \\
DragDiffusion, 210 steps$^{\S}$ & 0.119 & 0.110 & 0.098 & 0.092 \\
SDE-Drag$^{\S}$ & 0.157 & 0.144 & 0.129 & 0.114 \\
DragonDiffusion$^{\S}$ & 0.213 & 0.199 & 0.183 & 0.166 \\
GoodDrag$^{\S}$~\cite{zhang2025gooddrag} & 0.070 & 0.067 & \underline{0.064} & \underline{0.062} \\
GoodDrag$^{\dagger}$ & 0.0773 & 0.0731 & 0.0703 & 0.0681 \\
\midrule
\method\ (FLUX.2) & \textbf{0.0432} & \textbf{0.0451} & \textbf{0.0498} & \textbf{0.0563} \\
\method\ (FLUX.3) & \underline{0.0648} & \underline{0.0635} & 0.0721 & 0.0787 \\
\bottomrule
\end{tabular}
\end{adjustbox}
\caption{\textbf{Drag100} (all 100 cases). Our FLUX.2 model has the lowest DAI at every radius (0.0451 at $\gamma{=}5$ against 0.067 published and 0.0731 rerun for GoodDrag). DAI with patch radius $\gamma$, computed by the released evaluator.}
\label{tab:ext_drag100}
\end{minipage}
\par

\par\addvspace{9pt}\noindent
\begin{minipage}[t]{\linewidth}
\vspace{0pt}
\captionsetup{type=table}
\centering\footnotesize\setlength{\tabcolsep}{3pt}
\begin{adjustbox}{max width=\linewidth}
\begin{tabular}{@{}l cccccc@{}}
\toprule
Method & SR MD $\downarrow$ & SR CP $\uparrow$ & SR PF $\uparrow$ & DR MD $\downarrow$ & DR CP $\uparrow$ & DR PF $\uparrow$ \\
\midrule
LongCat-Image-Edit + MoRe-Drag~\cite{moredrag}$^{\S}$ & \underline{18.54} & 96.36 & \underline{86.36} & \underline{20.03} & 93.15 & 84.82 \\
Inpaint4Drag + FLUX.1-Fill-dev$^{\S}$ & 18.96 & 94.69 & 81.41 & 21.16 & 91.7 & 77.19 \\
ContextDrag~\cite{he2025contextdrag}$^{\S}$ & 19.07 & 92.25 & 82 & 21.66 & 90.9 & 83.78 \\
Inpaint4Drag$^{\S}$ & 19.79 & 93 & 81 & 21.37 & 88.53 & 82.77 \\
FastDrag$^{\S}$ & 23.17 & 94 & 79.62 & 29.5 & 92.73 & 75.6 \\
Qwen-Image-Edit + MoRe-Drag$^{\S}$ & 23.85 & 90.15 & 70.96 & 26.35 & 87.31 & 78.75 \\
GoodDrag$^{\S}$ & 28.94 & 94.5 & 76.5 & 23.21 & \underline{95.36} & 83.94 \\
DragDiffusion$^{\S}$ & 41.08 & 92.75 & 77.15 & 31.61 & \textbf{96.46} & 78.45 \\
DragNoise$^{\S}$ & 47.64 & 79 & 61.56 & 30.05 & 91.46 & 81.02 \\
Qwen-Image-Edit$^{\S}$ & 50.48 & 94.57 & 83.59 & 47.9 & 92.43 & \underline{88.17} \\
LongCat-Image-Edit$^{\S}$ & 53.62 & 94 & \textbf{92.08} & 46.73 & 91.28 & \textbf{91.2} \\
\midrule
\method\ (FLUX.2) & \textbf{16.32} & \underline{96.50} & 81.50 & \textbf{18.12} & 95.24 & 80.12 \\
\method\ (FLUX.3) & 25.47 & \textbf{96.75} & 80.81 & 29.74 & 95.24 & 78.80 \\
\bottomrule
\end{tabular}
\end{adjustbox}
\caption{\textbf{DragBench} (DragBench-SR: 100 images with 171 drag point pairs, DragBench-DR: 205 images with 349 drag point pairs, labeled SR and DR in the column headers). Our FLUX.2 model has the lowest drag distance on both splits (16.32 and 18.12 px). On SR concept preservation our FLUX.3 model ranks first (96.75) and our FLUX.2 model second (96.50). MD is the drag distance in pixels measured with DIFT (diffusion features)~\cite{tang2023dift}. CP and PF are concept preservation and prompt following, scored by GPT-4o with the released rubric.}
\label{tab:ext_moredrag}
\end{minipage}\par

\begin{figure*}[!htbp]%
\centering
\includegraphics[width=0.92\linewidth]{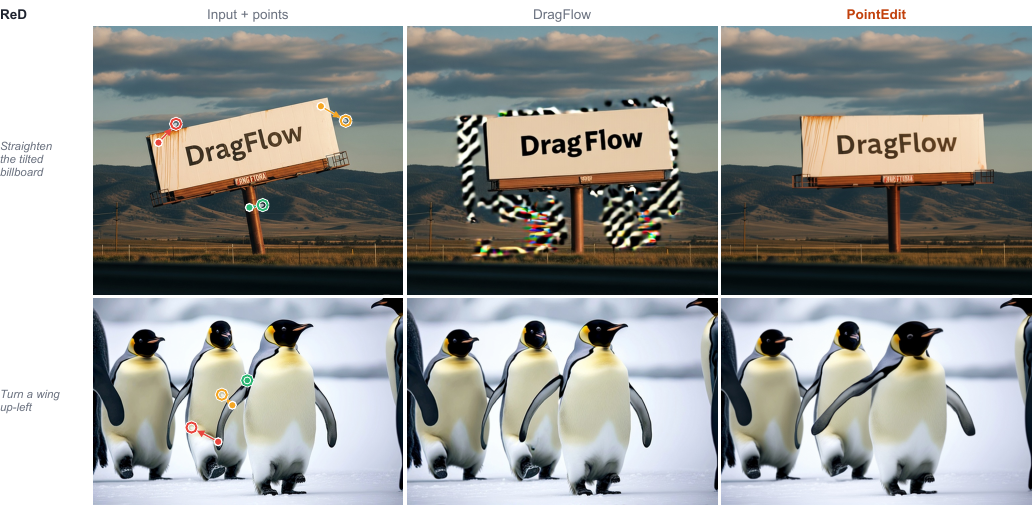}
\caption{\textbf{Drag point pairs guide rotation and deformation on ReD.} Columns: input (at most three drag point pairs drawn), the released DragFlow output, and ours (FLUX.2). Dots are source points and rings their targets.}
\label{fig:supp_public_drag}

\vspace{6pt}%
\centering
\includegraphics[width=0.86\linewidth]{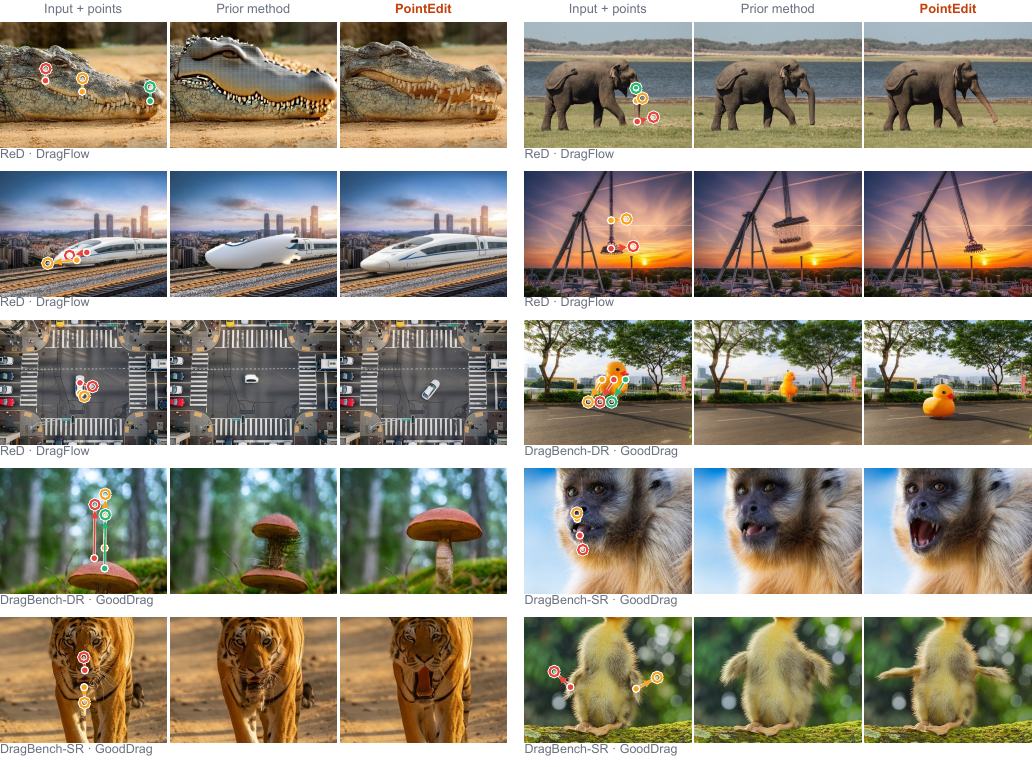}
\caption{\textbf{Point pairs drive drag edits on public benchmarks.} Comparison with DragFlow and GoodDrag. Each triple: input with point pairs,
the prior method and ours. The benchmark and prior method are named below each triple. The GoodDrag outputs on DragBench come from our run of the official code. \Cref{tab:ext_moredrag} lists the published GoodDrag scores.}
\label{fig:supp_pubgal_drag}
\end{figure*}
\subsection{3D-Aware Edits and Lighting}

\par\addvspace{9pt}\noindent
\begin{minipage}[t]{0.49\linewidth}
\vspace{0pt}
\captionsetup{type=table}
\centering\footnotesize\setlength{\tabcolsep}{3pt}
\begin{adjustbox}{max width=\linewidth}
\begin{tabular}{@{}l ccccc@{}}
\toprule
Method & IC $\uparrow$ & SA $\uparrow$ & AC $\uparrow$ & EL $\uparrow$ & Avg $\uparrow$ \\
\midrule
Emu3.5~\cite{emu35}$^{\S}$ & 51.7 & 29.51 & 51.7 & 41.17 & 43.52 \\
Qwen-Image-Edit$^{\S}$ & 51.02 & 31.22 & 50.95 & 40.55 & 43.44 \\
BAGEL+GSI-Syn$^{\S}$ & 40.14 & 27.76 & 40.14 & 37.11 & 36.28 \\
GPT-Image$^{\S}$ & 41.72 & 28.04 & 41.52 & 27.52 & 34.7 \\
Nano Banana$^{\S}$ & 38.78 & 21.6 & 38.78 & 34.92 & 33.52 \\
OmniGen2$^{\S}$ & 33.56 & 19.62 & 33.2 & 29.82 & 29.05 \\
BAGEL$^{\S}$ & 31.97 & 22.07 & 31.88 & 27.89 & 28.46 \\
UniWorld$^{\S}$ & 28.8 & 18.36 & 28.75 & 18.51 & 23.61 \\
AnyEdit$^{\S}$ & 10.2 & 8.37 & 9.68 & 8.75 & 9.25 \\
Ultra$^{\S}$ & 10.66 & 5.7 & 9.48 & 8.97 & 8.7 \\
\midrule
\method\ (FLUX.2) & \textbf{56.26} & \textbf{39.28} & \textbf{56.26} & \textbf{50.31} & \textbf{50.53} \\
\method\ (FLUX.3) & \underline{54.90} & \underline{38.51} & \underline{54.74} & \underline{49.20} & \underline{49.34} \\
\bottomrule
\end{tabular}
\end{adjustbox}
\caption{\textbf{GSI-Bench, real} (439 measured object edits). Both \method models outperform every prior editor on all five scores (Avg 50.53 for FLUX.2 and 49.34 for FLUX.3 against 43.52 for Emu3.5). Our points come from the request, or from the target placement of the benchmark for some requests (\cref{tab:supp_point_sources}). BAGEL+GSI-Syn: BAGEL fine-tuned on the GSI-Bench synthetic data. Scores (0--100) of the released GSI-Bench evaluator: instruction compliance (IC), spatial accuracy (SA), appearance consistency (AC, judged by Qwen3-VL-235B), edit locality (EL, $100(1-\mathrm{LPIPS})$ outside the target, set to 0 when the edit is not compliant or AC is 0) and their mean (Avg), each averaged over all cases.}
\label{tab:ext_gsifinalgsireal}
\end{minipage}\hfill
\begin{minipage}[t]{0.49\linewidth}
\vspace{0pt}
\captionsetup{type=table}
\centering\footnotesize\setlength{\tabcolsep}{3pt}
\begin{adjustbox}{max width=\linewidth}
\begin{tabular}{@{}l ccccc@{}}
\toprule
Method & IC $\uparrow$ & SA $\uparrow$ & AC $\uparrow$ & EL $\uparrow$ & Avg $\uparrow$ \\
\midrule
BAGEL+GSI-Syn$^{\S}$ & 50.67 & 44.1 & 50.67 & 49.52 & 48.74 \\
Nano Banana$^{\S}$ & 36.62 & 38.96 & 36.62 & 35.91 & 37.03 \\
Emu3.5$^{\S}$ & 39.17 & 24.09 & 38.82 & 34.91 & 34.25 \\
GPT-Image$^{\S}$ & 39.33 & 26.16 & 38.4 & 31.98 & 33.97 \\
BAGEL$^{\S}$ & 27.17 & 26.52 & 26.52 & 26.17 & 26.59 \\
Qwen-Image-Edit$^{\S}$ & 27.33 & 25.52 & 27.27 & 25.51 & 26.41 \\
UniWorld$^{\S}$ & 15.83 & 30.33 & 15.58 & 14.43 & 19.04 \\
AnyEdit$^{\S}$ & 10.33 & 22.84 & 10.33 & 9.52 & 13.26 \\
Ultra$^{\S}$ & 2.17 & 3.09 & 1.33 & 1.93 & 2.13 \\
OmniGen2$^{\S}$ & 0.0 & 0.0 & 0.0 & 0.0 & 0.0 \\
\midrule
\method\ (FLUX.2) & \underline{59.83} & \underline{49.24} & \underline{59.62} & \underline{59.31} & \underline{57.00} \\
\method\ (FLUX.3) & \textbf{63.17} & \textbf{51.49} & \textbf{62.78} & \textbf{62.59} & \textbf{60.01} \\
\bottomrule
\end{tabular}
\end{adjustbox}
\caption{\textbf{GSI-Bench, synthetic tabletop} (600 measured object edits). Both \method models outperform every prior editor on all five scores (Avg 57.00 for FLUX.2 and 60.01 for FLUX.3 against 48.74 for BAGEL+GSI-Syn).}
\label{tab:ext_gsifinalgsisyntabletop}
\end{minipage}\par

\par\addvspace{9pt}\noindent
\begin{minipage}[t]{0.49\linewidth}
\vspace{0pt}
\captionsetup{type=table}
\centering\footnotesize\setlength{\tabcolsep}{3pt}
\begin{adjustbox}{max width=\linewidth}
\begin{tabular}{@{}l ccccc@{}}
\toprule
Method & IC $\uparrow$ & SA $\uparrow$ & AC $\uparrow$ & EL $\uparrow$ & Avg $\uparrow$ \\
\midrule
BAGEL+GSI-Syn$^{\S}$ & \textbf{24.01} & \textbf{19.41} & \textbf{31.64} & \textbf{22.61} & \textbf{24.42} \\
Qwen-Image-Edit$^{\S}$ & 20.4 & \underline{17.73} & \underline{28.67} & 18.48 & \underline{21.32} \\
Nano Banana$^{\S}$ & 20.65 & 16.85 & 28.01 & 19.65 & 21.29 \\
Emu3.5$^{\S}$ & 20.7 & 16.56 & 26.98 & 17.56 & 20.45 \\
OmniGen2$^{\S}$ & 18.71 & 15.03 & 25.94 & 17.13 & 19.2 \\
BAGEL$^{\S}$ & 16.11 & 14.53 & 24.0 & 14.82 & 17.37 \\
UniWorld$^{\S}$ & 12.69 & 11.55 & 20.4 & 11.03 & 13.92 \\
GPT-Image$^{\S}$ & 8.05 & 8.05 & 16.69 & 7.34 & 10.03 \\
AnyEdit$^{\S}$ & 7.0 & 6.46 & 11.85 & 5.5 & 7.7 \\
Ultra$^{\S}$ & 2.2 & 2.21 & 3.46 & 1.86 & 2.43 \\
\midrule
\method\ (FLUX.2) & 21.38 & 16.37 & 21.20 & 20.75 & 19.93 \\
\method\ (FLUX.3) & \underline{22.61} & 16.95 & 22.61 & \underline{21.87} & 21.01 \\
\bottomrule
\end{tabular}
\end{adjustbox}
\caption{\textbf{GSI-Bench, synthetic room} (491 measured object edits). Our FLUX.3 model has the second-highest IC and EL.}
\label{tab:ext_gsifinalgsisynroom}
\end{minipage}\hfill
\begin{minipage}[t]{0.49\linewidth}
\vspace{0pt}
\captionsetup{type=table}
\centering\footnotesize\setlength{\tabcolsep}{3pt}
\begin{adjustbox}{max width=\linewidth}
\begin{tabular}{@{}l ccccc@{}}
\toprule
Method & IC $\uparrow$ & SA $\uparrow$ & AC $\uparrow$ & EL $\uparrow$ & Avg $\uparrow$ \\
\midrule
BAGEL+GSI-Syn$^{\S}$ & 26.0 & 23.66 & 26.0 & 25.36 & 25.25 \\
Nano Banana$^{\S}$ & 27.5 & 18.95 & 27.5 & 26.95 & 25.23 \\
GPT-Image$^{\S}$ & 22.96 & 14.57 & 22.76 & 19.06 & 19.84 \\
Emu3.5$^{\S}$ & 22.0 & 11.28 & 21.8 & 20.21 & 18.82 \\
Qwen-Image-Edit$^{\S}$ & 14.0 & 11.55 & 14.0 & 13.17 & 13.18 \\
BAGEL$^{\S}$ & 12.5 & 13.51 & 12.5 & 12.2 & 12.68 \\
UniWorld$^{\S}$ & 12.0 & 13.81 & 12.0 & 10.61 & 12.11 \\
AnyEdit$^{\S}$ & 6.0 & 7.66 & 6.0 & 5.48 & 6.29 \\
Ultra$^{\S}$ & 1.5 & 2.42 & 1.15 & 1.29 & 1.59 \\
OmniGen2$^{\S}$ & 0.0 & 0.0 & 0.0 & 0.0 & 0.0 \\
\midrule
\method\ (FLUX.2) & \underline{30.30} & \underline{26.10} & \underline{30.20} & \underline{30.03} & \underline{29.16} \\
\method\ (FLUX.3) & \textbf{32.83} & \textbf{26.40} & \textbf{32.73} & \textbf{32.53} & \textbf{31.12} \\
\bottomrule
\end{tabular}
\end{adjustbox}
\caption{\textbf{GSI-Bench, synthetic bathroom} (198 measured object edits). Both \method models outperform every prior editor on all five scores (Avg 29.16 for FLUX.2 and 31.12 for FLUX.3 against 25.25 for BAGEL+GSI-Syn).}
\label{tab:ext_gsifinalgsisynbathroom}
\end{minipage}\par

\par\addvspace{9pt}\noindent
\begin{minipage}[t]{\linewidth}
\vspace{0pt}
\captionsetup{type=table}
\centering\footnotesize\setlength{\tabcolsep}{3pt}
\begin{adjustbox}{max width=\linewidth}
\begin{tabular}{@{}l cccccc@{}}
\toprule
Method & Seen PSNR $\uparrow$ & Seen SSIM $\uparrow$ & Seen LPIPS $\downarrow$ & Unseen PSNR $\uparrow$ & Unseen SSIM $\uparrow$ & Unseen LPIPS $\downarrow$ \\
\midrule
3DIT (multi-task)$^{\S}$ & \textbf{15.21} & 0.3 & 0.472 & 15.2 & 0.292 & 0.477 \\
3DIT (single-task)$^{\S}$ & 14.546 & 0.273 & 0.494 & 14.4 & 0.262 & 0.498 \\
3DIT baseline$^{\S}$ & 13.699 & 0.309 & 0.485 & 14.126 & 0.326 & 0.467 \\
\midrule
\method\ (FLUX.2) & 14.99 & \underline{0.397} & \underline{0.361} & \underline{15.67} & \underline{0.431} & \underline{0.342} \\
\method\ (FLUX.3) & \underline{15.18} & \textbf{0.403} & \textbf{0.354} & \textbf{15.81} & \textbf{0.435} & \textbf{0.338} \\
\bottomrule
\end{tabular}
\end{adjustbox}
\caption{\textbf{OBJect3DIT, translation} (2,048 cases: 1,024 seen and 1,024 unseen). Both \method models have a higher SSIM and a lower LPIPS than every 3DIT variant on seen and unseen objects. On unseen objects our FLUX.3 model also has a higher PSNR than multi-task 3DIT (15.81 against 15.20). Our points are placed automatically from the source mask and the requested position (\cref{tab:supp_point_sources}). Our rows are scored on the region of the edited object with the released evaluator.}
\label{tab:ext_object3dittranslate}
\end{minipage}\par

\par\addvspace{9pt}\noindent
\begin{minipage}[t]{\linewidth}
\vspace{0pt}
\captionsetup{type=table}
\centering\footnotesize\setlength{\tabcolsep}{3pt}
\begin{adjustbox}{max width=\linewidth}
\begin{tabular}{@{}l cccccc@{}}
\toprule
Method & Seen PSNR $\uparrow$ & Seen SSIM $\uparrow$ & Seen LPIPS $\downarrow$ & Unseen PSNR $\uparrow$ & Unseen SSIM $\uparrow$ & Unseen LPIPS $\downarrow$ \\
\midrule
3DIT (multi-task)$^{\S}$ & \textbf{16.859} & 0.382 & 0.429 & \underline{16.279} & 0.366 & 0.447 \\
3DIT (single-task)$^{\S}$ & \underline{16.828} & 0.386 & 0.428 & \textbf{16.293} & 0.372 & 0.445 \\
3DIT baseline$^{\S}$ & 13.179 & 0.269 & 0.54 & 12.848 & 0.27 & 0.538 \\
\midrule
\method\ (FLUX.2) & 15.68 & \underline{0.408} & \underline{0.395} & 15.27 & \underline{0.417} & \underline{0.402} \\
\method\ (FLUX.3) & 15.81 & \textbf{0.415} & \textbf{0.391} & 15.37 & \textbf{0.419} & \textbf{0.399} \\
\bottomrule
\end{tabular}
\end{adjustbox}
\caption{\textbf{OBJect3DIT, rotation} (2,048 cases: 1,024 seen and 1,024 unseen). Both \method models have a higher SSIM and a lower LPIPS than every 3DIT variant on seen and unseen objects. Our points are placed automatically from the source mask and the requested angle (\cref{tab:supp_point_sources}). Our rows are scored on the region of the edited object with the released evaluator.}
\label{tab:ext_object3ditrotate}
\end{minipage}\par

\par\addvspace{9pt}\noindent
\begin{minipage}[t]{\linewidth}
\vspace{0pt}
\captionsetup{type=table}
\centering\footnotesize\setlength{\tabcolsep}{3pt}
\begin{adjustbox}{max width=\linewidth}
\begin{tabular}{@{}l cccccc@{}}
\toprule
Method & Seen PSNR $\uparrow$ & Seen SSIM $\uparrow$ & Seen LPIPS $\downarrow$ & Unseen PSNR $\uparrow$ & Unseen SSIM $\uparrow$ & Unseen LPIPS $\downarrow$ \\
\midrule
3DIT (multi-task)$^{\S}$ & 24.98 & 0.585 & 0.249 & 24.661 & 0.568 & 0.26 \\
3DIT (single-task)$^{\S}$ & 24.937 & 0.588 & 0.254 & 24.474 & 0.561 & 0.26 \\
3DIT baseline$^{\S}$ & 12.494 & 0.383 & 0.465 & 12.123 & 0.379 & 0.459 \\
\midrule
\method\ (FLUX.2) & \underline{24.99} & \underline{0.636} & \textbf{0.188} & \underline{25.26} & \underline{0.650} & \textbf{0.175} \\
\method\ (FLUX.3) & \textbf{25.26} & \textbf{0.643} & \underline{0.189} & \textbf{25.47} & \textbf{0.657} & \underline{0.178} \\
\bottomrule
\end{tabular}
\end{adjustbox}
\caption{\textbf{OBJect3DIT, removal} (2,048 cases: 1,024 seen and 1,024 unseen). Both \method models outperform every 3DIT variant on all three metrics for seen and unseen objects (seen PSNR 25.26 for FLUX.3 and 24.99 for FLUX.2 against 24.98 for multi-task 3DIT). FLUX.3 has the highest PSNR and SSIM and FLUX.2 the lowest LPIPS. Our rows are scored on the region of the edited object with the released evaluator.}
\label{tab:ext_object3ditremove}
\end{minipage}\par

\par\addvspace{9pt}\noindent
\begin{minipage}[t]{\linewidth}
\vspace{0pt}
\captionsetup{type=table}
\centering\footnotesize\setlength{\tabcolsep}{3pt}
\begin{adjustbox}{max width=\linewidth}
\begin{tabular}{@{}l cccccc@{}}
\toprule
Method & Seen PSNR $\uparrow$ & Seen SSIM $\uparrow$ & Seen LPIPS $\downarrow$ & Unseen PSNR $\uparrow$ & Unseen SSIM $\uparrow$ & Unseen LPIPS $\downarrow$ \\
\midrule
3DIT (multi-task)$^{\S}$ & \textbf{13.63} & 0.263 & \underline{0.551} & \textbf{13.088} & 0.261 & 0.568 \\
3DIT (single-task)$^{\S}$ & \underline{13.469} & 0.267 & \textbf{0.549} & \underline{12.974} & 0.261 & \underline{0.566} \\
3DIT baseline$^{\S}$ & 12.297 & 0.269 & 0.594 & 12.542 & 0.275 & 0.584 \\
\midrule
\method\ (FLUX.2) & 12.09 & \textbf{0.345} & 0.561 & 12.16 & \textbf{0.369} & \textbf{0.542} \\
\method\ (FLUX.3) & 11.42 & \underline{0.322} & 0.584 & 11.55 & \underline{0.344} & 0.568 \\
\bottomrule
\end{tabular}
\end{adjustbox}
\caption{\textbf{OBJect3DIT, insertion} (2,048 cases: 1,024 seen and 1,024 unseen). Both \method models have a higher SSIM than every 3DIT variant on seen and unseen objects. Our model receives one target point at the requested position in the input image (\cref{tab:supp_point_sources}). Our rows are scored on the region of the edited object with the released evaluator.}
\label{tab:ext_object3ditinsert}
\end{minipage}\par

\par\addvspace{9pt}\noindent
\begin{minipage}[t]{0.49\linewidth}
\vspace{0pt}
\captionsetup{type=table}
\centering\footnotesize\setlength{\tabcolsep}{3pt}
\begin{adjustbox}{max width=\linewidth}
\begin{tabular}{@{}l ccc@{}}
\toprule
Method & PSNR $\uparrow$ & LPIPS $\downarrow$ & EA $\uparrow$ \\
\midrule
P3Sim~\cite{p3sim}$^{\S}$ & 23.12 & 0.121 & 0.827 \\
3WM~\cite{threewm}$^{\S}$ & 22.73 & 0.133 & 0.797 \\
LRAS~\cite{lee2025lras}$^{\S}$ & 21.85 & 0.212 & 0.798 \\
Diffusion Handles$^{\S}$ & 17.82 & 0.344 & 0.619 \\
DragAnything$^{\S}$ & 15.13 & 0.443 & 0.517 \\
\midrule
\method\ (FLUX.2) & \underline{23.76} & \underline{0.0767} & \underline{0.859} \\
\method\ (FLUX.3) & \textbf{24.46} & \textbf{0.0613} & \textbf{0.879} \\
\bottomrule
\end{tabular}
\end{adjustbox}
\caption{\textbf{3DEditBench} (106 fixed cases). Both \method models outperform every prior method on all three metrics (EA 0.859 for FLUX.2 and 0.879 for FLUX.3 against 0.827 for P3Sim). EA: edit adherence of the released evaluator.}
\label{tab:ext_3deditbench}
\end{minipage}\hfill
\begin{minipage}[t]{0.49\linewidth}
\vspace{0pt}
\captionsetup{type=table}
\centering\footnotesize\setlength{\tabcolsep}{3pt}
\begin{adjustbox}{max width=\linewidth}
\begin{tabular}{@{}l ccc@{}}
\toprule
Method & PSNR dB $\uparrow$ & DINO $\times$100 $\uparrow$ & CLIP logit $\uparrow$ \\
\midrule
LightMover (adaptive pruning)$^{\S}$ & \textbf{20.39} & \underline{80.26} & \underline{91.42} \\
LightMover$^{\ddagger}$ & \textbf{20.39} & \textbf{81.28} & \textbf{91.85} \\
Gemini 2.5 Flash (two-step)$^{\S}$ & \underline{19.59} & 72.46 & 89.72 \\
ObjectMover$^{\S}$ & 19.49 & 78.12 & 90.48 \\
Qwen-Image$^{\S}$ & 19.01 & 69.94 & 87.27 \\
Gemini 2.5 Flash (one-step)$^{\S}$ & 18.18 & 52.06 & 82.21 \\
\midrule
\method\ (FLUX.2) & 19.19 & 78.01 & 90.32 \\
\method\ (FLUX.3) & 19.20 & 76.82 & 89.78 \\
\bottomrule
\end{tabular}
\end{adjustbox}
\caption{\textbf{LightMover} (all 200 cases).}
\label{tab:ext_lightmover}
\end{minipage}\par

\par\addvspace{9pt}\noindent
\begin{minipage}[t]{\linewidth}
\captionsetup{type=table}
\centering\footnotesize\setlength{\tabcolsep}{4pt}
\begin{tabular}{@{}lc@{}}
\toprule
Method & Moving~$\uparrow$ \\
\midrule
Nano Banana$^{\S}$ & 0.099 \\
Seedream~4$^{\S}$ & 0.163 \\
Qwen-Image-Edit$^{\S}$ & 0.311 \\
Edit-R1$^{\S}$ & 0.306 \\
LongCat-Image-Edit$^{\S}$ & 0.373 \\
SpatialEdit-PT$^{\S}$ & 0.186 \\
SpatialEdit$^{\S}$ & 0.673 \\
\midrule
\method\ (FLUX.2) & \underline{0.683} \\
\method\ (FLUX.3) & \textbf{0.736} \\
\bottomrule
\end{tabular}
\caption{\textbf{SpatialEdit, object moves} (276 cases), scored with the released evaluator and judge. Both \method models
outperform every prior method (0.736 for FLUX.3 and 0.683 for FLUX.2 against 0.673 for SpatialEdit, the model released
with the benchmark). Our target points follow the target box of the benchmark (\cref{tab:supp_point_sources}).}
\label{tab:supp_spatialedit}
\end{minipage}\par

\twocolumn\endgroup

\begin{figure*}[!htbp]%
\centering
\includegraphics[width=0.9\linewidth]{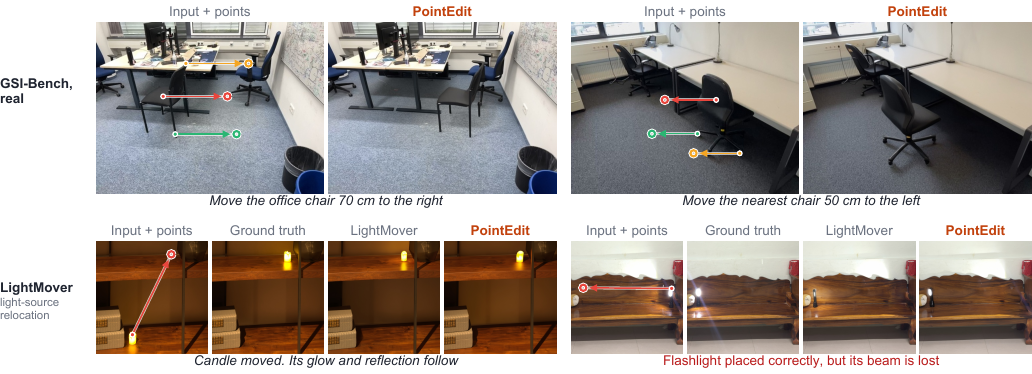}
\caption{\textbf{3D-aware edits and light-source relocation.} GSI-Bench: input with point pairs and ours.
LightMover: input with point pairs, ground truth,
LightMover and ours.  The candle keeps its glow at the new position.}
\label{fig:supp_public_3d}
\end{figure*}

\begin{figure*}[!htbp]%
\centering
\includegraphics[width=\linewidth]{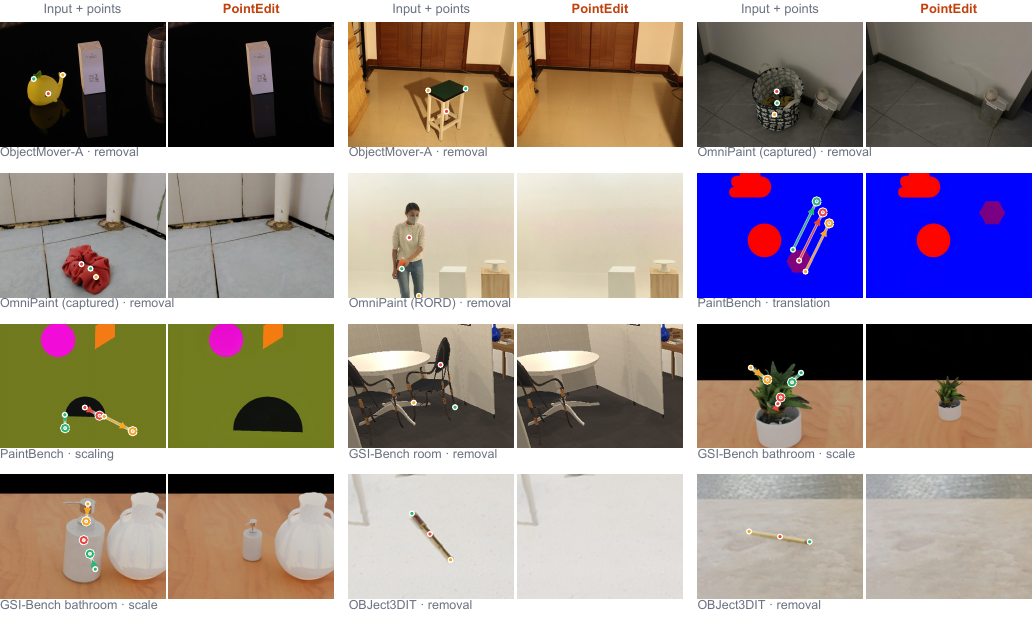}%
\caption{\textbf{Additional public-benchmark examples.} Each group: input with point pairs and ours.
Removal uses source points only. The benchmark and task are named
below each group.}
\label{fig:supp_pubgal_more}
\end{figure*}

\FloatBarrier %
\onecolumn
\begingroup\raggedbottom
\section{Per-Task Results on \renderbench and \realbench}
\label{sec:supp_pertask}

The per-task breakdown locates the gains of the main comparison (\cref{tab:supp_pertask}). Fig.~3 of
the main paper plots six of these methods, and \cref{tab:supp_task_pck} gives the percentage of correct keypoints within 1\% of the image diagonal (PCK@1\%) per task. PointEdit leads on move, rotation, scaling and insertion on both benchmarks and on articulation on \renderbench. The point-map variant leads on \realbench articulation. Trained on our data, FLUX.3~[klein]
raises \realbench rotation from 5.71 to 8.75. GPT-Image-2.5 and Nano
Banana~2 keep unedited content in place (background consistency 8.56--9.02) but bring few moving points to their
targets (PCK@1\% at most 7.0\%, against 43.5\% and 61.0\% for \method in Tab.~1 of the main paper,
\cref{tab:supp_api_metrics}). %
Drag editors have no input for a reference image or for removal, so the main paper compares them on the drag benchmarks
(Sec.~5.4). Here we also run nine drag editors on our two benchmarks with the same point pairs. On moves, rotations, scaling and articulation edits, the tasks they support (\cref{tab:supp_drag_traditional}),
the strongest reach 4.31 (LightningDrag) on \renderbench and 5.67 (ICRDrag) on \realbench in edit precision, against
8.23 and 8.69 for our FLUX.3 model. Among the drag editors, ICRDrag brings the most points to their targets (PCK@1\% of 30.8\% and
51.6\%) and changes the background most (18.6 and 15.9\,dB), and RegionDrag has the highest background PSNR (40.7 and
33.6\,dB) with the lowest PCK@1\% (5.9\% and 1.0\%). The drag editors also deform the object they move
(\cref{fig:supp_drag_recent}). Given the reference
and the input side by side for insertion, or an empty panel next to the input to drag the object into for removal,
they reach at most 4.21 on insertion and 5.26 on removal, against 8.16 to 9.32 for our two models (\cref{tab:supp_drag_insrem}).

\begin{table}[!htb]
\centering\footnotesize\setlength{\tabcolsep}{3.4pt}
\begin{tabular}{@{}l ccccc ccccc@{}}
\toprule
 & \multicolumn{5}{c}{\renderbench} & \multicolumn{5}{c}{\realbench} \\
\cmidrule(lr){2-6}\cmidrule(l){7-11}
Method & Prec. & Ident. & BG & PCK@1\% & BG PSNR & Prec. & Ident. & BG & PCK@1\% & BG PSNR \\
\midrule
InstantDrag~\cite{shin2024instantdrag}$^{\dagger}$ & 3.42 & 4.37 & 4.99 & 10.4 & 26.87 & 4.12 & 4.59 & 4.95 & 17.3 & 20.65 \\
FastDrag~\cite{zhao2024fastdrag}$^{\dagger}$ & 1.94 & 4.74 & 6.19 & 6.7 & 30.15 & 2.01 & 4.66 & 6.19 & 3.3 & 25.02 \\
DragDiffusion$^{\dagger}$ & 2.16 & 6.66 & 6.38 & 8.2 & 30.50 & 3.14 & 6.53 & 6.53 & 7.8 & 24.67 \\
DiffEditor~\cite{mou2024diffeditor}$^{\dagger}$ & 2.20 & 3.99 & 6.57 & 9.6 & 31.85 & 2.08 & 4.32 & 6.59 & 4.5 & 26.35 \\
GoodDrag$^{\dagger}$ & 3.50 & 6.23 & 5.61 & 17.1 & 29.35 & 4.68 & 6.30 & 6.20 & 23.7 & 24.17 \\
RegionDrag~\cite{lu2024regiondrag}$^{\dagger}$ & 0.66 & 8.27 & 8.76 & 5.9 & \textbf{40.70} & 0.48 & \underline{8.17} & 8.82 & 1.0 & \textbf{33.58} \\
LightningDrag~\cite{shi2024instadrag}$^{\dagger}$ & 4.31 & 6.13 & 6.89 & 15.3 & 30.87 & 4.64 & 5.96 & 6.95 & 20.2 & 26.59 \\
ICRDrag~\cite{icrdrag}$^{\dagger}$ & 4.05 & 4.93 & 3.27 & 30.8 & 18.56 & 5.67 & 5.86 & 3.89 & 51.6 & 15.93 \\
GeoDrag~\cite{geodrag}$^{\dagger}$ & 1.97 & 4.13 & 6.09 & 6.7 & 29.95 & 2.14 & 4.41 & 6.13 & 3.6 & 24.79 \\
\midrule
\method\ (FLUX.2) & \underline{7.80} & \underline{8.38} & \underline{9.58} & \textbf{45.7} & \underline{40.18} & \underline{7.95} & 7.87 & \underline{8.96} & \underline{64.5} & \underline{31.60} \\
\method\ (FLUX.3) & \textbf{8.23} & \textbf{8.80} & \textbf{9.66} & \underline{44.6} & 39.19 & \textbf{8.69} & \textbf{8.72} & \textbf{9.15} & \textbf{69.9} & 31.36 \\
 
\bottomrule
\end{tabular}
\caption{\textbf{Drag editors on the tasks they support} (moves, rotations, scaling and articulation edits of both
benchmarks). Our FLUX.3 model has the highest edit precision (8.23 and 8.69, against at most 4.31 and 5.67 for a drag editor), and both \method models outperform every drag editor in edit precision and PCK@1\%. Prec., Ident., BG, PCK@1\% and BG PSNR follow Tab.~1 of the main paper. All editors receive the same
point pairs. Each metric uses all cases with a valid output and measurement.}
\label{tab:supp_drag_traditional}
\end{table}

\begin{table*}[!htb]
\centering\footnotesize\setlength{\tabcolsep}{5pt}
\begin{tabular}{@{}l cc cc@{}}
\toprule
 & \multicolumn{2}{c}{\renderbench} & \multicolumn{2}{c}{\realbench} \\
\cmidrule(lr){2-3}\cmidrule(l){4-5}
Method & Insert & Remove & Insert & Remove \\
\midrule
InstantDrag$^{\dagger}$ & 0.05 & 2.08 & 0.03 & 2.39 \\
FastDrag$^{\dagger}$ & 0.00 & 5.06 & 0.07 & 4.57 \\
DragDiffusion$^{\dagger}$ & 0.00 & 0.38 & 0.01 & 0.57 \\
DiffEditor$^{\dagger}$ & 0.50 & 1.04 & 0.60 & 1.37 \\
GoodDrag$^{\dagger}$ & 0.48 & 0.77 & 0.43 & 1.13 \\
RegionDrag$^{\dagger}$ & 0.00 & 0.01 & 0.00 & 0.06 \\
LightningDrag$^{\dagger}$ & 4.21 & 5.26 & 1.50 & 4.32 \\
ICRDrag$^{\dagger}$ & 3.05 & 0.25 & 1.73 & 0.51 \\
GeoDrag$^{\dagger}$ & 0.03 & 5.14 & 0.17 & 4.84 \\
\midrule
\method\ (FLUX.2) & \textbf{8.57} & \underline{9.25} & \underline{8.38} & \underline{8.16} \\
\method\ (FLUX.3) & \underline{8.40} & \textbf{9.32} & \textbf{8.54} & \textbf{8.61} \\
 
\bottomrule
\end{tabular}
\caption{\textbf{Drag editors on insertion and removal.} Drag editors have no input for a reference image or for removal. Adapted inputs: for insertion, the reference and the input side by side, and for removal, the source points dragged into an empty panel next to the input. With these inputs they reach at most 4.21 on insertion and 5.26 on removal, against 8.16 to 9.32 for \method (edit precision, 0--10).}
\label{tab:supp_drag_insrem}

\vspace{1.6em}
\centering\footnotesize\setlength{\tabcolsep}{3pt}
\begin{adjustbox}{max width=\linewidth}
\begin{tabular}{@{}l cccccc c cccccc c@{}}
\toprule
& \multicolumn{7}{c}{\renderbench} & \multicolumn{7}{c}{\realbench} \\
\cmidrule(lr){2-8}\cmidrule(l){9-15}
Method & Move & Rotate & Scale & Artic. & Insert & All & Cov. & Move & Rotate & Scale & Artic. & Insert & All & Cov. \\
\midrule
FLUX.2 [klein] 4B (base) & 0.4 & 2.5 & 8.1 & 5.9 & 0.0 & 3.7 & 0.89 & 0.0 & 0.5 & 0.9 & 5.1 & 0.9 & 1.2 & 0.91 \\
FLUX.2 [klein] 9B (base) & 0.4 & 1.2 & 8.1 & 5.1 & 0.0 & 3.3 & 0.80 & 0.0 & 0.5 & 4.0 & 5.8 & 0.3 & 1.8 & 0.81 \\
FLUX.1 Kontext [dev] & 0.4 & 0.8 & 4.7 & 5.9 & 0.0 & 2.6 & 0.86 & 0.7 & 0.5 & 5.8 & 6.5 & 0.0 & 2.3 & 0.82 \\
Qwen-Image-Edit-2511 & 1.3 & 1.7 & 10.7 & 5.9 & 0.0 & 4.3 & 0.83 & 4.7 & 1.8 & 4.4 & 8.7 & 0.6 & 3.3 & 0.82 \\
Nano Banana 2 & 2.6 & 3.8 & 16.0 & 8.4 & 2.4 & 7.0 & 0.83 & 4.0 & 6.4 & 8.9 & 6.5 & 1.2 & 5.0 & 0.91 \\
Nano Banana 3 & 17.1 & 2.1 & 23.5 & 12.7 & 6.3 & 12.9 & 0.83 & 18.7 & 11.9 & 29.3 & 13.8 & 7.1 & 15.3 & 0.92 \\
GPT-Image-2.5 & 3.8 & 2.5 & 13.2 & 11.0 & 0.0 & 6.7 & 0.86 & 3.3 & 4.2 & 11.1 & 12.3 & 1.2 & 5.7 & 0.89 \\
FLUX.3 [klein] 5.6B (base) & 56.8 & 2.9 & 83.3 & 3.8 & 30.2 & 35.7 & 0.77 & \underline{82.0} & 14.2 & 90.2 & 27.5 & 31.8 & 47.2 & 0.82 \\
\midrule
\method (FLUX.2), points only & \underline{65.0} & \textbf{15.0} & 88.0 & \underline{12.9} & \underline{31.0} & 43.3 & 0.80 & 80.7 & 21.5 & 91.1 & 55.8 & 47.2 & 57.1 & 0.82 \\
\method (FLUX.2), points + text + mask & \textbf{66.2} & \underline{13.3} & \underline{89.7} & \textbf{14.6} & 27.0 & \textbf{43.5} & 0.79 & \underline{82.0} & \underline{27.4} & \underline{92.0} & \underline{59.4} & \textbf{53.1} & \underline{61.0} & 0.83 \\
\method (FLUX.3), points + text + mask & \underline{65.0} & 10.4 & \textbf{91.7} & 12.7 & \textbf{34.1} & \underline{43.4} & 0.79 & \textbf{85.3} & \textbf{37.4} & \textbf{96.4} & \textbf{61.6} & \underline{50.9} & \textbf{64.1} & 0.83 \\
 
\bottomrule
\end{tabular}
\end{adjustbox}
\caption{\textbf{PCK@1\% per task} (\%), for the outputs of Tab.~1 of the main paper. On every task with moving points on both benchmarks, one of our
models brings the most moving points to their targets. The All columns
are the values of Tab.~1. Cov.: fraction of moving points that RoMa~v2 tracks. Removal has no moving points.}
\label{tab:supp_task_pck}
\end{table*}

\begin{table}[!htb]
\centering\footnotesize\setlength{\tabcolsep}{5.5pt}
\renewcommand{\arraystretch}{1.14}
\begin{tabular}{@{}l ccccccc@{}}
\toprule
\renderbench & Move & Rotate & Scale & Articulate & Insert & Remove & All \\
\midrule
InstantDrag$^{\dagger}$ & 2.97 & 2.83 & 4.22 & 3.68 &  &  & 3.42 \\
FastDrag$^{\dagger}$ & 1.41 & 2.51 & 1.79 & 2.04 &  &  & 1.94 \\
DragDiffusion$^{\dagger}$ & 3.17 & 1.51 & 2.73 & 1.24 &  &  & 2.16 \\
DiffEditor$^{\dagger}$ & 1.51 & 2.64 & 2.82 & 1.84 &  &  & 2.20 \\
GoodDrag$^{\dagger}$ & 5.27 & 2.14 & 4.09 & 2.53 &  &  & 3.50 \\
RegionDrag$^{\dagger}$ & 0.17 & 0.82 & 0.85 & 0.80 &  &  & 0.66 \\
LightningDrag$^{\dagger}$ & 5.47 & 3.08 & 3.27 & 5.44 &  &  & 4.31 \\
ICRDrag$^{\dagger}$ & 5.28 & 2.06 & 5.27 & 3.65 &  &  & 4.05 \\
GeoDrag$^{\dagger}$ & 1.66 & 2.31 & 2.18 & 1.74 &  &  & 1.97 \\
FLUX.2 [klein] 4B (base) & 0.67 & 2.00 & 1.14 & 2.47 & 2.67 & 5.55 & 2.41 \\
Nano Banana 2 & 3.95 & 4.56 & 4.13 & 4.08 & 3.52 & 9.47 & 5.09 \\
Nano Banana 3 & 6.83 & 5.28 & 5.14 & 6.53 & 4.55 & \underline{9.55} & 6.47 \\
GPT-Image-2.5 & 5.72 & 4.56 & 5.29 & 5.15 & 3.26 & \textbf{9.59} & 5.80 \\
FLUX.3 [klein] 5.6B (base) & 8.31 & 4.24 & 8.47 & 3.19 & 7.33 & \underline{9.55} & 6.80 \\
MetaPoint$^{*}$ & 6.66 & 3.17 & 6.12 & 2.48 & 6.15 & 8.49 & 5.46 \\
Point maps & 8.72 & \underline{7.04} & 8.81 & 6.78 & \underline{8.48} & 9.28 & \underline{8.16} \\
\midrule
\method (FLUX.2), points only & \textbf{8.79} & 6.14 & 8.66 & 6.87 & 8.43 & 9.03 & 7.94 \\
\method (FLUX.2), points + text + mask & 8.68 & 6.74 & \underline{8.87} & \underline{6.94} & \textbf{8.57} & 9.25 & 8.14 \\
\method (FLUX.3), points + text + mask & \underline{8.78} & \textbf{7.41} & \textbf{9.00} & \textbf{7.76} & 8.40 & 9.32 & \textbf{8.45} \\
 
\bottomrule
\end{tabular}

\vspace{0.6em}
\begin{tabular}{@{}l ccccccc@{}}
\toprule
\realbench & Move & Rotate & Scale & Articulate & Insert & Remove & All \\
\midrule
InstantDrag$^{\dagger}$ & 3.74 & 2.85 & 4.33 & 6.22 &  &  & 4.12 \\
FastDrag$^{\dagger}$ & 2.58 & 1.01 & 2.15 & 2.76 &  &  & 2.01 \\
DragDiffusion$^{\dagger}$ & 3.96 & 1.36 & 3.48 & 4.54 &  &  & 3.14 \\
DiffEditor$^{\dagger}$ & 1.10 & 1.27 & 2.44 & 3.83 &  &  & 2.08 \\
GoodDrag$^{\dagger}$ & 6.55 & 2.27 & 5.26 & 5.53 &  &  & 4.68 \\
RegionDrag$^{\dagger}$ & 0.06 & 0.33 & 0.64 & 0.91 &  &  & 0.48 \\
LightningDrag$^{\dagger}$ & 4.88 & 4.15 & 4.03 & 6.17 &  &  & 4.64 \\
ICRDrag$^{\dagger}$ & 5.58 & 4.55 & 7.08 & 5.26 &  &  & 5.67 \\
GeoDrag$^{\dagger}$ & 2.30 & 1.23 & 2.51 & 2.77 &  &  & 2.14 \\
FLUX.2 [klein] 4B (base) & 1.36 & 1.34 & 2.11 & 1.52 & 2.92 & 5.21 & 2.67 \\
Nano Banana 2 & 3.80 & 4.16 & 4.19 & 3.30 & 3.87 & 9.13 & 4.98 \\
Nano Banana 3 & 7.02 & 6.60 & 6.16 & 4.85 & 5.21 & \textbf{9.72} & 6.69 \\
GPT-Image-2.5 & 5.96 & 4.50 & 5.99 & 5.54 & 4.05 & \underline{9.64} & 5.97 \\
FLUX.3 [klein] 5.6B (base) & \underline{9.04} & 5.71 & \underline{8.87} & 6.54 & 8.16 & 8.48 & 7.87 \\
MetaPoint$^{*}$ & 4.58 & 2.88 & 4.11 & 2.13 & 5.82 & 7.38 & 4.84 \\
Point maps & 8.62 & \underline{7.51} & 8.47 & \textbf{7.80} & 8.37 & 7.81 & \underline{8.10} \\
\midrule
\method (FLUX.2), points only & 8.17 & 6.90 & 8.02 & 6.43 & 8.12 & 7.61 & 7.63 \\
\method (FLUX.2), points + text + mask & 8.58 & 7.29 & 8.72 & 7.04 & \underline{8.38} & 8.16 & \underline{8.10} \\
\method (FLUX.3), points + text + mask & \textbf{9.06} & \textbf{8.75} & \textbf{9.04} & \underline{7.64} & \textbf{8.54} & 8.61 & \textbf{8.64} \\
 
\bottomrule
\end{tabular}
\caption{\textbf{General-purpose editors lead on removal. Ours (\method) leads on every other task among the editors in this table}
(our point-map variant on \realbench articulation edits). Our FLUX.3 model has the highest All score on both benchmarks (8.45 and 8.64). GPT-Image-2.5 and Nano Banana~2 use the same guide images and source masks, without text coordinates. Nano Banana~3 also receives normalized point coordinates. FLUX.3~[klein] base receives its native layout prompt with source and target boxes, and FLUX.2~[klein] 4B (base) receives the source box as text, the format with higher overall edit precision on both benchmarks (\cref{tab:supp_adapter}). Points only: the full model with text and mask removed at
test time. MetaPoint$^{*}$ (our reimplementation) is trained with the same data and schedule. The drag editors$^{\dagger}$ run from official code
with the same point pairs. Their insertion and removal scores are in \cref{tab:supp_drag_insrem}, and their All column
averages over the cases of the four tasks they support. ICRDrag also receives the source mask moved by the similarity transform that best
fits the point pairs.}
\label{tab:supp_pertask}
\end{table}

\begin{figure}[p]
\centering
\includegraphics[width=\linewidth,height=0.87\textheight,keepaspectratio]{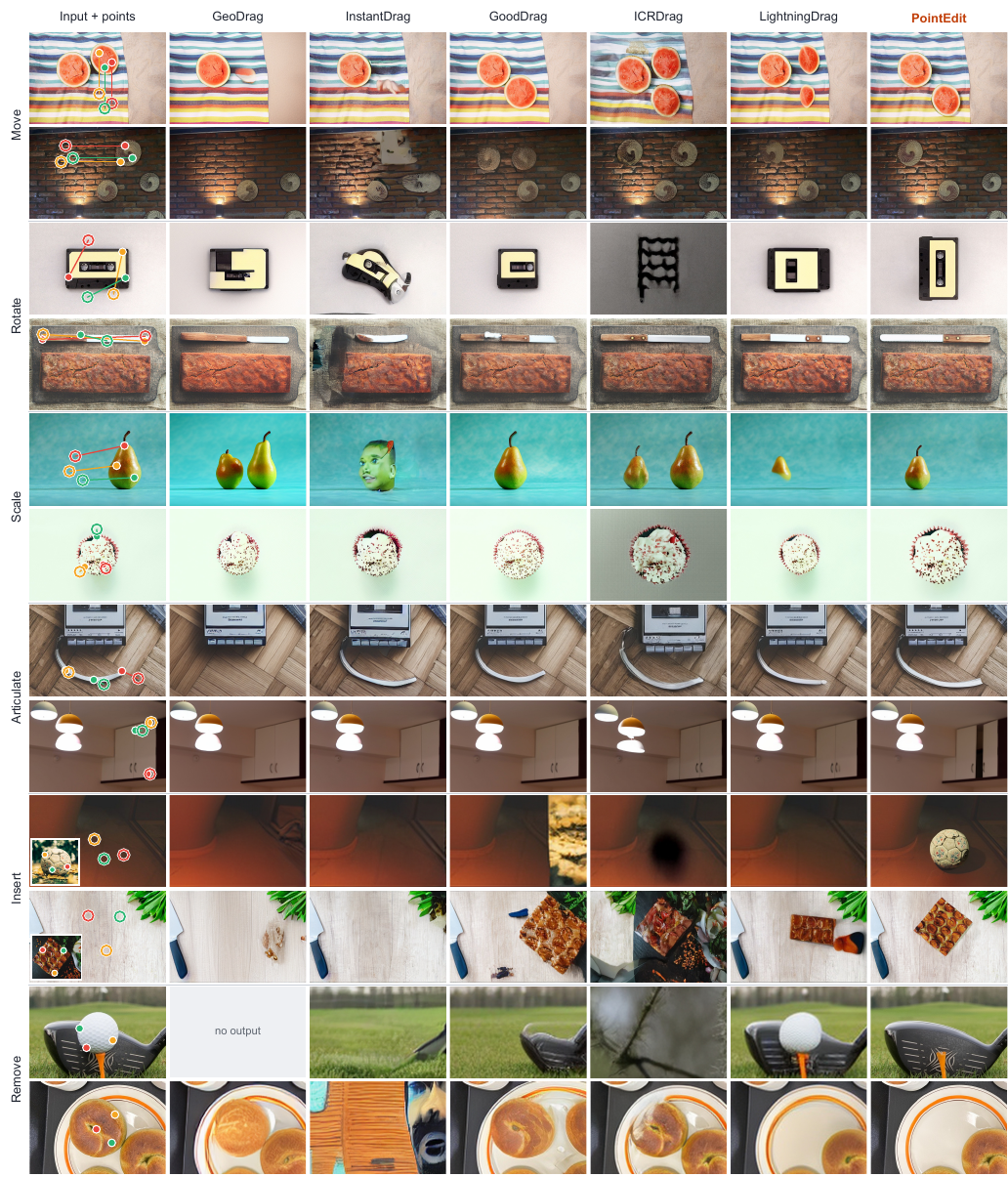}
\caption{\textbf{Drag editors on \realbench.} \method carries out each move, rotation, scaling, articulation, insertion and removal as the point pairs (source points for removal) specify. Most drag-editor outputs distort the object, leave it in place, or do not insert or remove it. Two cases per task. Dots are source points and rings their targets. For
insertion, the inset is the reference image. The five drag editors shown
receive the same point pairs on moves, rotations, scaling and articulation. ICRDrag also receives the source mask moved by the similarity transform that best fits the
point pairs. Insertion and removal rows use the adapted inputs of \cref{tab:supp_drag_insrem}. GeoDrag returns no output
for the golf-ball removal.}
\label{fig:supp_drag_recent}
\end{figure}

\FloatBarrier %
\section{Inputs and Number of Points}
\label{sec:supp_inputs}

\para{Effect of text and mask.} \Cref{tab:supp_inputs_pertask} breaks edit precision down by task. \Cref{tab:inputs} gives
the full scores behind Sec.~5.3 of the main paper, including object and background consistency. On
\realbench, adding a mask to point pairs gives the largest precision gains on removal ($+0.63$), scaling ($+0.41$)
and moves ($+0.39$). Adding text gives its largest gains on articulation ($+0.54$) and scaling ($+0.46$).

\begin{table}[!htb]
\centering\footnotesize\setlength{\tabcolsep}{6pt}
\begin{tabular}{@{}l ccccccc@{}}
\toprule
Inputs & Move & Rotate & Scale & Articulate & Insert & Remove & All \\
\midrule
\multicolumn{8}{@{}l}{\emph{\renderbench}} \\
Points only & \underline{8.79} & 6.14 & 8.66 & 6.87 & 8.43 & 9.03 & 7.94 \\
Points + text & 8.63 & \underline{6.65} & 8.69 & \textbf{7.20} & \underline{8.52} & 9.06 & \underline{8.09} \\
Points + mask & \textbf{8.81} & 6.28 & \underline{8.81} & 6.58 & \underline{8.52} & \textbf{9.34} & 8.01 \\
Points + text + mask & 8.68 & \textbf{6.74} & \textbf{8.87} & \underline{6.94} & \textbf{8.57} & \underline{9.25} & \textbf{8.14} \\
\midrule
\multicolumn{8}{@{}l}{\emph{\realbench}} \\
Points only & 8.17 & 6.90 & 8.02 & 6.43 & 8.12 & 7.61 & 7.63 \\
Points + text & 8.40 & \underline{7.16} & \underline{8.48} & \underline{6.98} & \underline{8.28} & 7.80 & \underline{7.91} \\
Points + mask & \underline{8.56} & 6.82 & 8.43 & 6.67 & 8.08 & \textbf{8.24} & 7.87 \\
Points + text + mask & \textbf{8.58} & \textbf{7.29} & \textbf{8.72} & \textbf{7.04} & \textbf{8.38} & \underline{8.16} & \textbf{8.10} \\
 
\bottomrule
\end{tabular}
\caption{\textbf{Each input helps different tasks.} On \realbench, the mask helps most on removal (8.24 against 7.61 with points only) and text on articulation (6.98 against 6.43). All three inputs give the highest All score. Edit precision per task for one set of weights given points only,
points and text, points and mask, and all three.}
\label{tab:supp_inputs_pertask}
\end{table}

\begin{table}[!htb]
\centering
\footnotesize
\setlength{\tabcolsep}{3.2pt}
\begin{tabular}{@{}l ccc ccc@{}}
\toprule
& \multicolumn{3}{c}{\renderbench} & \multicolumn{3}{c}{\realbench} \\
\cmidrule(lr){2-4}\cmidrule(l){5-7}
Inputs & Prec. & Ident. & BG & Prec. & Ident. & BG \\
\midrule
\multicolumn{7}{@{}l}{\emph{one model trained with points, text and mask, inputs removed at test time}} \\
Points only & 7.94 & 8.16 & 9.47 & 7.63 & 7.63 & 8.59 \\
Points + text & \underline{8.09} & \underline{8.38} & 9.50 & \underline{7.91} & \underline{7.82} & 8.74 \\
Points + mask & 8.01 & 8.20 & \textbf{9.56} & 7.87 & 7.70 & \underline{8.91} \\
Points + text + mask & \textbf{8.14} & \textbf{8.40} & \underline{9.55} & \textbf{8.10} & \textbf{7.97} & \textbf{8.96} \\
 
\bottomrule
\end{tabular}
\caption{\textbf{Point pairs carry the edit.} With one set of weights, point pairs alone reach a precision of 7.94 and 7.63. Text and mask raise it to 8.14 and 8.10. One model, inputs removed at test time.
Prec., Ident., BG: judge scores (0--10) for edit
precision, object consistency and background consistency.}
\label{tab:inputs}
\end{table}

\para{How many point pairs an edit needs.} The one-, two- and three-point-pair settings in Fig.~6 of the main paper keep the first
one, two and three annotated point pairs of each case. The
per-task curves are discussed in Sec.~5.3 of the main paper. \Cref{fig:supp_points_examples} shows the failures of a
single point pair (a star shrinks when it should grow, a moved pencil
points in the wrong direction, a bent leaf loses the rest of the plant) and how more point pairs remove them.

\para{Where the point pairs lie.}\label{sec:supp_placement} We vary placement on 291 \renderbench cases (75 moves, 72
rotations, 75 scalings and 69 articulation edits) with the same FLUX.2 weights, text, mask and 28-step sampler. For each case
we select two or five source points from the renderer's correspondences inside the source mask, excluding the annotated
point pairs, with three fixed rules that share the point nearest the mask centroid as their first point: clustered (closest
to that point), random, and spread (largest minimum distance). The sets of two point pairs are subsets of the
sets of five. Each setting runs with seeds 111 and 222. We average the two seeds per case, and the judge and PCK
use the annotated point pairs. Placement matters more than count (\cref{tab:placement}). Spreading the point pairs raises
precision by 2.27 with two point pairs and 2.19 with five (paired 95\% intervals $[1.97,2.57]$ and $[1.93,2.44]$), and the
count-by-placement interaction is small ($-0.08$, $[-0.44,0.27]$). Two spread point pairs exceed five clustered point pairs in
precision (6.29 against 5.42).

\begin{table}[!htb]
\centering\footnotesize\setlength{\tabcolsep}{4pt}
\begin{tabular}{@{}l ccc ccc@{}}
\toprule
& \multicolumn{3}{c}{Two point pairs} & \multicolumn{3}{c}{Five point pairs} \\
\cmidrule(lr){2-4}\cmidrule(l){5-7}
Placement & Prec. & PCK & PSNR & Prec. & PCK & PSNR \\
\midrule
Clustered & 4.02 & 22.0 & 17.89 & 5.42 & 32.8 & 19.09 \\
Random & \underline{5.29} & \underline{29.0} & \underline{18.64} & \underline{6.97} & \underline{43.1} & \underline{20.29} \\
Spread & \textbf{6.29} & \textbf{35.3} & \textbf{19.29} & \textbf{7.60} & \textbf{45.6} & \textbf{20.93} \\
 
\bottomrule
\end{tabular}
\caption{\textbf{Placement matters more than count in edit precision.} Spread point pairs give the highest precision, PCK and PSNR with two and with five point pairs, and two spread point pairs score higher than five clustered point pairs (6.29 against 5.42). 291 \renderbench move, rotation, scaling and articulation cases,
two seeds averaged per case. Prec.: edit precision. PCK: PCK@1\% (\%) of the annotated point pairs. PSNR: edit-region
PSNR (dB) against the ground truth.}
\label{tab:placement}
\end{table}

\begin{figure}[!t]
\centering
\includegraphics[width=\linewidth,height=0.85\textheight,keepaspectratio]{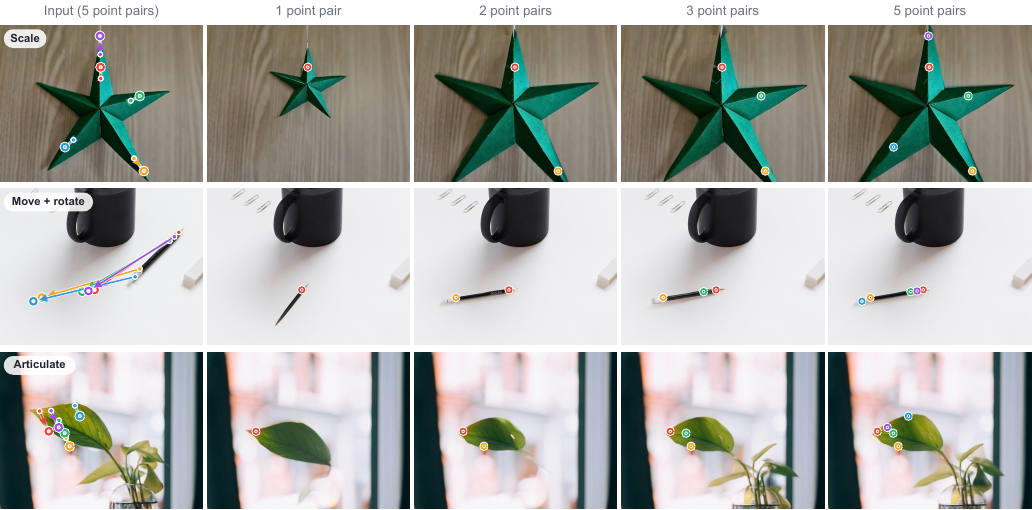}
\caption{\textbf{Additional point pairs constrain more complex edits.} \realbench cases. The input shows all five point pairs,
followed by \method with one, two, three and five point pairs. Rings on each
output mark the targets of the point pairs the model received.}%
\label{fig:supp_points_examples}
\end{figure}

\subsection{Point Configurations}
\label{sec:supp_vocab}

\Cref{tab:vocab} lists the point configurations that specify each edit (Sec.~3.2 of the main paper). Every request
of our benchmarks uses at most five point pairs, or ten clicks, and removal at most five source points. Text and mask are optional. With two point pairs,
spreading them over the object raises precision from 4.02 to 6.29 (\cref{tab:placement}).

\begin{table}[!ht]
\centering
\footnotesize
\setlength{\tabcolsep}{3.5pt}
\begin{tabular}{@{}p{0.43\linewidth} p{0.53\linewidth}@{}}
\toprule
Edit & Points \\
\midrule
Move                            & 1 source--target point pair on the object \\
Rotate in plane, scale          & 2 point pairs on the object \\
Rotate out of plane             & $\geq$3 point pairs on the object \\
Move + rotate / scale           & 2 point pairs (in-plane rotation or scaling), $\geq$3 (out-of-plane rotation) \\
Articulate or deform a part       & point pairs on the part, optional stationary point pairs on the rest \\
Insert                          & source points on reference image $R$, targets in the output \\
Remove                          & source points only, no targets \\
Keep content fixed (\cref{sec:supp_stationary})  & stationary point (zero motion) \\
\bottomrule
\end{tabular}
\vspace{-0.5em}
\caption{\textbf{Point configurations per edit.}%
}
\label{tab:vocab}
\vspace{-1em}
\end{table}

\subsection{Confidence Intervals of the Input Ablations}
\label{sec:supp_ci}

Every input-removal interval on \realbench excludes zero, so both text and mask contribute on real photographs (\cref{tab:supp_ci}).

\begin{table}[!ht]
\centering\scriptsize\setlength{\tabcolsep}{2.5pt}
\begin{tabular}{@{}l c c@{}}
\toprule
Difference from full model & \renderbench & \realbench \\
\midrule
Points only & $-0.19$ [$-0.34$, $-0.04$] & $-0.47$ [$-0.63$, $-0.31$] \\
Points + text & $-0.05$ [$-0.16$, $+0.07$] & $-0.19$ [$-0.31$, $-0.05$] \\
Points + mask & $-0.12$ [$-0.23$, $-0.01$] & $-0.22$ [$-0.36$, $-0.09$] \\
 
\bottomrule
\end{tabular}
\caption{\textbf{Confidence intervals for the input ablations} of \cref{tab:inputs} and Sec.~5.3 of the main paper: paired differences in edit precision with 95\% percentile intervals from 2,000 case-level bootstrap
samples. Removing text, mask or both at test time lowers precision on \realbench, and each of these intervals excludes zero.
}
\label{tab:supp_ci}
\end{table}

\FloatBarrier %

\section{More Qualitative Results}
\label{sec:supp_qual}

The qualitative results in this section use \realbench photographs. Point pairs are drawn as filled dots for sources and rings for targets,
with one color per point pair, and the target rings are repeated on every output of an edit with targets. For clarity the figures draw two or three
of the up to five point pairs the model receives (source points only for removal). Only the point-count examples
(\cref{fig:supp_points_examples}) draw every point pair given.

\para{Comparison with general-purpose editors.} Across the outputs of Tab.~1 of the main paper the general-purpose editors fail in several ways. \Cref{fig:supp_compare_more} shows rotation and insertion examples. GPT-Image-2.5 overshoots or undershoots the
requested distance, rescales the object, and often leaves rotations nearly unchanged. It
also turns elongated objects to canonical or mirrored orientations. Mirroring produces handedness errors in combined
move-and-rotate edits and insertions. Nano Banana~2 leaves the image unchanged, overshoots, enlarges or duplicates the object
(copying instead of moving), or copies control marks from the guide into the photograph.
FLUX.3~[klein] base places inserted objects near their targets but often misses the requested orientation.

\para{Task galleries and combined-operation examples.} \Cref{fig:supp_gallery_move,fig:supp_gallery_rotate,fig:supp_gallery_scale,fig:supp_gallery_combined,fig:supp_gallery_shape,fig:supp_gallery_insert,fig:supp_gallery_remove}
show further results of \method across the six tasks, with an additional gallery of combined-operation examples.
\Cref{fig:supp_gallery_clutter} shows edits in cluttered scenes, where every other object stays in place.

\begin{figure}[!ht]
\centering
\includegraphics[width=0.92\linewidth]{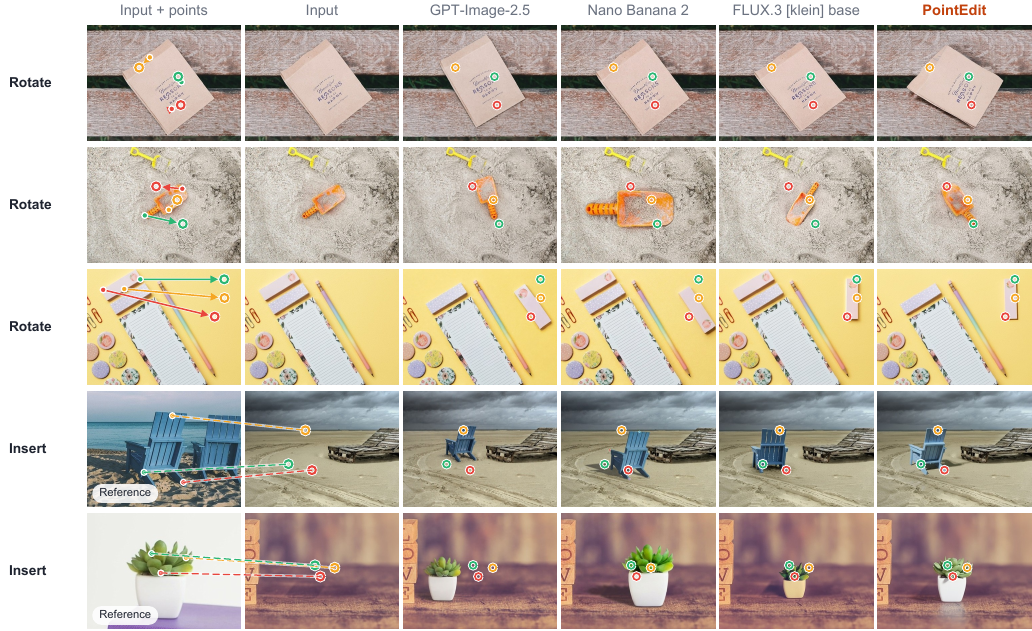}
\caption{\textbf{\method follows the requested rotation and placement more closely.} Columns: input with point pairs, input,
GPT-Image-2.5, Nano Banana~2, FLUX.3~[klein] base and \method. For insertion, the first column is the reference image and
dashed lines link its source points to the targets in the scene. Rings on every output mark the targets. Baseline outputs come
from the runs reported in Tab.~1 of the main paper.}
\label{fig:supp_compare_more}
\end{figure}
\twocolumn\endgroup

\begin{figure*}[!p]
\centering
\includegraphics[width=\linewidth,height=0.445\textheight,keepaspectratio]{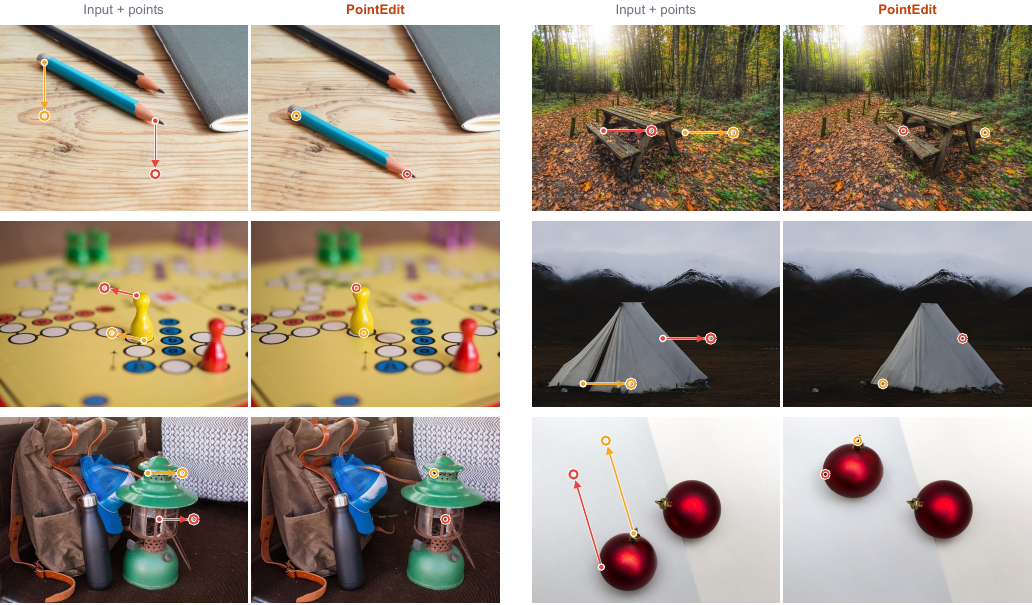}
\caption{\textbf{Objects move to the target points.} Inputs with point pairs and outputs of \method on \realbench.}
\label{fig:supp_gallery_move}

\vspace{1.0em}
\includegraphics[width=\linewidth,height=0.445\textheight,keepaspectratio]{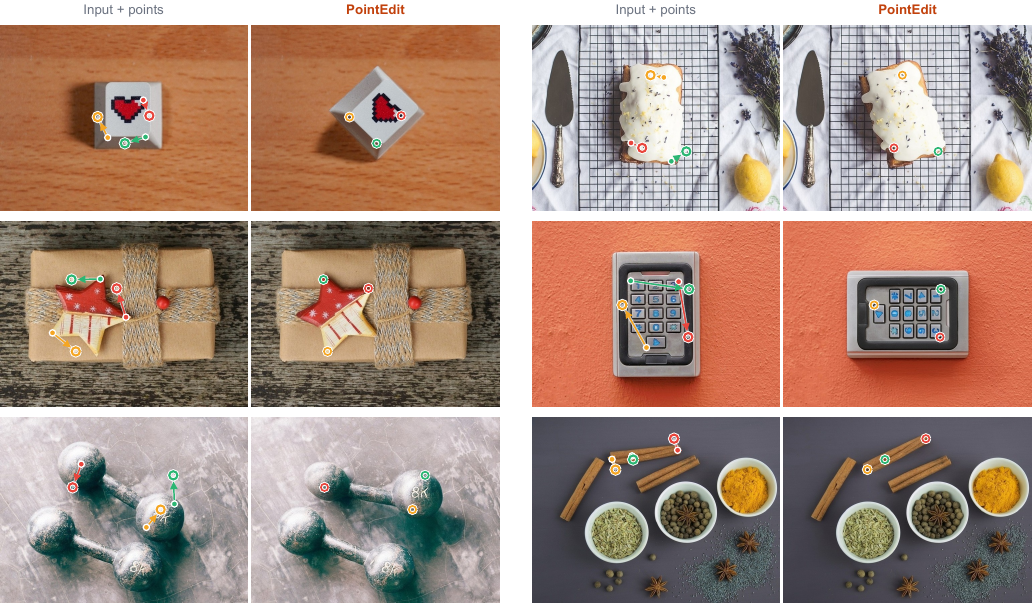}
\caption{\textbf{Spread point pairs set the orientation of rotated objects.} Inputs with point pairs and outputs of \method on \realbench.}
\label{fig:supp_gallery_rotate}
\end{figure*}

\begin{figure*}[!p]
\centering
\includegraphics[width=\linewidth,height=0.445\textheight,keepaspectratio]{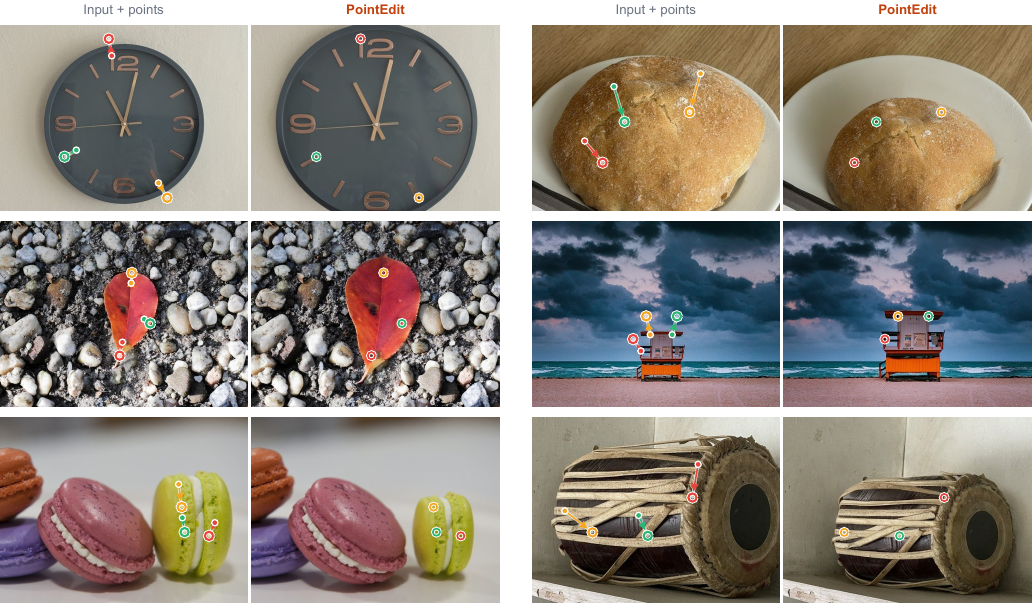}
\caption{\textbf{Point pairs set the new size and position.} Inputs with point pairs and outputs of \method on \realbench.}
\label{fig:supp_gallery_scale}

\vspace{1.0em}
\includegraphics[width=\linewidth,height=0.445\textheight,keepaspectratio]{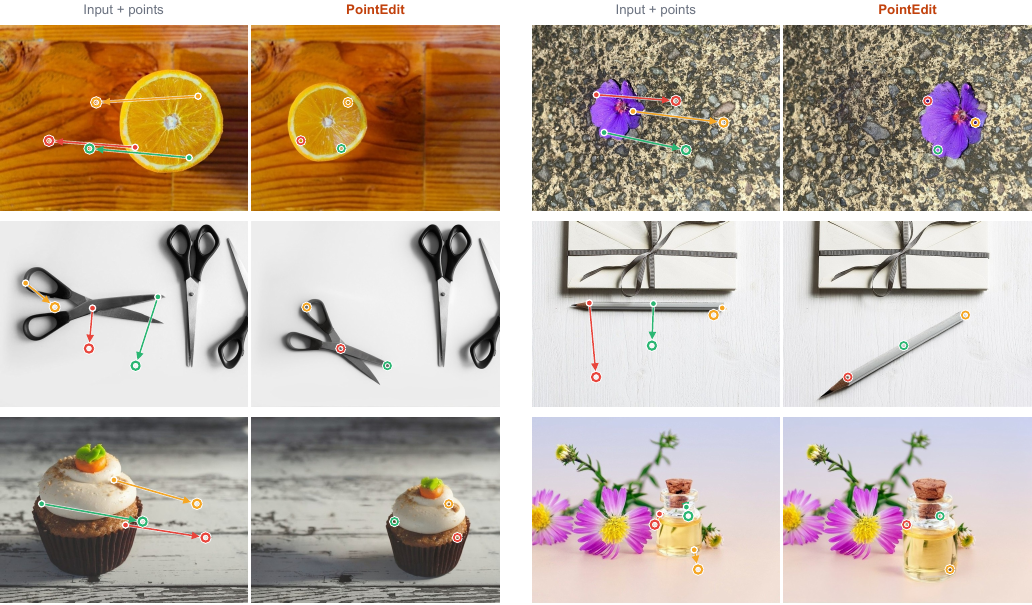}
\caption{\textbf{Point pairs specify a move and a rotation or scaling in one edit.} A move with a rotation counts as Rotate and a move with scaling as Scale. Inputs with point pairs and outputs of \method on \realbench.}
\label{fig:supp_gallery_combined}
\end{figure*}

\begin{figure*}[!p]
\centering
\includegraphics[width=\linewidth,height=0.445\textheight,keepaspectratio]{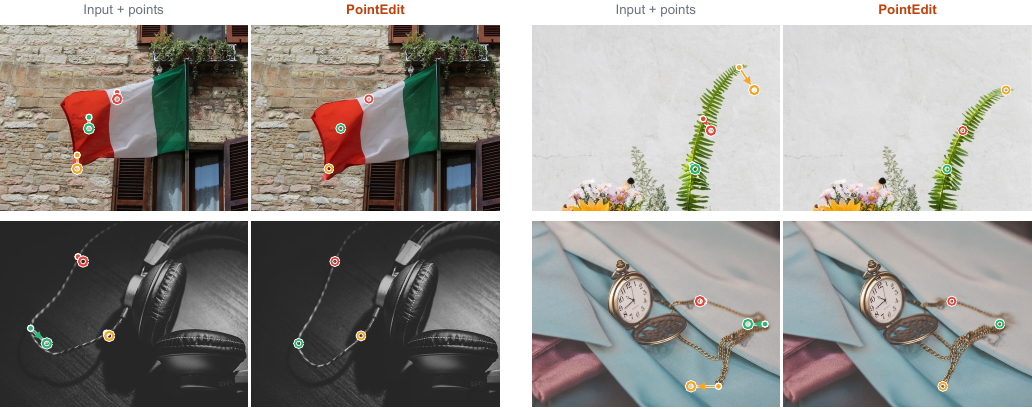}
\caption{\textbf{Point pairs on parts move them while the rest stays.} Inputs with point pairs and outputs of \method on \realbench.}
\label{fig:supp_gallery_shape}

\vspace{1.0em}
\includegraphics[width=\linewidth,height=0.445\textheight,keepaspectratio]{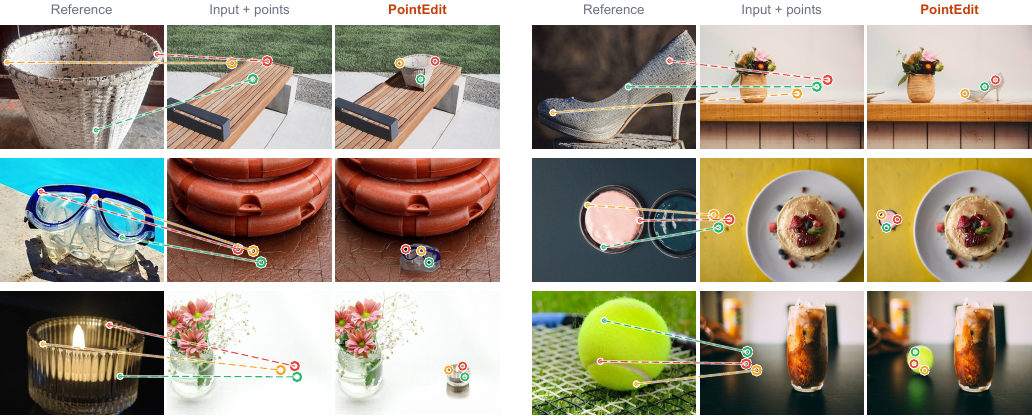}
\caption{\textbf{Reference objects follow the requested placement and pose.} Reference image with source points, input image with target points and outputs of \method on \realbench.}
\label{fig:supp_gallery_insert}
\end{figure*}

\begin{figure*}[!p]
\centering
\includegraphics[width=\linewidth,height=0.445\textheight,keepaspectratio]{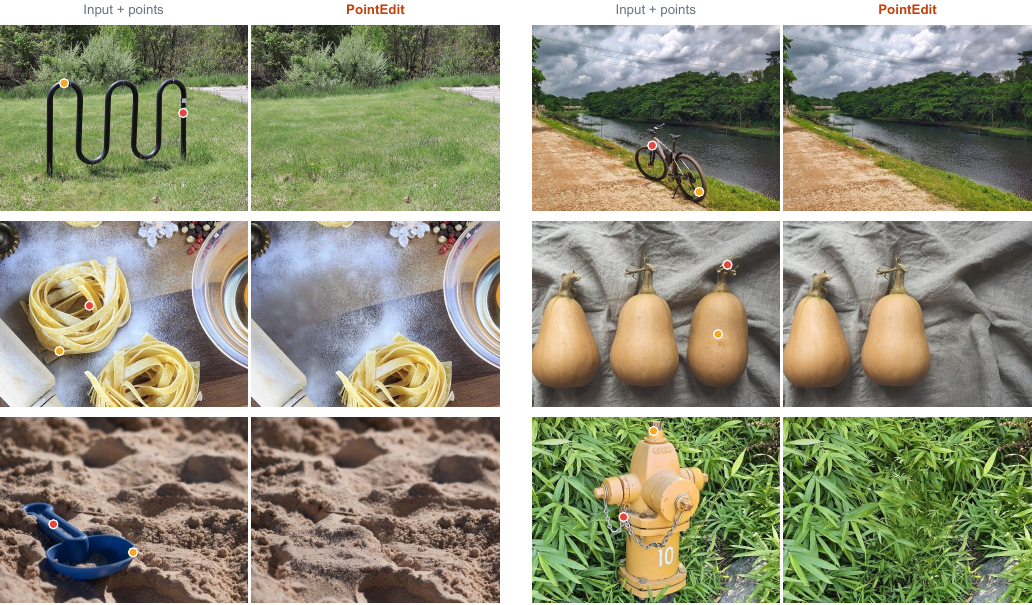}
\caption{\textbf{Source points select the object to remove.} Inputs with source points and outputs of \method on \realbench.}
\label{fig:supp_gallery_remove}

\vspace{1.0em}
\includegraphics[width=\linewidth,height=0.445\textheight,keepaspectratio]{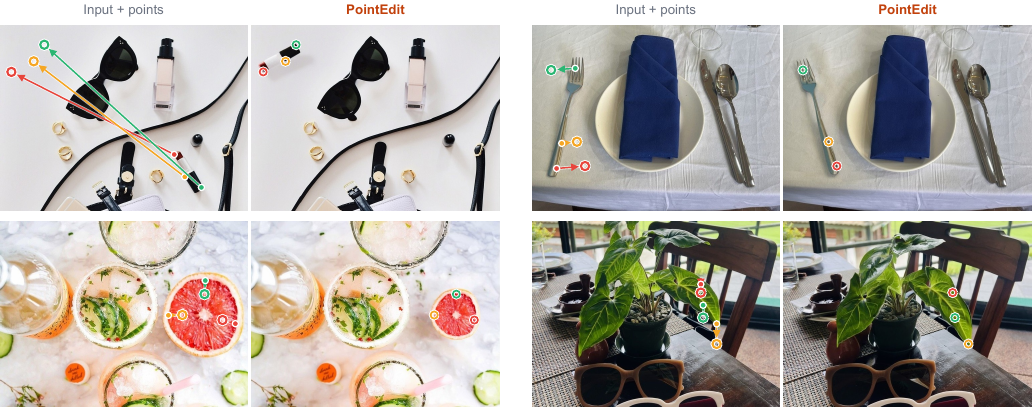}
\caption{\textbf{Edits in cluttered scenes leave the other objects in place.} \realbench cases in which the edited object sits among other objects. Inputs with point pairs and outputs of \method.}
\label{fig:supp_gallery_clutter}
\end{figure*}

\FloatBarrier %
\section{Few-Step Sampling}
\label{sec:supp_steps}

\begin{figure}[!htbp]
\centering
\includegraphics[width=\linewidth,height=0.86\textheight,keepaspectratio]{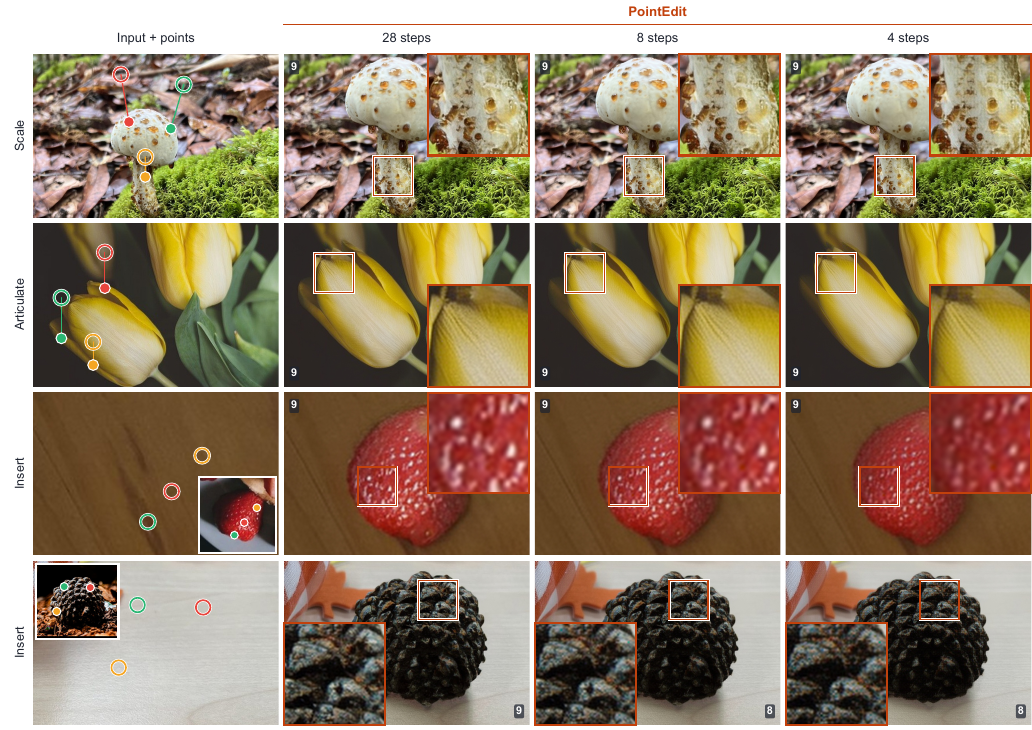}
\caption{\textbf{Four steps keep the edit.} \method\ (FLUX.2) on \realbench at 28, 8 and 4
sampling steps. Dots are source points and rings their targets. For insertion, the inset in the input column is the reference image. The
orange box marks the region magnified in the inset of each output. The number is the edit precision.}
\label{fig:supp_steps_examples}
\end{figure}

\method samples without classifier-free guidance. Every Euler step costs one forward evaluation, and the number of
steps can be cut without any extra training. \Cref{tab:supp_steps} runs both models with the inputs of Tab.~1 of the
main paper at four steps, and FLUX.2 also at eight. The 28-step rows use the outputs of Tab.~1. Four steps keep judged
precision: FLUX.2 scores 8.19 and 8.30 against 8.14 and 8.10 at 28 steps, and FLUX.3 scores 8.45 and 8.63 against
8.45 and 8.64. PCK@1\% rises for both models (FLUX.3: 44.5\% and 65.8\% against 43.4\% and 64.1\%). One edit of a
$1024\times768$ image takes about 1\,s with four steps instead of 5.2\,s on one H100 (examples in \cref{fig:supp_steps_examples}).
By task (\cref{tab:supp_steps_pertask}), four steps raise the edit precision of FLUX.2 on every task of \realbench.

\begin{table}[!htb]
\centering\footnotesize\setlength{\tabcolsep}{2.4pt}
\begin{adjustbox}{max width=\linewidth}
\begin{tabular}{@{}c cccccc cccccc@{}}
\toprule
& \multicolumn{6}{c}{\renderbench} & \multicolumn{6}{c}{\realbench} \\
\cmidrule(lr){2-7}\cmidrule(l){8-13}
Steps & Prec. & Ident. & BG & Visual & PCK@1\% & BG PSNR & Prec. & Ident. & BG & Visual & PCK@1\% & BG PSNR \\
\midrule
\multicolumn{13}{@{}l}{\emph{\method (FLUX.2)}} \\
28 & \underline{8.14} & \textbf{8.40} & \underline{9.55} & \textbf{8.84} & \underline{43.5} & \underline{40.2} & 8.10 & 7.97 & 8.96 & \underline{8.53} & 61.0 & 31.1 \\
8 & 8.13 & \underline{8.34} & \textbf{9.65} & \underline{8.78} & \textbf{44.6} & \textbf{40.6} & \underline{8.20} & \underline{8.07} & \textbf{9.01} & \textbf{8.54} & \underline{63.1} & \underline{31.6} \\
4 & \textbf{8.19} & 8.32 & \textbf{9.65} & 8.73 & \textbf{44.6} & \textbf{40.6} & \textbf{8.30} & \textbf{8.11} & \underline{8.99} & 8.48 & \textbf{63.7} & \textbf{32.0} \\
\midrule
\multicolumn{13}{@{}l}{\emph{\method (FLUX.3)}} \\
28 & \textbf{8.45} & \textbf{8.77} & 9.65 & \textbf{9.00} & 43.4 & \textbf{39.3} & \textbf{8.64} & \textbf{8.60} & \textbf{9.32} & \textbf{8.83} & 64.1 & 31.6 \\
4 & \textbf{8.45} & 8.65 & \textbf{9.66} & 8.93 & \textbf{44.5} & 39.0 & 8.63 & 8.57 & 9.31 & 8.62 & \textbf{65.8} & \textbf{32.3} \\
 
\bottomrule
\end{tabular}
\end{adjustbox}
\caption{\textbf{Four Euler steps keep edit precision.} At four steps, precision is 8.19 and 8.30 for FLUX.2 (8.14 and 8.10 at 28 steps) and 8.45 and 8.63 for FLUX.3 (8.45 and 8.64). Inputs and metrics of Tab.~1 of the main paper. The 28-step rows use the outputs of Tab.~1 of the main paper. Visual: judged visual quality.}
\label{tab:supp_steps}
\end{table}

\noindent
\begin{table*}[!htb]
\centering\footnotesize\setlength{\tabcolsep}{5.5pt}
\renewcommand{\arraystretch}{1.14}
\begin{tabular}{@{}l ccccccc@{}}
\toprule
\renderbench & Move & Rotate & Scale & Articulate & Insert & Remove & All \\
\midrule
\multicolumn{8}{@{}l}{\emph{\method (FLUX.2)}} \\
28 steps & 8.68 & 6.74 & 8.87 & \textbf{6.94} & \textbf{8.57} & 9.25 & \underline{8.14} \\
8 steps & \underline{8.78} & \underline{6.80} & \underline{8.90} & \underline{6.68} & 8.36 & \underline{9.36} & 8.13 \\
4 steps & \textbf{8.95} & \textbf{6.92} & \textbf{8.97} & 6.53 & \underline{8.48} & \textbf{9.43} & \textbf{8.19} \\
\midrule
\multicolumn{8}{@{}l}{\emph{\method (FLUX.3)}} \\
28 steps & 8.78 & \textbf{7.41} & 9.00 & 7.76 & 8.40 & 9.32 & \textbf{8.45} \\
4 steps & \textbf{8.81} & 6.88 & \textbf{9.10} & \textbf{7.90} & \textbf{8.45} & \textbf{9.56} & \textbf{8.45} \\
 
\bottomrule
\end{tabular}

\vspace{0.6em}
\begin{tabular}{@{}l ccccccc@{}}
\toprule
\realbench & Move & Rotate & Scale & Articulate & Insert & Remove & All \\
\midrule
\multicolumn{8}{@{}l}{\emph{\method (FLUX.2)}} \\
28 steps & 8.58 & 7.29 & 8.72 & \underline{7.04} & 8.38 & \underline{8.16} & 8.10 \\
8 steps & \underline{8.87} & \underline{7.45} & \underline{8.89} & 6.96 & \underline{8.47} & \underline{8.16} & \underline{8.20} \\
4 steps & \textbf{8.96} & \textbf{7.51} & \textbf{8.95} & \textbf{7.15} & \textbf{8.66} & \textbf{8.21} & \textbf{8.30} \\
\midrule
\multicolumn{8}{@{}l}{\emph{\method (FLUX.3)}} \\
28 steps & \textbf{9.06} & \textbf{8.75} & 9.04 & 7.64 & 8.54 & \textbf{8.61} & \textbf{8.64} \\
4 steps & 8.97 & 8.66 & \textbf{9.10} & \textbf{7.91} & \textbf{8.59} & 8.46 & 8.63 \\
 
\bottomrule
\end{tabular}
\caption{\textbf{Edit precision per task at each step setting.} Same outputs as \cref{tab:supp_steps}. The 28-step
rows are those of \cref{tab:supp_pertask}.}
\label{tab:supp_steps_pertask}
\end{table*}

\FloatBarrier %
\section{Additional Analyses}
\label{sec:supp_analysis}

\subsection{Inputs of the Compared Editors}
\label{sec:supp_adapter}

For the open-source editors that can use both formats, we compare a source-mask image with a source box in the text
(\cref{tab:supp_adapter}). Tab.~1 of the main paper uses the source box as text for FLUX.2~[klein] 4B and 9B and
Qwen-Image-Edit-2511. This format gives higher edit precision on both benchmarks. On \renderbench, it raises precision
from 1.08 to 2.41 for FLUX.2~[klein] 4B and from 2.29 to 3.32 for 9B. The same change raises precision for
Qwen-Image-Edit-2511 from 2.86 to 3.67. No open-source input variant in \cref{tab:supp_adapter} exceeds 4.12.

\begin{table}[!htb]
\centering\footnotesize\setlength{\tabcolsep}{3pt}
\begin{adjustbox}{max width=\linewidth}
\begin{tabular}{@{}l l ccc ccc@{}}
\toprule
& & \multicolumn{3}{c}{\renderbench} & \multicolumn{3}{c}{\realbench} \\
\cmidrule(lr){3-5}\cmidrule(l){6-8}
Editor & Input & Prec. & Ident. & BG & Prec. & Ident. & BG \\
\midrule
\multicolumn{8}{@{}l}{\emph{Open-source editors}} \\
FLUX.2 [klein] 4B & mask image + coordinates & 1.08 & 7.40 & 8.14 & 1.76 & 6.80 & 7.17 \\
& box as text + coordinates & 2.41 & 7.27 & 7.50 & 2.67 & 6.47 & 6.74 \\
FLUX.2 [klein] 9B & mask image + coordinates & 2.29 & 7.61 & 8.61 & 2.57 & 7.12 & 8.22 \\
& box as text + coordinates & 3.32 & 7.27 & 8.44 & 3.71 & 6.35 & 7.82 \\
FLUX.1 Kontext [dev] & box as text + coordinates & 2.92 & 7.33 & 6.60 & 2.70 & 6.28 & 5.43 \\
Qwen-Image-Edit-2511 & mask image + coordinates & 2.86 & 7.62 & 6.49 & 2.67 & 6.59 & 4.72 \\
& box as text + coordinates & 3.67 & 7.61 & 8.02 & 4.12 & 6.82 & 7.15 \\
 
\bottomrule
\end{tabular}
\end{adjustbox}
\caption{\textbf{Edit precision by input format.} Among the formats in this table, open-source editors reach at most 4.12 in precision. \method (FLUX.2) scores 8.14 and 8.10. Judge scores
(0--10) on all cases. Mask image: the source mask as an extra input image. Box as text: the source box in the prompt, without the mask. Coordinates: point coordinates in the prompt, in percent of the image size.}
\label{tab:supp_adapter}
\end{table}

\para{What each editor receives.} GPT-Image-2.5 and Nano Banana~2 receive the same inputs. For all edits except
insertion: the clean input image, a guide image with up to five drawn point pairs without point identifiers, and the source
mask. For insertion: the clean input and reference images, one guide image showing the reference (left) and the input
(right), and the mask of the reference object. Instructions request a clean output without control annotations, and
removal uses source points only.

\par\medskip

Nano Banana~3 receives the same inputs plus point coordinates normalized by the width and height of each image.
We use medium detail for GPT-Image-2.5 and 1K resolution for both Nano Banana models. The full output frame is resized with bicubic interpolation to the
input canvas before the evaluation crop.
\Cref{tab:supp_api_metrics} compares GPT-Image-2.5 and Nano Banana~2 with \method. \Cref{sec:supp_four_judges} compares all three commercial editors across four judges.

\begin{table}[t]
\centering\footnotesize\setlength{\tabcolsep}{5pt}
\begin{adjustbox}{max width=\linewidth}
\begin{tabular}{@{}l cccc cccc@{}}
\toprule
& \multicolumn{4}{c}{\renderbench} & \multicolumn{4}{c}{\realbench} \\
\cmidrule(lr){2-5}\cmidrule(l){6-9}
& & & \multicolumn{2}{c}{\method} & & & \multicolumn{2}{c}{\method} \\
\cmidrule(lr){4-5}\cmidrule(l){8-9}
Metric & GPT-Image-2.5 & Nano Banana~2 & FLUX.2 & FLUX.3 & GPT-Image-2.5 & Nano Banana~2 & FLUX.2 & FLUX.3 \\
\midrule
Task execution & 7.06 & 6.19 & \underline{8.37} & \textbf{8.62} & 7.80 & 6.71 & \underline{8.73} & \textbf{9.08} \\
Spatial alignment & 4.96 & 4.17 & \underline{8.41} & \textbf{8.57} & 5.03 & 3.95 & \underline{8.54} & \textbf{8.89} \\
Edit precision & 5.80 & 5.09 & \underline{8.14} & \textbf{8.45} & 5.97 & 4.98 & \underline{8.10} & \textbf{8.64} \\
Object consistency & \underline{8.68} & 8.37 & 8.40 & \textbf{8.77} & \underline{8.48} & 7.97 & 7.97 & \textbf{8.60} \\
Background consistency & 9.02 & 8.79 & \underline{9.55} & \textbf{9.65} & 8.56 & 8.73 & \underline{8.96} & \textbf{9.32} \\
Visual quality & \underline{8.99} & 8.70 & 8.84 & \textbf{9.00} & \textbf{9.00} & 8.52 & 8.53 & \underline{8.83} \\
Background PSNR (dB) & 32.59 & 32.23 & \textbf{40.20} & \underline{39.25} & 23.71 & 25.12 & \underline{31.08} & \textbf{31.60} \\
Local DINO cosine $\uparrow$ & 0.749 & 0.702 & \underline{0.759} & \textbf{0.762} & 0.724 & 0.705 & \underline{0.735} & \textbf{0.756} \\
Local DreamSim distance $\downarrow$ & 0.260 & 0.315 & \underline{0.211} & \textbf{0.205} & 0.271 & 0.300 & \underline{0.189} & \textbf{0.176} \\
Moving-point nEPE $\downarrow$ & \underline{0.063} & 0.074 & \textbf{0.041} & \textbf{0.041} & 0.076 & 0.088 & \underline{0.050} & \textbf{0.043} \\
Moving-point PCK@1\% (\%) & 6.7 & 7.0 & \textbf{43.5} & \underline{43.4} & 5.7 & 5.0 & \underline{61.0} & \textbf{64.1} \\
Moving-point PCK@2\% (\%) & 17.7 & 14.9 & \textbf{49.1} & \underline{48.1} & 18.7 & 14.0 & \underline{66.7} & \textbf{69.0} \\
Moving-point tracking coverage & \textbf{0.865} & \underline{0.830} & 0.787 & 0.789 & \underline{0.886} & \textbf{0.907} & 0.827 & 0.832 \\
 
\bottomrule
\end{tabular}
\end{adjustbox}
\caption{\textbf{Every metric of GPT-Image-2.5, Nano Banana~2 and \method under the setup of Tab.~1 of the main paper.}
The two editors keep unedited content but bring few moving points to their targets: their mean per-edit PCK@1\% is at most 7.0\%, against 43.4\% to 64.1\% for \method. Judge scores are 0--10. Higher is
better except where marked $\downarrow$. Local DINO and DreamSim compare the crop of the source object with the crop at its target location in the output.
Moving-point metrics exclude removals. nEPE: mean end-point error over all moving-point matches, normalized by the image diagonal.}
\label{tab:supp_api_metrics}
\end{table}

Qwen-Image-Edit-2511, FLUX.2~[klein] and FLUX.1 Kontext [dev] receive the clean images, the points as text coordinates and the
source box as text, and FLUX.3~[klein] base receives its native layout prompt with boxes. \Cref{tab:supp_adapter}
also reports a source-mask image in place of the box for Qwen-Image-Edit-2511 and FLUX.2~[klein].
For insertion, FLUX.1 Kontext [dev] receives one image with the input on the left and the reference on
the right.

\subsection{Stationary Points for Failure Repair}
\label{sec:supp_stationary}

\begin{figure}[t]
\centering
\includegraphics[width=0.72\linewidth]{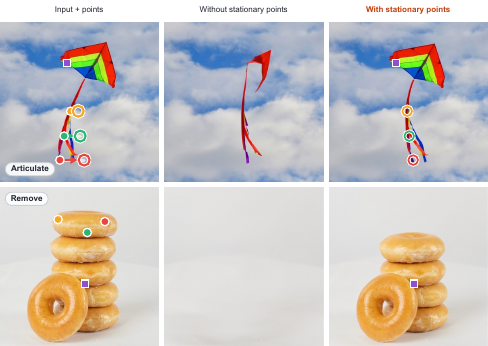}
\caption{\textbf{Stationary points keep nearby content in place.} Two further \realbench cases from the 231-case
experiment, same model and seed with and without stationary points (purple squares). Without them the kite collapses and
every donut is removed. With them the kite keeps its shape and only the top donut is removed.}
\label{fig:supp_stationary_examples}
\end{figure}

The benchmark inputs contain no stationary points. We select every case whose first output was not judged complete (completion verdict, \cref{sec:supp_protocol}) or
scored at most five in precision: 231 cases (\cref{fig:supp_stationary_examples} shows two repairs).
We reuse stationary-point annotations outside the edit mask or previously reviewed points on the object body, with a
reviewed background point as a fallback. Retries use the same FLUX.2 model, five point pairs
(source points for removal), text, mask and 28-step sampler, add stationary points and start
from the original images. We run every case with and without stationary points at seeds 111 and 222, judge each output
against the annotated point pairs and average the two seeds within each case. Results are in \cref{tab:stationary_five}.
Averaging both seeds gives 6.53 against 5.89, a difference of 0.64 with
interval $[0.40,0.88]$. Background consistency is 9.04 against 8.48, with a difference interval of $[0.35,0.79]$.
Intervals use 10,000 case-bootstrap draws over within-case seed means.

\Cref{tab:stationary_seed_tasks} reports every edit type. Removal, articulation and insertion improve at seeds 111 and 222.
The gains averaged across these seeds pass Holm correction over six two-sided paired sign-flip tests (exact enumeration up to 20
nonzero differences, otherwise 50,000 Monte Carlo draws).
 Over both benchmarks, background PSNR rises from 34.6 to 36.1\,dB and
PCK@1\% from 23.9\% to 24.9\% (Tab.~3 of the main paper).

On selected \realbench cases, two-seed background PSNR rises from 28.33 to 31.40\,dB (96 cases), and PCK@1\% changes from
38.4\% to 39.6\% on the 69 cases with valid moving-point measurements. On selected \renderbench cases, full-image
ground-truth PSNR rises from 25.32 to 26.07\,dB (135 cases).

\begin{table}[!ht]
\centering\scriptsize\setlength{\tabcolsep}{2pt}
\begin{tabular}{@{}l r c c c@{}}
\toprule
Condition & Prec. & Ident. & BG & Visual \\
\midrule
No stationary, seed 111 & 5.63 & 6.53 & 8.46 & 7.61 \\
Stationary, seed 111 & \textbf{6.43} & \textbf{6.85} & \textbf{9.01} & \textbf{7.71} \\
No stationary, seed 222 & 6.15 & 6.88 & 8.50 & 7.76 \\
Stationary, seed 222 & \textbf{6.63} & \textbf{7.13} & \textbf{9.08} & \textbf{7.88} \\
\midrule
No stationary, two-seed mean & 5.89 & 6.70 & 8.48 & 7.68 \\
Stationary, two-seed mean & \textbf{6.53} & \textbf{6.99} & \textbf{9.04} & \textbf{7.79} \\
 
\bottomrule
\end{tabular}
\caption{\textbf{Failure repair at seeds 111 and 222.} Stationary points raise precision from 5.89 to 6.53 and background consistency from 8.48 to 9.04 (two-seed means). All conditions use the same selected cases, and both conditions with stationary points use the same positions. Prec., BG and Visual use 231 cases.
Prec., Ident. and BG as in Tab.~1 of the main paper. Visual: visual quality.}
\label{tab:stationary_five}
\end{table}

\begin{table*}[!ht]
\centering\small\setlength{\tabcolsep}{4pt}
\begin{tabular}{@{}l r cc cc c c@{}}
\toprule
& & \multicolumn{2}{c}{Seed 111} & \multicolumn{2}{c}{Seed 222} & Two-seed mean & \\
Edit & $N$ & Without & Stationary & Without & Stationary & $\Delta$ [95\% interval] & $p_{\rm Holm}$ \\
\midrule
Move & 15 & 6.40 & 6.87 & 7.73 & 7.67 & $+0.20$ [$-0.50$, $+0.83$] & $1.000$ \\
Rotate & 69 & 5.28 & 5.10 & 5.65 & 5.22 & $-0.30$ [$-0.59$, $-0.04$] & $0.114$ \\
Scale & 13 & 6.54 & 6.77 & 6.54 & 6.38 & $+0.04$ [$-0.35$, $+0.46$] & $1.000$ \\
Articulate & 75 & 5.88 & 7.02 & 6.36 & 7.21 & $+1.00$ [$+0.69$, $+1.32$] & $<0.001$ \\
Insert & 18 & 6.72 & 7.56 & 6.78 & 7.11 & $+0.58$ [$+0.19$, $+1.06$] & $0.046$ \\
Remove & 41 & 4.71 & 6.80 & 5.63 & 7.44 & $+1.95$ [$+1.11$, $+2.83$] & $<0.001$ \\
All selected & 231 & 5.63 & 6.43 & 6.15 & 6.63 & $+0.64$ [$+0.40$, $+0.88$] & \\
 
\bottomrule
\end{tabular}
\caption{\textbf{Repair precision depends on the edit.} Removal ($+1.95$), articulation ($+1.00$) and insertion ($+0.58$) gain significantly after Holm correction. Edit precision for all selected cases in each edit type.
Without: no stationary points. Differences average the two paired seeds within each case.
Confidence intervals are computed by resampling cases. Holm correction covers all six edit-type precision tests.}
\label{tab:stationary_seed_tasks}
\end{table*}

\para{Retries at new seeds.} We combine the existing seed-222 retries with
new retries at seed 333 on the same cases.
Mean edit precision rises on both benchmarks (\cref{tab:supp_stationary_heldout}).

\begin{table}[!htb]
\centering\footnotesize\setlength{\tabcolsep}{4pt}
\begin{tabular}{@{}l r c c c@{}}
\toprule
Benchmark & $N$ & Without & With stationary & $\Delta$ [95\% interval] \\
\midrule
All & 231 & 6.186 & 6.615 & +0.429 [0.197, 0.677] \\
Render & 135 & 6.511 & 6.730 & +0.219 [0.000, 0.437] \\
Real & 96 & 5.729 & 6.453 & +0.724 [0.271, 1.208] \\
 
\bottomrule
\end{tabular}
\caption{\textbf{Stationary-point repair at seeds 222 and 333.} Edit precision on the same
231 failed cases selected at seed 111. Intervals resample the paired within-case seed means.}
\label{tab:supp_stationary_heldout}
\end{table}

\begin{figure*}[!htbp]
\centering
\includegraphics[width=\linewidth,height=0.9\textheight,keepaspectratio]{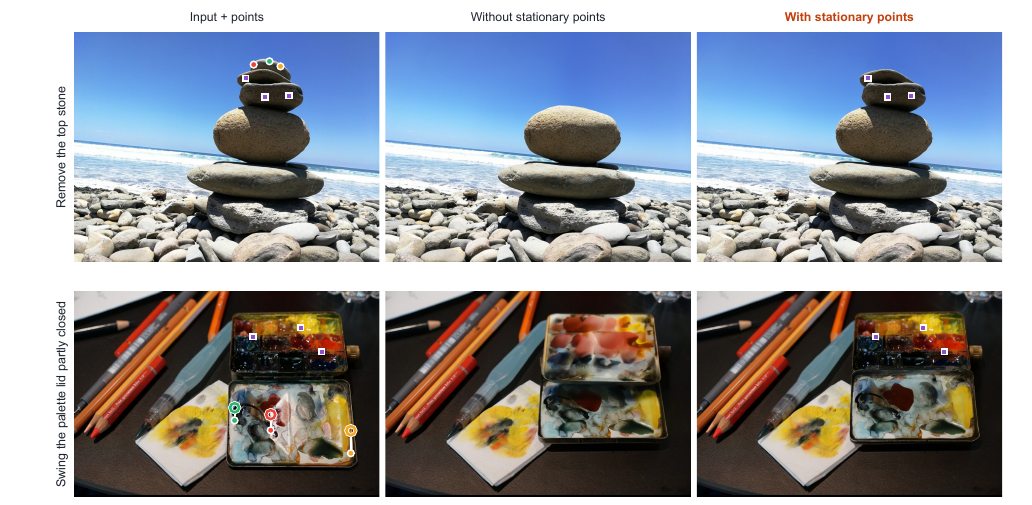}
\caption{\textbf{Agent-placed stationary points preserve regions that the first output changed unintentionally.} \realbench cases with the same model
and seed with and without the stationary points (purple squares) that the agent placed on the region the first output
altered. Dots are source points and rings their targets.}
\label{fig:supp_stationary_agent}
\end{figure*}

\para{Stationary points placed by an agent.} An agent can also place stationary points after reading a failed output.
We take the seed-111 outputs of our FLUX.3 model and select cases in which content that should stay unchanged was
altered: a support or the body of the object erased, a neighboring object moved or removed, or the whole object dragged
along with the part that should move. Claude Opus compares each input with its output, locates the altered
region and places one to three stationary points on it. The model, seed, original point pairs, text and mask stay fixed. The retry adds only the
stationary points, and the output without them is generated again with the same seed for comparison.
On \realbench, edit precision of the treated cases rises from 5.75 to 8.92 (9 better, 3 unchanged) and background
PSNR from 19.9 to 31.2\,dB (\cref{tab:stationary_agent,fig:supp_stationary_agent}).

\begin{table}[!htb]
\centering\footnotesize\setlength{\tabcolsep}{4pt}
\begin{tabular}{@{}l l r c c c@{}}
\toprule
Benchmark & Metric & Cases & Without & With & Better / same / worse \\
\midrule
\realbench & Prec.\ $\uparrow$ & 12 & 5.75 & \textbf{8.92} & 9 / 3 / 0 \\
 & BG PSNR $\uparrow$ & 12 & 19.91 & \textbf{31.22} & 12 / 0 / 0 \\
\renderbench & Prec.\ $\uparrow$ & 5 & 8.00 & \textbf{9.00} & 3 / 2 / 0 \\
 & BG PSNR $\uparrow$ & 5 & 36.99 & \textbf{41.57} & 5 / 0 / 0 \\
\bottomrule
\end{tabular}
\caption{\textbf{Stationary points placed by an agent repair failed outputs.} On the 12 treated \realbench cases, precision rises from 5.75 to 8.92 and background PSNR from 19.91 to 31.22\,dB. \method (FLUX.3) on every treated case of our two benchmarks,
with and without the added stationary points, at the same seed. Prec.: edit precision (0--10). BG PSNR in dB.}
\label{tab:stationary_agent}
\end{table}

\subsection{Perturbed and Conflicting Inputs}
\label{sec:supp_stress}

\begin{figure}[!t]
\centering
\includegraphics[height=0.42\textheight,keepaspectratio]{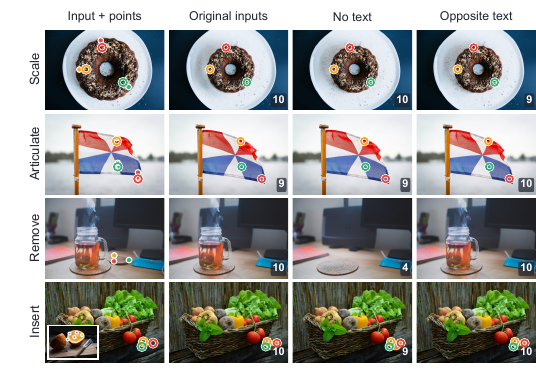}
\caption{\textbf{Outputs without text and with a conflicting instruction.} The conflicting instruction asks to keep the scene unchanged.
One \realbench case for each of four tasks. Three of the five point pairs (source points for removal) are drawn.
The input column shows the original point pairs (source points for removal). Rings on each output mark the targets of edits that have them. The number in each output is its edit precision.}
\label{fig:supp_stress_examples}
\end{figure}

We perturb the inputs of \method (FLUX.3) on 120 fixed cases: ten per task on each benchmark, the first ten in benchmark
order, with five point pairs (five source points for removal). Each condition changes one input or the classifier-free guidance on the text and keeps the other settings of Tab.~1 of the main paper.
Unless stated otherwise, every output is scored against the original request and the annotated point pairs, or source points for removal
(\cref{tab:supp_stress,fig:supp_stress_examples}).

\begin{table*}[!htb]
\centering\footnotesize\setlength{\tabcolsep}{4pt}
\begin{tabular}{@{}l cccc cc@{}}
\toprule
Condition & Prec. & Ident. & BG & Visual & PCK@1\% & BG PSNR \\
\midrule
Original inputs & 8.68 & 8.73 & 9.53 & 8.93 & 55.7 & 35.6 \\
\midrule
\multicolumn{7}{@{}l}{\emph{Mask}} \\
\quad dilated & 8.65 & 8.73 & 9.46 & 8.94 & 58.7 & 35.6 \\
\quad eroded & 8.64 & 8.74 & 9.50 & 8.99 & 58.7 & 35.6 \\
\quad bounding box & 8.62 & 8.65 & 9.49 & 8.91 & 58.7 & 35.6 \\
\multicolumn{7}{@{}l}{\emph{Text}} \\
\quad none & 8.09 & 8.33 & 9.23 & 8.76 & 57.0 & 35.2 \\
\quad opposite (``keep the scene unchanged'') & 8.02 & 8.54 & 9.53 & 8.88 & 56.0 & 36.0 \\
\quad text guidance, scale 3 & 8.72 & 8.76 & 9.56 & 9.00 & 55.7 & 35.5 \\
\multicolumn{7}{@{}l}{\emph{Stationary points}} \\
\quad two on the background & 8.71 & 8.70 & 9.53 & 9.00 & 57.0 & 35.9 \\
\bottomrule
\end{tabular}
\caption{\textbf{Perturbed and conflicting inputs.} From 8.68 with the original inputs, precision changes by at most 0.06 under the three mask changes and is 8.02 with the opposite instruction. \method (FLUX.3) on 120 fixed cases (60 per benchmark). Each row changes one
input or the guidance scale. Judge scores (0--10) against the original request. PCK@1\% over the 100 cases with moving points.}
\label{tab:supp_stress}
\end{table*}

\para{Mask.} Dilating or eroding the mask, or replacing it with its box, changes precision by at most 0.06.

\para{Text.} Without text, precision is 8.09. When the text asks to leave the scene unchanged, the model still
carries out the requested edit in 97 of the 120 cases (task execution and spatial alignment of at least 8,
or task execution alone for removal), against 107 with the original text. By task, this holds for 20 of 20 insertions, 19
moves, 18 scalings, 15 rotations, 14 removals and 11 articulation edits. Classifier-free guidance on the text with scale 3 (our default uses no classifier-free guidance) changes precision by
$+0.04$.

\para{Stationary points.} Two stationary points on the background change precision by $+0.03$.

\subsection{More Point Pairs and Several Objects}
\label{sec:supp_capacity}

Each training example edits one object with at most 12 point pairs. We ask \method (FLUX.3) to move one to four
packages at once in a rendered shelf scene ($1024\times1024$), with 12, 16 or 20 input point pairs in total
(\cref{tab:supp_capacity}). Each package moves by 16 to 24 pixels.
For each number of packages, the judge sees the same 20-point-pair guide for all three outputs, and RoMa tracks the same 20
points. At both 16 and 20 point pairs, precision is 8 or 9 for every number of packages.

\begin{table*}[!htb]
\centering\footnotesize\setlength{\tabcolsep}{5pt}
\begin{tabular}{@{}l ccc ccc@{}}
\toprule
& \multicolumn{3}{c}{Precision} & \multicolumn{3}{c}{Points within 1\% (of 20)} \\
\cmidrule(lr){2-4}\cmidrule(l){5-7}
Packages moved & 12 point pairs & 16 point pairs & 20 point pairs & 12 point pairs & 16 point pairs & 20 point pairs \\
\midrule
One   & 8 & 8 & 8 & 19 & 19 & 20 \\
Two   & 9 & 8 & 9 & 19 & 20 & 20 \\
Three & 8 & 9 & 9 & 17 & 16 & 16 \\
Four  & 6 & 9 & 8 & 10 & 13 & 13 \\
\bottomrule
\end{tabular}
\caption{\textbf{Several objects and up to 20 point pairs.} With 16 or 20 point pairs, precision is 8 or 9 for one to four packages. Each row is one translation of the packages,
given with 12, 16 or 20 point pairs. Edit precision (0--10) and RoMa-tracked points within 1\% of the diagonal.}
\label{tab:supp_capacity}
\end{table*}

\enlargethispage{0.85\baselineskip}
\subsection{User Study}
\label{sec:supp_human_flux3}

\phantomsection\label{supp:landmark-localization}
\para{Landmark localization.} Eight participants locate one predefined landmark in the outputs of \method (FLUX.3)
and FLUX.3~[klein] base on 32 \renderbench cases, 16 rotations and 16 articulation edits, using the predictions of
Tab.~1 of the main paper. The landmarks were chosen from the source and ground-truth target images before any output
was shown. Outputs are shown in random order without method names. For each output, participants click the corresponding
location or report that the point cannot be located. Counting an unlocatable landmark as a miss, the hit rate within
1\% of the image diagonal is 47.3\% (121 of 256) for \method and 3.1\% (8 of 256) for FLUX.3~[klein] base.
The paired difference is 44.1 percentage points (95\% interval $[30.9, 57.4]$), with participants and cases
resampled independently and cases stratified by task. Participants clicked on both outputs in 181 observations,
on \method alone in 20, on the base alone in 19, and on neither in 36. On observations with two clicks,
the hit rate is 60.2\% for \method and 4.4\% for the base (difference 55.8 points, 95\% interval $[36.7, 74.0]$).
Mean distance to the target is 2.13\% and 8.11\% of the diagonal, respectively (\cref{tab:supp_landmark}).

\begin{table}[!htb]
\centering\footnotesize\setlength{\tabcolsep}{5pt}
\begin{tabular}{@{}l r cc cc@{}}
\toprule
& & \multicolumn{2}{c}{Clicks within 1\% (\%)$\uparrow$} & \multicolumn{2}{c}{Mean distance (\%)$\downarrow$} \\
\cmidrule(lr){3-4}\cmidrule(l){5-6}
Task & Judgments & FLUX.3~[klein] base & \method (FLUX.3) & FLUX.3~[klein] base & \method (FLUX.3) \\
\midrule
Rotation & 81 & 9.9 & \textbf{40.7} & 6.37 & \textbf{3.82} \\
Articulation & 100 & 0.0 & \textbf{76.0} & 9.52 & \textbf{0.77} \\
All & 181 & 4.4 & \textbf{60.2} & 8.11 & \textbf{2.13} \\
\bottomrule
\end{tabular}
\caption{\textbf{Landmark localization on observations with a click in both outputs.} Human clicks on one predefined
landmark per case in the outputs of Tab.~1 of the main paper, 8 participants and 32 \renderbench cases. Judgments: participant--case
observations with a click in both outputs (181 of 256). Distances are percentages of the image diagonal to the ground-truth target.}
\label{tab:supp_landmark}
\end{table}

The study in Sec.~5.5 of the main paper uses our FLUX.2 model. The preference study here uses our FLUX.3 model on the same 100
\realbench cases (16 or 17 per task) and the same three comparators: FLUX.3~[klein] base, GPT-Image-2.5 and Nano
Banana~2. Eight participants rate every case. Each question shows the input with its points (and the reference image
for an insertion) and four anonymized outputs. Every method appears 25 times in each position. For each output, a
participant marks best, comparable or worst in editing accuracy and in consistency. All participants rate the same fixed output
from each method for each case. A win means that the same participant gave \method a better label than the
comparator on the same case, for 800 judgments per comparison.

\begin{figure}[!ht]
\centering
\includegraphics[width=\linewidth]{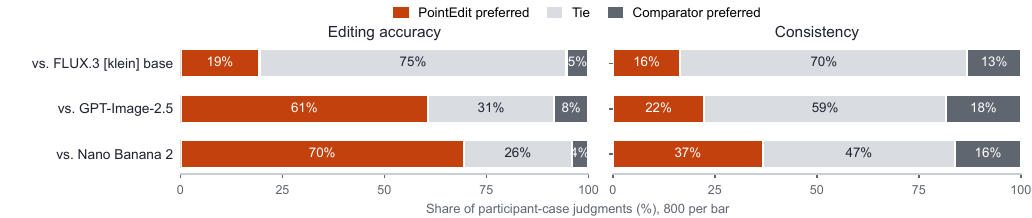}
\caption{\textbf{Participant preferences for the outputs shown in the study.} Share of judgments in which the same participant on the
same case labels \method better than the comparator, equal, or worse, for editing accuracy (left) and consistency (right). 8 participants, 100 \realbench cases.
Comparator outputs are those of Tab.~1 of the main paper.}
\label{fig:supp_human_flux3}
\end{figure}

For the outputs shown in the preference study, \method has positive net wins in editing accuracy against all three
comparators (\cref{fig:supp_human_flux3}). Net wins
(wins minus losses, as a fraction of all judgments) are $+0.65$ against Nano Banana~2, $+0.52$ against GPT-Image-2.5 and $+0.14$
against FLUX.3~[klein] base, with 95\% intervals of $[+0.54, +0.76]$, $[+0.38, +0.66]$ and $[+0.06, +0.23]$
(10,000 bootstrap samples over participants and cases). Against FLUX.3~[klein] base, rotation ($+0.46$) and articulation
($+0.32$) account for most of the gain (\cref{tab:supp_human_flux3}). Consistency favors \method against Nano Banana~2 ($+0.21$).
Two attention checks are included in the
questions: an unedited copy of the input, shown as an output in four questions, is marked worst in editing accuracy in all
32 responses, and on four repeated questions with reordered outputs, 109 of 128 editing-accuracy labels and 105 of 128
consistency labels are unchanged. Attention checks are excluded from the preference totals.

\begin{table*}[!ht]
\centering\footnotesize\setlength{\tabcolsep}{4.5pt}
\begin{tabular}{@{}ll ccccccc@{}}
\toprule
& Against & Move & Rotate & Scale & Articulate & Insert & Remove & All \\
\midrule
\multirow{3}{*}{Editing accuracy} & FLUX.3~[klein] base & $+0.00$ & $+0.46$ & $+0.06$ & $+0.32$ & $-0.01$ & $+0.00$ & $+0.14$ \\
& GPT-Image-2.5 & $+0.78$ & $+0.72$ & $+0.65$ & $+0.29$ & $+0.88$ & $-0.16$ & $+0.52$ \\
& Nano Banana~2 & $+0.84$ & $+0.65$ & $+0.81$ & $+0.82$ & $+0.88$ & $-0.07$ & $+0.65$ \\
\midrule
\multirow{3}{*}{Consistency} & FLUX.3~[klein] base & $-0.07$ & $+0.15$ & $+0.07$ & $+0.29$ & $-0.24$ & $-0.01$ & $+0.03$ \\
& GPT-Image-2.5 & $+0.23$ & $+0.00$ & $+0.13$ & $+0.08$ & $-0.22$ & $+0.03$ & $+0.04$ \\
& Nano Banana~2 & $+0.32$ & $+0.09$ & $+0.27$ & $+0.74$ & $-0.25$ & $+0.08$ & $+0.21$ \\
\bottomrule
\end{tabular}
\caption{\textbf{Net wins of \method per task} (wins minus losses as a fraction of all judgments, positive favors \method). Over all tasks, \method has positive net wins in editing accuracy against FLUX.3~[klein] base ($+0.14$), GPT-Image-2.5 ($+0.52$) and Nano Banana~2 ($+0.65$).
128 judgments per comparison for move and scale, 136 for the other tasks, 800 in total. Outputs as in \cref{fig:supp_human_flux3}.}
\label{tab:supp_human_flux3}
\end{table*}

\para{User study ethics.} Each study (Sec.~5.5 of the main paper and the two studies in this section) involved eight unpaid volunteers who
were not authors of this paper. We told participants that they would rate or annotate edited images for a research paper, and they
agreed to take part. We collected their responses anonymously. None of the three studies was reviewed by an institutional review board
or equivalent body. We did not seek formal review because participants only rated or annotated edited images, the questionnaires did not
collect identifying information, and we considered the risk to participants minimal.

\subsection{Second Judge}
\label{sec:supp_qwen}

We also score the outputs with a second judge, Qwen3.8-27B, using the same rubric, images
and points. The rescored set covers 27,863 outputs from 33 configurations of the compared editors and our models on both benchmarks.
\Cref{tab:judge_corr} gives the Pearson correlation between the two judges on all six metrics, over the outputs with a valid judgment from both (26,494 for the scores defined on every task). Computed over individual outputs, it is 0.72 to 0.78 for every score.

\begin{table}[!htb]
\centering\footnotesize\setlength{\tabcolsep}{3pt}
\begin{adjustbox}{max width=\linewidth}
\begin{tabular}{@{}l r c@{}}
\toprule
Metric & Outputs & Both benchmarks [95\% CI] \\
\midrule
Task execution & 26,494 & 0.78 [0.77, 0.80] \\
Spatial alignment & 21,504 & 0.72 [0.70, 0.73] \\
Edit precision & 26,494 & 0.76 [0.75, 0.78] \\
Object consistency & 21,576 & 0.77 [0.75, 0.78] \\
Background consistency & 26,494 & 0.74 [0.71, 0.76] \\
Visual quality & 26,494 & 0.74 [0.73, 0.76] \\
 
\bottomrule
\end{tabular}
\end{adjustbox}
\caption{\textbf{Pearson correlation between GPT-6.1-sol and Qwen3.8-27B.} Pooled over both benchmarks, the two judges correlate at 0.72 to 0.78 on every score. One observation is one output. Matched valid judgments only. Confidence intervals are computed by resampling cases.}
\label{tab:judge_corr}
\end{table}

\FloatBarrier
\subsection{Nano Banana 3 and PointEdit Across Four Judges}
\label{sec:supp_four_judges}

All four judges rank \method (FLUX.3) first in mean edit precision among the six editors in \cref{tab:four_judges}.
Gemini 3.8 Flash and Qwen3.8-27B rank Nano Banana~3 second, with gaps of 0.25 and 0.14 points, respectively.

We use the same outputs as in Tab.~1 of the main paper.
Each judge scores one anonymous output at a time using the same rubric and the original evaluation points.
We use the 878 requests for which all six editors returned an image (437 rendered scenes and 441 photographs).
GPT-Image-2.5 declined one rotation request on \realbench.

\begin{table}[!htb]
\centering\footnotesize
\setlength{\tabcolsep}{4pt}
\begin{tabular*}{\linewidth}{@{}l@{\extracolsep{\fill}}cccc@{}}
\toprule
Editor & GPT-6.1-sol & Gemini 4 Neon & Gemini 3.8 Flash & Qwen3.8-27B \\
\midrule
Nano Banana 2 & 5.03 & 4.77 & 5.29 & 6.86 \\
GPT-Image-2.5 & 5.88 & 5.25 & 5.87 & 7.60 \\
Nano Banana 3 & 6.58 & 5.65 & 6.14 & 7.83 \\
FLUX.3 [klein] 5.6B (base) & 7.34 & 5.86 & 6.01 & 7.74 \\
\method (FLUX.2) & 8.12 & 6.26 & 6.13 & 7.73 \\
\method (FLUX.3) & \textbf{8.54} & \textbf{6.54} & \textbf{6.40} & \textbf{7.97} \\
\midrule
Difference vs. Nano Banana 3 & $+1.96$ & $+0.90$ & $+0.25$ & $+0.14$ \\
95\% confidence interval & $[1.80, 2.13]$ & $[0.80, 0.99]$ & $[0.16, 0.34]$ & $[0.03, 0.25]$ \\
\bottomrule
\end{tabular*}
\caption{\textbf{Edit precision across four judges.} All four score the same 5,268 outputs (0 to 10). Differences use unrounded scores for \method (FLUX.3) versus Nano Banana~3, with 10,000 paired bootstrap draws stratified by benchmark and task.}
\label{tab:four_judges}
\end{table}

\para{Which edits account for the difference?}
All four judges score \method (FLUX.3) higher on average than Nano Banana~3 for moves, rotations, scaling and insertions.
All four favor Nano Banana~3 for removal. On articulation, GPT-6.1-sol and Gemini 4 Neon favor \method, while Flash and Qwen favor Nano Banana~3.
On the 150 insertions, the mean gains under Sol and Neon are 3.47 and 1.64 points, respectively.

\para{Agreement on individual edits.}
Across the 15 editor pairs per request, Sol and Neon both express a strict preference in 7,705 of 13,170 comparisons and favor the same editor in 7,447 of these (96.7\%).

\FloatBarrier %
\section{Training Data and Implementation}
\label{sec:supp_data}

\begin{figure}[!ht]
\centering
\includegraphics[width=\linewidth]{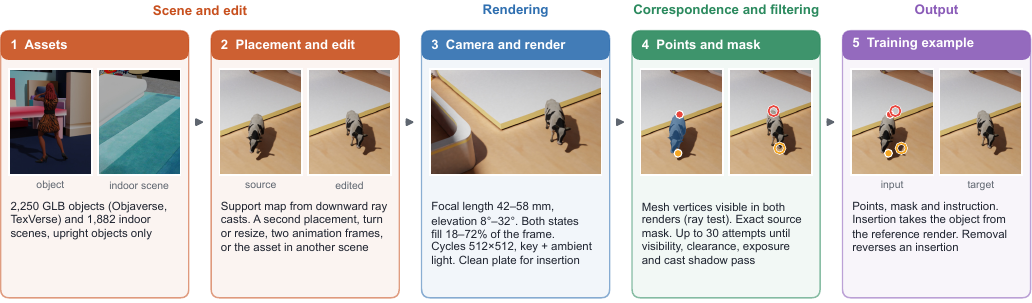}%
\caption{\textbf{Training-data generation.} Blender renders the input and target of every example, and a reference image for
insertion. Mesh vertices give exact correspondences for point pairs, and insertion and removal reuse the clean plate (the scene re-rendered without the object).}
\label{fig:supp_data_pipeline}
\end{figure}

\Cref{fig:supp_data_pipeline} summarizes how each training example is generated. The paragraphs below give the details.

\begin{figure*}[t]
\centering
\includegraphics[width=\linewidth]{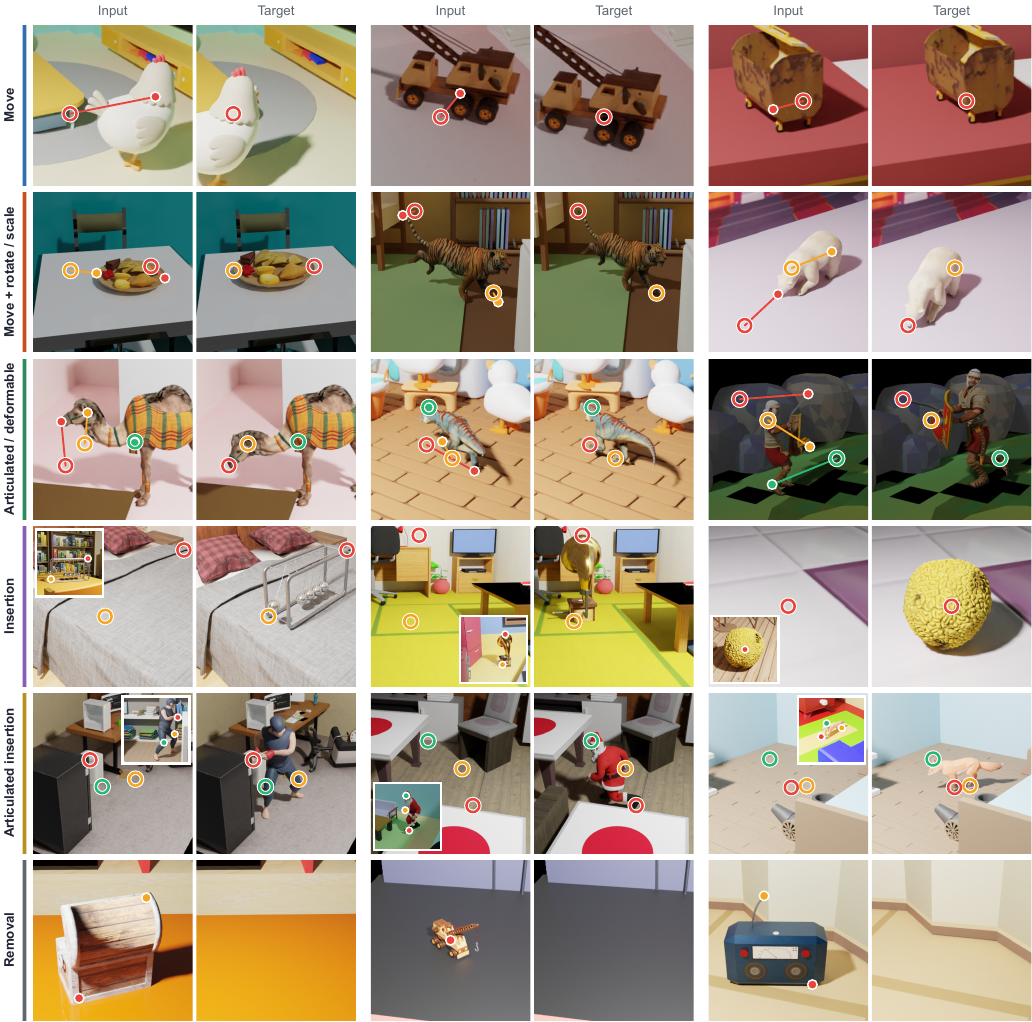}
\caption{\textbf{Training examples with exact point correspondences.} Three examples per group, each cropped around the edited object, with at most three point pairs drawn. For a point pair, the dot and the ring are the
projections of one visible mesh vertex before and after the edit. Insertions take the object from a separately rendered
reference image (inset, with the source points). A removal reverses an insertion, so its source points have no
targets.}
\label{fig:supp_training_examples}
\end{figure*}

\begin{figure*}[t]
\centering
\includegraphics[width=\linewidth]{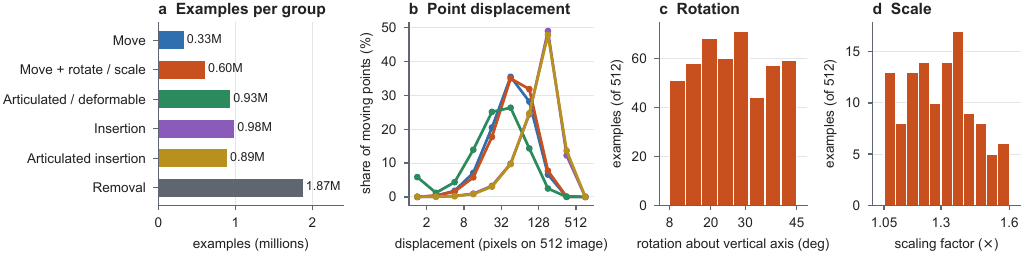}
\caption{\textbf{Training-data statistics.} (a) Examples per sampling group. Its colors are used in every panel. (b) Distance
between the source and target of every moving point displaced by at least one pixel in the full set, on the $512\times512$ render. (c, d) Rotation about the vertical
axis and scaling factor of the examples that rotate or scale, among 512 evenly spaced examples of the move + rotate / scale group.}
\label{fig:supp_training_stats}
\end{figure*}

\begin{table*}[t]
\centering\footnotesize
\setlength{\tabcolsep}{5pt}\renewcommand{\arraystretch}{1.15}
\begin{tabular}{@{}l r c p{0.43\linewidth} r@{}}
\toprule
Group & Examples & Point pairs & What changes between the two renders & Weight \\
\midrule
\famsw{famMove}Move                        & 329,349   & 1                  & second support placement, same scene, camera and light & 9.41\% \\
\famsw{famRot}Move + rotate / scale        & 603,933   & $\geq$2            & second placement with a rotation of $8^\circ$--$45^\circ$, scaling by 1.05--1.6$\times$, or both & 17.26\% \\
\famsw{famArt}Articulated / deformable     & 931,205   & up to 12 (5.54)    & two animation frames of a rigged or animated asset in one scene & 16.00\% \\
\famsw{famIns}Insertion                    & 983,620   & 1--4               & same asset in two scenes with independent camera, scale and light, input re-rendered without the asset & 21.33\% \\
\famsw{famArtIns}Articulated insertion     & 890,029   & up to 12 (5.88)    & insertion with a different animation frame in the reference and target images & 16.00\% \\
\famsw{famRem}Removal                      & 1,873,649 & source only        & an insertion reversed, fixed instruction & 20.00\% \\
\midrule
Total                                      & 5,611,785 &                    &  & 100\% \\
\bottomrule
\end{tabular}
\caption{\textbf{Training sampling groups.} Point pairs: number per example (mean in parentheses). Weight: probability of
drawing the group during training. Examples are drawn uniformly within a group. Colors match
\cref{fig:supp_training_examples,fig:supp_training_stats}.}
\label{tab:supp_data}
\end{table*}

\para{Renderer, assets and scenes.} Every training example is rendered in Blender~3.5.1~\cite{blender} with Cycles path
tracing at $512\times512$ (16 samples with adaptive sampling and denoising) by scripts that place binary glTF (GLB) object assets into
pre-built indoor scenes. The asset collection contains 2,250 GLB objects (1,042 animated, 852 of them
rigged, and 1,208 static) and 1,882 indoor scenes.
The objects and scenes come from the open asset collections Objaverse~1.0~\cite{deitke2023objaverse} and
TexVerse~\cite{zhang2025texverse}. \renderbench is rendered with a different engine and its own Unreal Engine assets.

\para{Placement.} Each scene carries a cached, layered support map built from downward ray casts that keep
near-horizontal static surfaces. An object's height is drawn log-uniformly relative to the scene height, and the object
stands upright, turned only about the vertical axis, on the floor or on an elevated surface.

\para{Camera, lighting and acceptance.} The focal length is drawn from 42 to 58\,mm and the camera elevation from
$8^\circ$ to $32^\circ$, and the camera is framed so that both object states occupy 18\% to 72\% of the image. Checks
on visibility, clearance and exposure reject degenerate views. The scene lights are removed and replaced by a white
ambient term and one shadow-casting key light (sun, point or area). Every accepted example must show a measurable cast
shadow and stay within exposure limits, and the generator makes up to 30 seeded attempts per example.

\para{Sampling groups.} Training draws from six sampling groups. They follow the edit categories of the main paper, except that rotation and
scaling form one group and insertions of articulated assets form their own group. \Cref{tab:supp_data} lists the groups,
\cref{fig:supp_training_examples} shows three examples of each and
\cref{fig:supp_training_stats} gives their statistics. A move places the object at a second support location in the
same scene, under the same camera and light. A move with rotation or scaling adds to the second placement a rotation in either direction of
$8^\circ$ to $45^\circ$ about the vertical axis, scaling by 1.05--1.6$\times$, or both (in 512 evenly spaced
examples, 77\% rotate only, 9\% scale only and 14\% do both). The
rotation and scaling always come with a move, and no pitch or roll is applied.
An insertion renders the same asset in
two scenes with independent camera, scale and light: the reference image is a full render, and the input image is
a clean plate re-rendered with the asset hidden, so shadows and reflections are recomputed. 
An articulated or deformable edit shows two animation frames of a rigged or animated asset in the same scene with a
large non-translational motion, with one point pair per moving part plus one reference point pair on the body, up to 12 point pairs. Exact
zero-motion (stationary) point pairs occur in 36,775 of these examples. An articulated
insertion combines an insertion with a change of animation frame between the reference and target images. A removal reverses an
insertion: the render with the object is the input, the clean plate is the target, and the inserted points become source points
without targets. Because the clean plate is a re-render, cast shadows and reflections disappear with the object.

\para{Points and masks.} Each point pair consists of the two projections of one mesh vertex, before and after the edit, with the render camera.
A ray-visibility test checks that the vertex is visible in both views. The images carry no markers. Source masks, when provided during training, are rendered in Blender. At test time a source mask can come from a segmentation model such as SAM~3.

\para{Instructions.} Every example has a natural-language instruction. For the rigid categories, instructions combine
operations generated from the edit metadata (task, ordered sub-operations, and the direction of rotation and scaling from
the point geometry) with entity names annotated automatically by a vision-language model. The articulated categories carry free-form descriptions, and removal uses the fixed sentence
``Remove the indicated object and reconstruct the revealed scene consistently.'' For the FLUX.2 model, the text
and the mask are each dropped for 50\% of the samples during training, independently, while the points are always
given.

\para{Group sampling.} Training draws a group with the weights of \cref{tab:supp_data} and then an example uniformly within it.
The 45K steps with a batch of 128 draw 5.76M samples, with replacement, from the 5,611,785 examples.

\begin{figure*}[t]
\centering
\includegraphics[width=\linewidth]{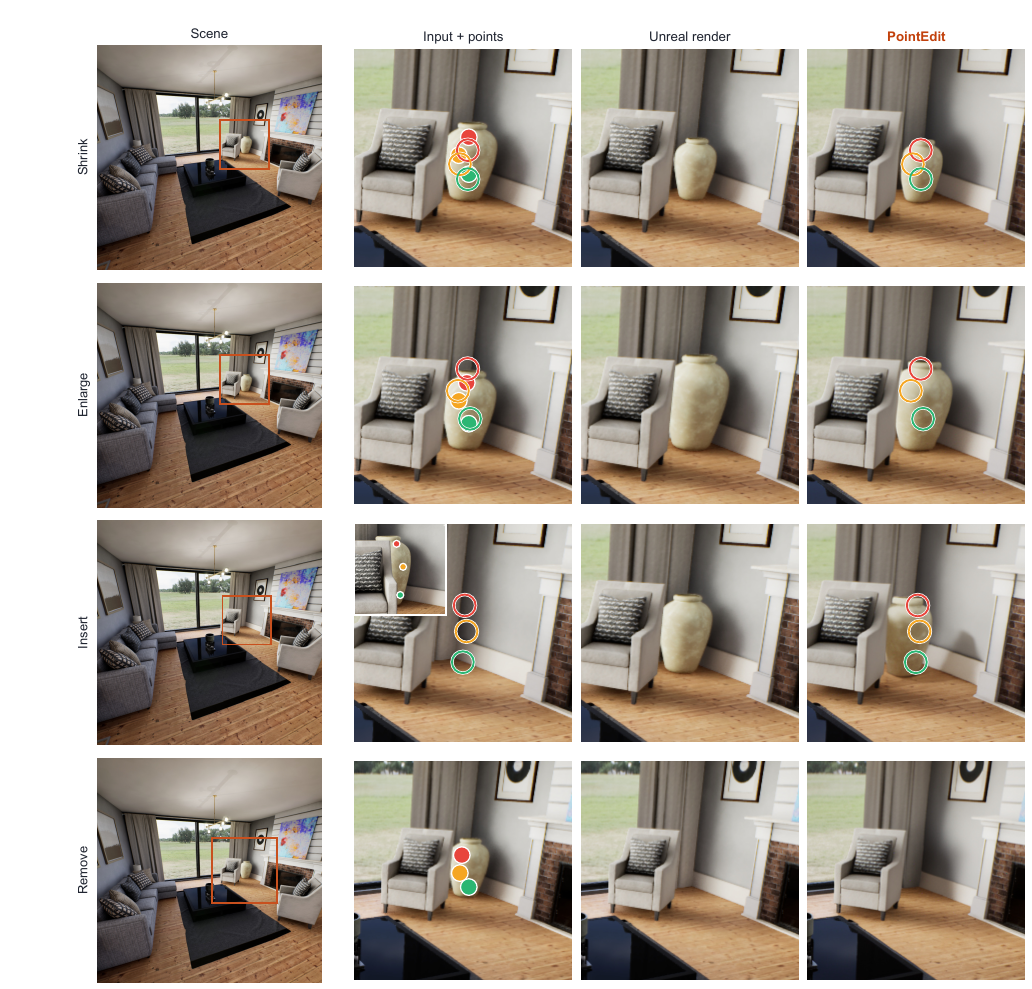}
\caption{\textbf{Point edits in a SPEAR scene follow the engine render.} Each row: the scene with the zoomed region,
the input with source points (filled) and target points (rings), the same edit rendered by Unreal Engine, and our
output. For insertion, the inset is the reference image with its source points. For removal, only source
points are given.}
\label{fig:supp_spear_scenes}
\end{figure*}

\para{Edits in a SPEAR scene.} \Cref{fig:supp_spear_scenes} applies our FLUX.3 model to the
living room of the SPEAR Unreal Engine environment~\cite{roberts2026spear}, where the engine also renders the requested edit. The vase is
shrunk, enlarged and inserted from a reference image as the point pairs specify, and removed at its source points.

\subsection{Training and Inference Settings}
\label{sec:supp_impl}

\para{Optimization.} We fine-tune with AdamW ($\beta_1{=}\beta_2{=}0.95$), 188 warm-up steps and
gradient clipping at 1.0. The transformer uses a learning rate of $10^{-5}$ and weight decay 0.01. The mask branch of the FLUX.2 model uses
$10^{-4}$ and no weight decay. We evaluate the exponential moving average of the weights with decay 0.9999.
The global batch is 128.
Edit precision increases through 25K updates and changes little thereafter on both benchmarks
(\cref{tab:supp_curve_all5}). Each checkpoint uses the same annotated point pairs as Tab.~1 of the main paper.

\begin{table}[!htb]
\centering\footnotesize\setlength{\tabcolsep}{5pt}
\begin{tabular}{@{}l cc cc@{}}
\toprule
& \multicolumn{2}{c}{\renderbench} & \multicolumn{2}{c}{\realbench} \\
\cmidrule(lr){2-3}\cmidrule(l){4-5}
Updates & Prec.$\uparrow$ & PCK@1\%$\uparrow$ & Prec.$\uparrow$ & PCK@1\%$\uparrow$ \\
\midrule
5K & 3.787 & 4.15 & 3.699 & 4.64 \\
10K & 7.334 & 34.69 & 6.968 & 46.88 \\
15K & 8.043 & 43.74 & 7.661 & 57.48 \\
20K & 8.126 & 45.28 & 7.894 & 59.85 \\
25K & 8.203 & 45.38 & 8.098 & 60.51 \\
30K & 8.166 & 45.28 & 8.098 & 61.65 \\
35K & 8.197 & 44.82 & 8.148 & 60.70 \\
40K & 8.166 & 43.32 & 8.115 & 59.47 \\
45K & 8.137 & 43.46 & 8.096 & 60.98 \\
 
\bottomrule
\end{tabular}
\caption{\textbf{Training progress of \method (FLUX.2).} EMA checkpoints use the same cases, points, text, masks and sampling settings.
The 45K row uses the predictions of Tab.~1 of the main paper. PCK is in percent.}
\label{tab:supp_curve_all5}
\end{table}

\para{Sampling.} The FLUX.2 model samples 28 Euler steps with timestep shift 2 and no classifier-free guidance at the
native resolution of the input. A 28-step edit of a $1024\times768$ image takes 5.2\,s on one H100
(\cref{sec:supp_steps} reports fewer steps).

\para{Seed sensitivity.} With the full FLUX.2 model and its inputs fixed, mean edit precision and PCK
on each benchmark vary little across the three inference seeds in \cref{tab:supp_seed_sweep}.

\begin{table}[!htb]
\centering\footnotesize\setlength{\tabcolsep}{5pt}
\begin{tabular}{@{}l cc cc@{}}
\toprule
& \multicolumn{2}{c}{\renderbench} & \multicolumn{2}{c}{\realbench} \\
\cmidrule(lr){2-3}\cmidrule(l){4-5}
Seed & Prec.$\uparrow$ & PCK@1\%$\uparrow$ & Prec.$\uparrow$ & PCK@1\%$\uparrow$ \\
\midrule
111 & 8.137 & 43.46 & 8.096 & 60.98 \\
222 & 8.128 & 43.51 & 8.172 & 60.70 \\
333 & 8.117 & 44.07 & 8.189 & 60.70 \\
 
\bottomrule
\end{tabular}
\caption{\textbf{Inference seeds for \method (FLUX.2).} The 45K EMA model runs the full benchmarks at each seed.
The seed-111 outputs form the FLUX.2 row of Tab.~1 of the main paper with points, text and mask. PCK is in percent.}
\label{tab:supp_seed_sweep}
\end{table}

\para{FLUX.3 model.} The FLUX.3
row of Tab.~1 uses the 45K-step EMA weights, 28 steps, timestep shift 6.93, no classifier-free guidance (scale 1)
and the same points, text and masks as our FLUX.2 main-table row (at most five point pairs).

\subsection{Architecture}
\label{sec:supp_mask}

\para{Point tokens.} Point coordinates are pixel coordinates in the image as it enters the autoencoder, measured from its
top-left corner. Training images are $512{\times}512$ (a $32{\times}32$ token grid) and inference runs at the input
resolution, so a resized image resizes its points with it. The source and target of point pair $k$ share $L{=}k{+}1$
with $k$ starting at zero. FLUX.2~[klein] assigns the image indices $T{=}0$, $10$ and $20$ to the output, $I$ and $R$, and the target points of insertion take $T{=}0$ like all other target points. Text tokens also use $L$,
for their sequence index, but at $T{=}H{=}W{=}0$ and with text content. Each entry of the
7,680-dimensional type embeddings (the dimension of the Qwen3
embedding that the input projection receives) is drawn once from $\mathcal{N}(0,1)$. Each embedding is normalized to unit RMS and frozen, one per point type.
 Let $\mathbf{e}_c$ be the instruction's text embedding, or the empty-prompt embedding when no text is given. $\mathrm{RMS}(\mathbf{e}_c)$ is one scalar, the root mean square over all $512{\times}7680$ entries
of the text embedding, padding tokens included. For FLUX.2, a point at pixel coordinates $(x_i,y_i)$ maps to $u_i=y_i/16-1/2$ and $v_i=x_i/16-1/2$. These coordinates remain continuous and equal the image token's row and column indices at its patch center. The content of point token $i$ is $\mathbf{t}_i=\mathrm{RMS}(\mathbf{e}_c)\,\mathbf{r}_{\rho_i}$, where $\mathbf{r}_{\rho_i}$ is the normalized type embedding of point $i$, whose type $\rho_i$ marks it as a source or a target point.

\begin{figure*}[!t]  %
\centering
\includegraphics[width=\linewidth,trim=0 99.17 0 99.17,clip]{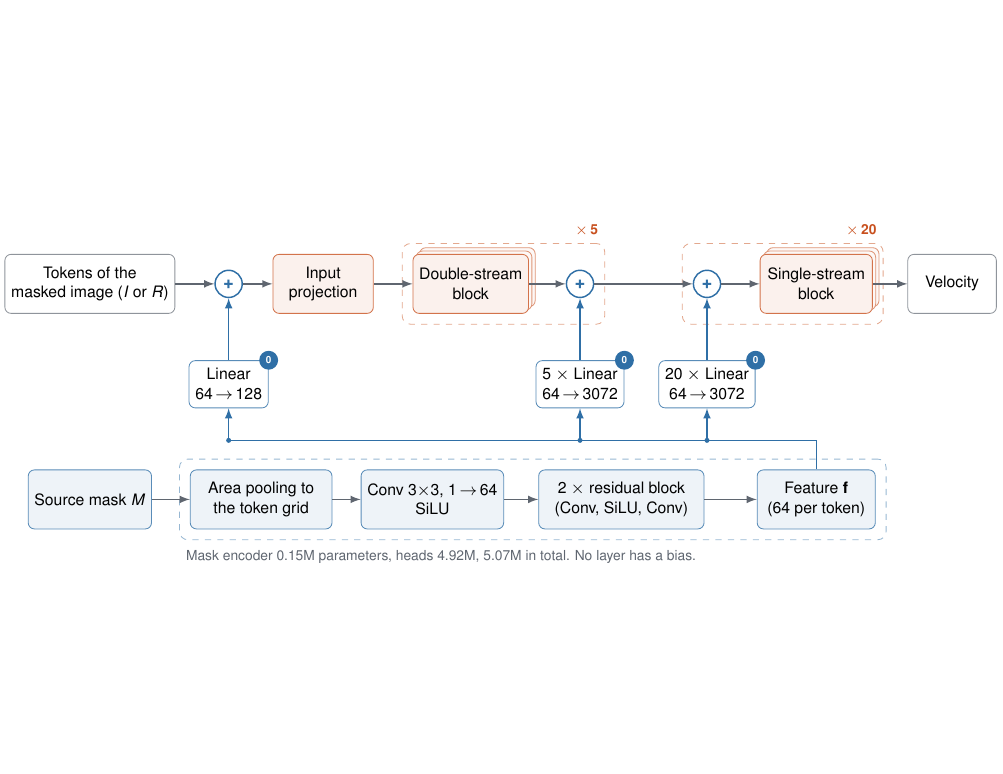}
\caption{\textbf{Mask branch of the FLUX.2 model.} The source mask is area-pooled to the token grid of the image that
contains the object, and its output is added only to the tokens of that image. A small convolutional encoder and 26 zero-initialized linear heads (marked 0) add a residual before the input projection, after each
double-stream block and before each single-stream block (5.07M parameters).}
\label{fig:supp_mask_branch}
\end{figure*}

\para{Mask branch.} The mask is area-pooled to the token grid of the image that contains the source object (\cref{fig:supp_mask_branch}).
A $3{\times}3$ convolution (1 to 64 channels, SiLU) is followed by two residual blocks of two $3{\times}3$
convolutions with 64 channels and a SiLU between them. No layer has a bias, so a zero mask gives a zero residual. The
resulting 64-dimensional feature of each token goes through 26 linear heads: one maps it to the 128 latent channels
and is added before the input projection of the image tokens, and 25 map it to the 3072-dimensional hidden width and
are added after each of the 5 double-stream blocks and before each of the 20 single-stream blocks. Only the tokens of
the masked image receive residuals. All heads are zero-initialized. The branch has 5.07M parameters.

\section{Benchmark Composition}
\label{sec:supp_benchcomp}

\begin{figure}[!htb]
\centering
\includegraphics[width=\linewidth]{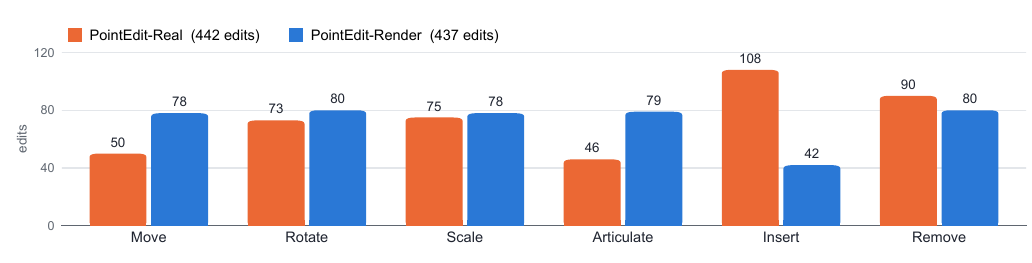}
\caption{\textbf{Edits per task.} \realbench (real photographs) and \renderbench (Unreal Engine renders).}
\label{fig:supp_donuts}
\end{figure}

\renderbench contains 78 moves, 80 rotations, 78 scalings, 80 removals, 42 insertions and 79 articulation edits (63 pose changes, 13
deformations and 3 part articulations), generated automatically in Unreal Engine~5.5 with the SPEAR codebase~\cite{roberts2026spear}, which re-renders the scene after each change. \realbench contains 50 moves, 73 rotations,
75 scalings, 108 insertions, 90 removals and 46 articulation edits (20 part articulations and 26 deformations) on CC0
photographs from free-license stock websites
(\cref{fig:supp_donuts}).

\para{\realbench construction.} Human annotators labeled the edited object's mask, the instruction, and the source and target points of each request (source points only for removal) on the source photographs. Of 2,653 candidate
requests, 804 passed two independent screens, assisted by Claude Opus, of masks, instructions, geometry, physical plausibility and
visibility. The final 442 were selected for task balance and diversity, and every selected case was checked manually. \realbench has no ground-truth target image.

\section{Evaluation Protocol}
\label{sec:supp_protocol}
\label{sec:supp_bench}

GPT-6.1-sol returns a valid judgment for every output of Tab.~1 of the main paper.

\para{Our inference.} Sampling follows \cref{sec:supp_impl}. The \method results of Tab.~1 use seed 111
and at most five point pairs per case. \Cref{tab:supp_seed_sweep} reports the additional seeds.

\para{Judge.} GPT-6.1-sol (medium reasoning effort) receives the clean input, the same input with the
fixed annotated request drawn on it, the instruction and the output, without the method name.
For insertion, it also receives the clean reference image for object consistency.
Using a fixed rubric, it returns up to six scores from 0 to 10, each when measurable, a
completion verdict (yes, partial, no or uncertain) and short evidence statements. For each case, the rubric and
drawn request are fixed across methods and point-count settings.
Scores follow fixed anchors: 0--2 for an absent, wrong or missing edit, 3--4 for a major miss, 5--6 for a substantial
partial edit, 7--8 for a mostly correct edit and 9--10 when all visible requirements are met. Edit precision may not exceed the smaller of task
execution and spatial alignment when both are defined, and a wrong, missing or disassembled object caps it at 3 except
for intended removals. Spatial alignment and object consistency are undefined for removals, and spatial alignment also when the correspondence
cannot be assessed. Background
consistency covers other objects, their details and their illumination. The judge is told that the drawn request
shows what was asked rather than what was achieved, that an unchanged image must not be rewarded for a nontrivial edit,
and that low similarity alone is no evidence of a successful removal.

\para{Tracking.} RoMa~v2~\cite{edstedt2025romav2} uses the fixed evaluation points. Its precise setting matches each
moving source point into the output on an aspect-preserving $512$ letterbox, and errors are reported in native pixels normalized by the image
diagonal. A point counts as moving when its requested displacement is at least 0.5\% of the diagonal (insertion points always count), and as tracked when its forward--backward cycle error is at most 1\% of the diagonal. PCK@1\%
counts it as correct when it is tracked and ends within 1\% of the diagonal of its target. Untracked points count as
failures. %
RoMa matches a crop around the source object against the full output image.
On the 123 \renderbench cases in which RoMa~v2 tracks every moving source point into the ground-truth target image to within 1\% of the image diagonal of its target,
PCK@1\% is 90.5\% for our FLUX.2 model, 92.7\% for our FLUX.3 model and 79.7\% for FLUX.3~[klein] base.
On the full benchmarks at other thresholds (\cref{tab:supp_pck_thresholds}), the FLUX.3 model stays ahead on \realbench at every threshold,
and the two models stay within 1.1 points of each other on \renderbench.

\begin{table*}[!htb]
\centering\footnotesize\setlength{\tabcolsep}{4pt}
\begin{tabular}{@{}l cccc cccc@{}}
\toprule
& \multicolumn{4}{c}{\renderbench} & \multicolumn{4}{c}{\realbench} \\
\cmidrule(lr){2-5}\cmidrule(l){6-9}
Threshold & 0.5\% & 1\% & 2\% & 5\% & 0.5\% & 1\% & 2\% & 5\% \\
\midrule
\method (FLUX.2) & 36.9 & \textbf{43.5} & \textbf{49.1} & 57.6 & 53.8 & 61.0 & 66.7 & 72.5 \\
\method (FLUX.3) & \textbf{37.7} & 43.4 & 48.1 & \textbf{58.2} & \textbf{57.9} & \textbf{64.1} & \textbf{69.0} & \textbf{74.3} \\
\bottomrule
\end{tabular}
\caption{\textbf{PCK at four thresholds} (mean over edits of the percentage of moving points whose tracked position is within the given fraction of the image diagonal from their target). Mean PCK@1\% is 43.4--43.5\% on \renderbench and 61.0--64.1\% on \realbench, against 57.6--58.2\% and 72.5--74.3\% at 5\%. Inputs and outputs of Tab.~1 of the main paper. The 1\% columns are its values.}
\label{tab:supp_pck_thresholds}
\end{table*}

\para{Preservation.} Background PSNR is computed on the pixels outside the dilated source mask and the requested target
region. On \renderbench, source--ground-truth differences additionally exclude changed pixels from the background region.
Ident.\ in all tables of the main paper and this supplement is the judge's object-consistency score.

\para{Ground-truth target images.} We also measure whole-image DreamSim against the ground-truth target images on all
\renderbench cases. The FLUX.2 and FLUX.3 versions of \method reach distances of 0.0397 and 0.0335,
compared with 0.0522 for GPT-Image-2.5 with the inputs of Tab.~1.

\FloatBarrier %
\section{Inputs of the Point-Encoding Variants}
\label{sec:supp_encodings}

\begin{figure*}[!htbp]
\centering
\includegraphics[width=\linewidth,height=0.76\textheight,keepaspectratio]{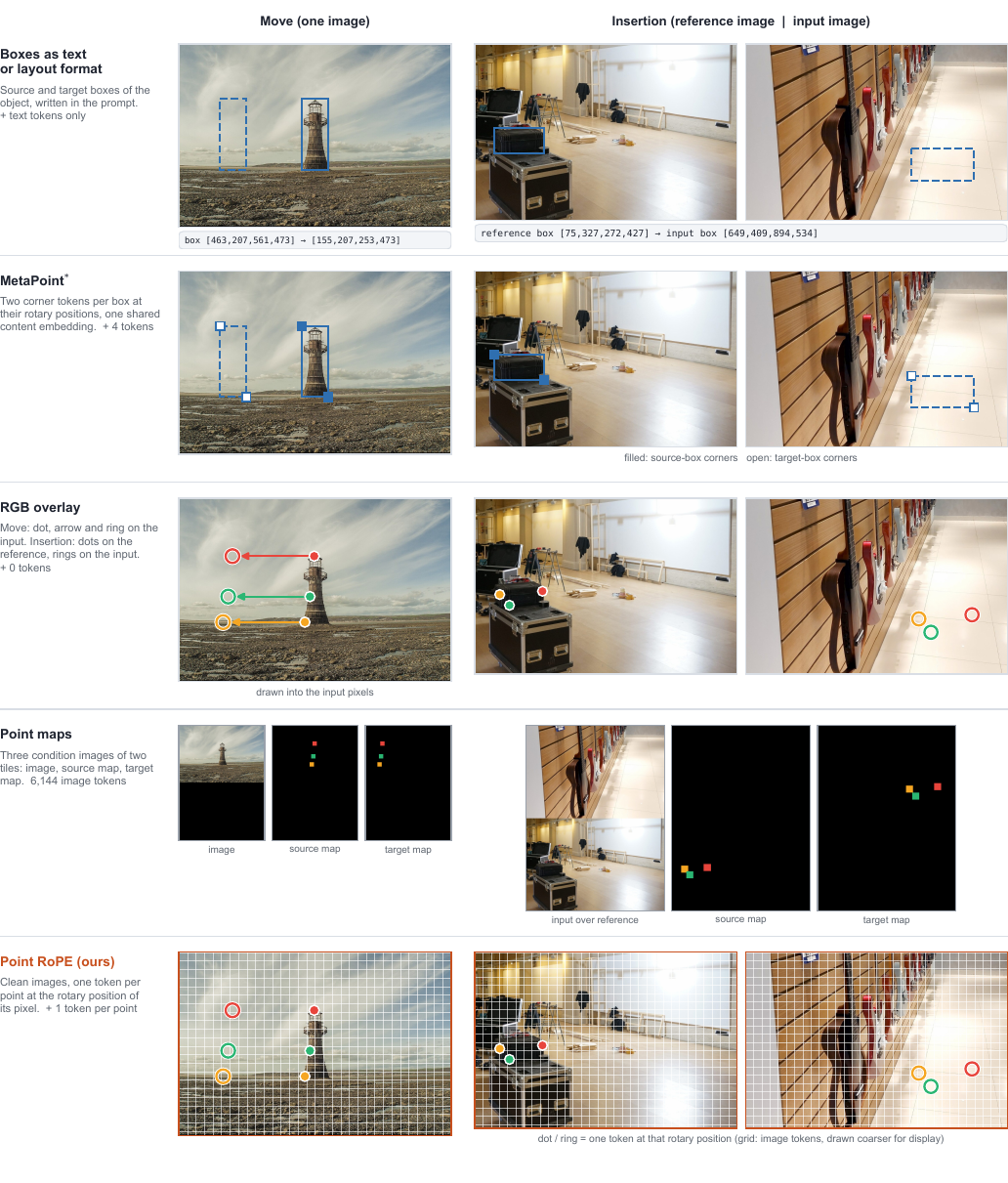}
\caption{\textbf{What each point encoding of Tab.~2 of the main paper gives the model}, for a move and an insertion
of \realbench. Three of the five point pairs are drawn. Dots are source points and rings target points, one color per point pair.
Boxes are the source-mask box and that box moved by the similarity transform that best fits the point pairs. Box text and
layout add only text tokens. MetaPoint$^{*}$ adds four corner tokens (two for a removal). The RGB overlay changes the input pixels and adds
no token. Point maps give three two-tile condition images (squares enlarged for display). Point RoPE
keeps the images clean and adds one token per point at the rotary position of its pixel.}
\label{fig:supp_encodings}
\end{figure*}

All rows of Tab.~2 of the main paper use the FLUX.2~[klein] 4B backbone, the same training data and 45K training
steps. They differ in how the edit reaches the model. Our row is the full model of Tab.~1.
\Cref{fig:supp_encodings} shows what each variant gives the model, and \cref{tab:supp_encodings} lists the image
tokens each variant conditions on for a $512\times512$ edit.

\begin{table}[!ht]%
\centering\footnotesize\setlength{\tabcolsep}{4pt}
\begin{tabular}{@{}l c c c@{}}
\toprule
& \multicolumn{2}{c}{Condition-image tokens} & Added non-image \\
\cmidrule(lr){2-3}
Variant & One image & Insertion & tokens \\
\midrule
Box coordinates as text and boxes in layout format & 1,024 & 2,048 & text \\
MetaPoint$^{*}$ & 1,024 & 2,048 & 4 (2 for removal) \\
RGB overlay & 1,024 & 2,048 & 0 \\
Point maps & 6,144 & 6,144 & 0 \\
Point RoPE (ours) & 1,024 & 2,048 & 1 per point \\
\bottomrule
\end{tabular}
\caption{\textbf{Conditioning tokens of the point encodings} at $512\times512$ (one token per $16\times16$ pixels). Point RoPE adds one token per point and keeps one input image at 1,024 tokens, against 6,144 for point maps.
The output adds 1,024 noise tokens for every variant.}
\label{tab:supp_encodings}
\end{table}

\para{Point RoPE (ours).} Each point becomes one token at the rotary position of its pixel (Sec.~3 of the main
paper), so five point pairs add ten tokens to the sequence (five for a removal).

\para{Point maps.} The model receives the points as three condition images, each made of two
$512\times512$ tiles stacked vertically. The first condition image holds the input image above the reference image for insertion, and above a black tile
otherwise. The source map marks each source point with a $4\times4$ colored square at its pixel, in the lower tile when
the point lies on the reference image. The target map marks each target point with the same color. Colors come from a
palette of 26, shuffled per case. The three condition images give 6,144 tokens against 1,024 for one input image (six
times) and 2,048 for insertion (three times). For a single-image edit with targets, three of the six tiles are empty.

\para{RGB overlay.} The points are drawn on the input image: a filled dot at each source point, an arrow to a ring at
its target. For removal, only the source dots are drawn. For insertion, source dots are drawn on the reference image and target rings on
the input image. Five colors distinguish the point pairs. The token count equals that of the plain input.

\para{MetaPoint$^{*}$.} Following MetaPoint~\cite{zhou2026metapoint}, the source box (the bounding box of the source
mask) and the target box each contribute two corner tokens at their rotary positions, sharing one content embedding.

\para{Box coordinates as text and boxes in layout format.} The instruction gives the source and target boxes of each object (the source box only for removal) in
pixel coordinates. The layout variant writes the same boxes in the native layout format of
FLUX.3~[klein]~\cite{bfl2026flux3klein}. Both add only text tokens.

\phantomsection\label{supp:pair-index-intervention}
\para{Point-pair indices.} We cycle the point-pair indices of the target points at inference and keep their coordinates
and the source indices fixed. On the 709 cases with target points, PCK@1\% drops from 52.16\% to 23.74\%
and edit precision from 7.984 to 5.209. The 170 removals have only source points and their outputs are pixel-identical.
The decrease shows that the model trained with shared indices uses the source-to-target binding.

\para{Coordinate text and annotation noise.} A text variant writes the point coordinates in the
instruction and keeps the source mask. A second variant adds Gaussian noise to the training points, with
a standard deviation of 2\% of the image diagonal per axis. It receives the original points at test time.
Both variants have lower edit precision and PCK than Point RoPE (\cref{tab:supp_pair_index_1127}).

\begin{table}[!htb]
\centering\footnotesize\setlength{\tabcolsep}{5pt}
\begin{tabular}{@{}l c c c@{}}
\toprule
Variant & Prec.$\uparrow$ & PCK@1\%$\uparrow$ & BG PSNR$\uparrow$ \\
\midrule
Point RoPE (ours) & 8.117 & 52.16 & 35.59 \\
Point coordinates as text & 2.766 & 1.36 & 32.03 \\
Noisy training points & 6.522 & 17.77 & 35.27 \\
 
\bottomrule
\end{tabular}
\caption{\textbf{Point tokens and accurate correspondences support precision in FLUX.2.} All variants use 45K EMA checkpoints and
the same evaluation cases. Precision is pooled over both benchmarks. PCK is in percent and background PSNR in dB.}
\label{tab:supp_pair_index_1127}
\end{table}

\Needspace{0.42\textheight}
\section{Limitations}
\label{sec:supp_limits}

\begin{figure}[!htb]
\centering
\includegraphics[width=\linewidth]{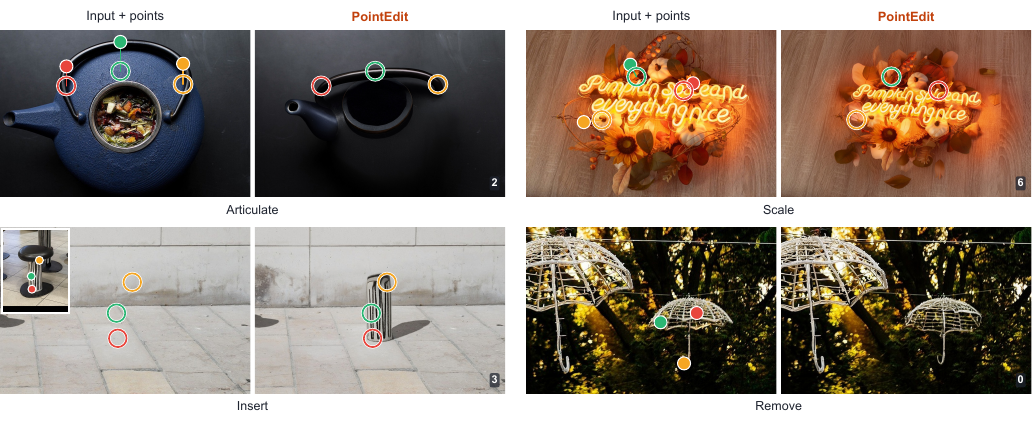}
\caption{\textbf{Failure cases on \realbench.} Outputs of our FLUX.3 model from Tab.~1 of the main paper, chosen among the three
lowest-precision cases of the task shown. The teapot is distorted, the shrunk neon wreath loses some of its flowers, the inserted stool loses its seat,
and the small umbrella stays after the removal request. Dots
are source points and rings their targets. For insertion, the inset is the reference image. The number is the edit precision.}
\label{fig:supp_failures}
\end{figure}

\Cref{fig:supp_failures} shows failures of our FLUX.3 model on \realbench, taken from the outputs of Tab.~1 of the main
paper. The four cases (one articulation edit, one scaling, one insertion and one removal) are each among the
three lowest-precision cases of their task.

\para{Several objects.} Every training example edits one object in an indoor room. \Cref{tab:supp_capacity}
shows requests to move several packages in one rendered shelf scene.

\para{Articulation, scaling and insertion.} Thin or unusual parts can break. Swinging the teapot handle changes the body of the
teapot, shrinking the neon wreath removes some flowers, and the inserted stool loses its seat (\cref{fig:supp_failures}).

\para{Removal, lighting and camera.} A small object can stay in place after a removal request (\cref{fig:supp_failures}).
A flashlight can lose its beam after a move (\cref{fig:supp_public_3d}). The training data edits objects with a fixed scene camera.

\para{Point placement.} The two points of each point pair should lie on corresponding surface
locations. Two spread point pairs beat five clustered point pairs (6.29 against 5.42, \cref{tab:placement}).
Stationary points help when part of the object stays fixed.

\FloatBarrier
\end{document}